\documentclass{iopjournal}
\usepackage{natbib}
\usepackage[utf8]{inputenc} 
\usepackage[T1]{fontenc}    
\usepackage{hyperref}       
\usepackage{url}            
\usepackage{booktabs}       
\usepackage{amsfonts}       
\usepackage{nicefrac}       
\usepackage{tabularx} 
\usepackage{algorithm}
\usepackage{algorithmic}
\usepackage{float}

\usepackage{mathtools}
\usepackage{amssymb}
\usepackage{microtype}      
\usepackage{xcolor}         
\usepackage{graphicx}
\usepackage{lmodern}
\usepackage{tikz}
\usepackage{enumitem}
\usepackage{subcaption}

\renewcommand{\headrulewidth}{0pt}
\renewcommand{\articletype}[1]{}

\begin{document}
\newcommand{\tgt}{\mathtt{tgt}}
\newcommand{\ctx}{\mathtt{ctx}}
\newcommand{\tighthighlight}[2]{%
    \begingroup
    \setlength{\fboxsep}{0pt}
    \colorbox{#1}{{#2}}
    \endgroup
}
\newcommand{\comment}[2]{{\emph{\textbf{#1}: #2}}}

\articletype{Paper} 

\title{Flow Neural Processes: Efficient Probabilistic Inference via
Amortized Probability Flows}%
\footnote{A preliminary version of this work introduced FlowNP
\citep{hamad2025flowmatchingneuralprocesses}. The present article extends that framework with Direct Flow Neural Processes (D-FlowNP).
The D-FlowNP formulation and its sampling-efficiency evaluations are new to this article.}

\author{
Azmi Haider$^1$\orcid{0000-0003-4064-011X},
Hussen Abu Hamad$^1$\orcid{0009-0008-9093-0338},
Dan Rosenbaum$^1$\orcid{0009-0008-9558-3195}
}

\affil{$^1$Department of Computer Science, University of Haifa}

\email{
ahaide03@campus.haifa.ac.il,
hussen.abu.hamad@gmail.com,
danro@cs.haifa.ac.il
}


\begin{abstract}
Neural Processes (NPs) provide a flexible framework for learning distributions over functions from sparse observations. Existing approaches often face a tradeoff between expressive uncertainty modeling and efficient inference. We address this challenge with a unified flow-based framework for Neural Processes. First, we introduce Flow Neural Processes (FlowNP), which formulates conditional function generation through flow matching and learn conditional probability flows over arbitrary context and target sets. FlowNP enables coherent posterior sampling and likelihood estimation while achieving state-of-the-art performance across standard NP benchmarks. However, sample generation requires iterative ODE integration, resulting in increased inference costs. To address this limitation, we introduce Direct Flow Neural Processes (D-FlowNP), a step-amortized extension that learns large integration steps through self-consistency objectives, enabling accurate posterior sampling with substantially fewer function evaluations. We evaluate the proposed framework on synthetic Gaussian processes, image completion, weather forecasting, Navier-Stokes simulations, and black hole imaging. Across domains, FlowNP improves predictive performance and uncertainty modeling, while D-FlowNP preserves sample quality under aggressive reductions in inference cost, enabling efficient one-step and few-step generation. Together, these results establish flow matching as an effective foundation for Neural Processes and demonstrate that inference-step amortization substantially improves their practical applicability.

\end{abstract}    
\section{Introduction}

Many scientific and machine learning problems can be formulated as probabilistic inference over continuous functions. Given sparse observations, the goal is to infer function values at unobserved locations while quantifying predictive uncertainty. This setting arises in applications such as time-series forecasting, weather prediction, image completion, scientific simulation, and spatial interpolation, where practical systems require not only accurate predictions but also calibrated uncertainty estimates, diverse posterior samples, and likelihood evaluation.

Gaussian Processes (GPs) \citep{rasmussen2006gaussian} provide a
principled Bayesian framework for function prediction and
uncertainty quantification through a mean function and a
covariance kernel, whose parameters can be learned from data.
However, exact GP inference scales cubically with the number
of observations. Neural Processes (NPs) \citep{garnelo2018neural}
instead learn a shared conditional predictor across a collection
of related functions or tasks. Once trained, the predictor maps
a new context set of observations and queried target coordinates
to a predictive distribution over target values, amortizing
conditional inference across tasks.

Recent advances in flow-based generative modeling \citep{lipman2022flow} have demonstrated that continuous probability flows can learn expressive probability distributions while supporting both sampling and likelihood evaluation. Motivated by these developments, we introduce \emph{Flow Neural Processes} (FlowNP), a framework that formulates conditional function inference through context-conditioned probability flows. Rather than parameterizing predictive distributions through latent variables, FlowNP learns the velocity field governing the conditional probability flow, enabling expressive posterior sampling, uncertainty quantification, and likelihood evaluation within a unified framework.

The principal limitation of FlowNP is computational efficiency. Both posterior sampling and likelihood evaluation require numerically integrating the learned probability flow, making inference cost proportional to the number of function evaluations. This challenge is common to flow- and diffusion-based generative models and has motivated extensive research on accelerated inference through improved numerical solvers, consistency learning, and learned trajectory approximations. While these approaches have achieved impressive acceleration for image generation, they have not been explored in the context of Neural Process-based probabilistic function inference.

To address this limitation, we introduce \emph{Direct Flow Neural Processes} (D-FlowNP), a step-amortized extension of FlowNP that learns large integration steps directly, by adapting the Shortcut Models approach~\citep{frans2025stepdiffusionshortcutmodels}. Instead of relying solely on many small ODE steps during inference, D-FlowNP learns to approximate long-range transitions along the probability flow trajectory, substantially reducing the number of required function evaluations while preserving predictive quality. The resulting framework combines the expressive probabilistic modeling capabilities of FlowNP with the computational efficiency required for practical deployment.

We evaluate the proposed framework on synthetic Gaussian processes, image completion, weather forecasting, Navier-Stokes simulations, and black hole imaging. Across standard Neural Process benchmarks, FlowNP achieves state-of-the-art predictive performance while providing expressive posterior sampling and likelihood estimation. D-FlowNP further reduces sampling cost by an order of magnitude while maintaining predictive quality, enabling efficient probabilistic inference across diverse continuous prediction tasks.

The contributions of this work are summarized as follows:

\begin{itemize}
\item We present Flow Neural Processes (FlowNP), introduced
in our preliminary work, as a Flow Matching formulation
of Neural Processes supporting posterior sampling,
uncertainty quantification, and likelihood evaluation.

\item We introduce Direct Flow Neural Processes (D-FlowNP), which
conditions FlowNP on the step size and trains it with a self-consistency
objective, so that a single model supports one-step and few-step joint
posterior sampling for variable context and target sets.

\item We provide an extensive empirical evaluation across diverse continuous prediction tasks, demonstrating favorable trade-offs among predictive accuracy, calibration, sample diversity, likelihood estimation, and computational efficiency.
\end{itemize}

\section{Background}
\label{sec:backround}

In this section, we briefly review Neural Processes and Flow Matching.

\subsection{Neural Processes}
\label{sec:np}

Neural processes (NP)~\citep{garnelo2018conditional, garnelo2018neural}, provide a framework for learning distributions over functions from a dataset of sampled functions.  Given such a dataset, a model is trained to predict an arbitrary \textit{target} set of points along a function, based on a \textit{context} set of observed points along the same function.  More formally, if the functions are defined as $\mathcal{F} = \left\{f:\mathcal{X} \rightarrow \mathcal{Y} \right\}$,  models are trained to predict a conditional distribution over the target set:
\begin{equation}
\label{eq:np}
  p_\theta\left( y^\tgt | x^\tgt, \{ x^\ctx, y^\ctx \} \right)
\end{equation}
where $x^\ctx \in \mathcal{X}^M$ and $x^\tgt \in \mathcal{X}^N$ are the positions of the $M$ context points and $N$ target points respectively, and $y^\ctx \in \mathcal{Y}^M$ and $y^\tgt \in \mathcal{Y}^N$ are the function evaluations of these points $y_i = f(x_i)$. 
$\mathcal{X}$ and $\mathcal{Y}$ can be of arbitrary dimensions. The context is placed in `$\{\}$' brackets for better readability.

In Eq.~\ref{eq:np}, the subscript $\theta$ denotes learned model parameters. Below, $p_{x_{1:n}}(y_{1:n})$ denotes the finite-dimensional distribution indexed by the input
coordinates $x_{1:n}=(x_1,\ldots,x_n)$, with $y_{1:n}=(y_1,\ldots,y_n)$ denoting the corresponding function values.

This approach of modeling stochastic processes follows from Kolmogorov's extension theorem~\citep{oksendalStochasticDifferentialEquations} stating that stochastic processes can be defined via a collection of joint distributions over finite sets, $p_{x_{1:n}}(y_{1:n})$, if it meets two conditions: exchangeability and consistency.

\paragraph{Exchangeability.}
This condition requires that all joint distributions over the sets are equivariant with respect to permutations:
\begin{equation}
    p_{x_{1:n}}(y_{1:n}) = p_{\pi(x_{1:n})}(\pi(y_{1:n})) \coloneq  p_{x_{\pi(1), ..., \pi(n)}}(y_{\pi(1), ..., \pi(n)}) , 
\end{equation}
for any given permutation $\pi$. Models that directly predict conditional distributions such as in Eq.~\ref{eq:np} should also be invariant to permutations in the context set.

\paragraph{Consistency.} This condition requires that joint distributions are consistent with marginalizations:
\begin{equation}
    p_{x_{1:m}}(y_{1:m}) = \int p_{x_{1:n}}(y_{1:n}) dy_{m+1:n}, \;\;\;\;
      \forall 1 \leq m \leq n.
\end{equation}

For models that directly predict conditional distributions as in Eq.~\ref{eq:np}, this translates to the following formulation of \emph{marginal consistency}:
\begin{equation}
    \label{eq:consistency1}
    p_\theta \left(y_{1:m} | x_{1:m}, \{ x^\ctx, y^\ctx \} \right) = \int p_\theta \left(y_{1:n} | x_{1:n}, \{ x^\ctx, y^\ctx \} \right)   dy_{m+1:n}, \;\;\;\; \forall 1 \leq m \leq n,
\end{equation}
and additionally, models should hold \emph{conditional consistency}, i.e. the chain rule:

\begin{equation}
    \label{eq:consistency2}
     p_\theta \left(y_{s^1+s^2} | x_{s^1+s^2}, \{ \} \right) = p_\theta \left(y_{s^1} | x_{s^1}, \{ x_{s^2}, y_{s^2} \} \right) p_\theta \left(y_{s^2} | x_{s^2}, \{  \} \right),
\end{equation}
for any two sets of indexes $s^1$ and $s^2$. We note that while most NP models follow the exchangeability condition, they do not fully guarantee that the consistency conditions hold (see App.~\ref{app:consistency}).

\subsection{Flow Matching}
\label{sec:fm}
Flow matching~\citep{lipman2022flow,liu2022flow,albergo2022building,albergo2023stochastic} is a generative modeling paradigm that has recently achieved significant traction. It is closely related to diffusion modeling and its appeal stems from being both conceptually very simple and versatile. 

The fundamental object in flow matching is a probability path $p_t(x)$ defined over a continuous time parameter $t \in [0, 1]$. In this subsection, $x$ denotes the state transported by the flow, rather than an input coordinate of the function being predicted.
The subscript $t$ denotes flow time,  and $\theta$ in the learned velocity field $u^\theta$ denotes model parameters. The probability path defines a smooth transition between the two distributions  $p_0(x)$ and $p_1(x)$. Most commonly, $p_0(x)$ corresponds to a simple tractable distribution such as a Gaussian, and $p_1(x)$ corresponds to a target distribution which is defined only through samples from the training data such as images.  

In its simplest formulation, which we also adopt here, training is performed by generating samples of a conditional probability path $p_t(x_t | x_1)$ computed as an interpolation $t x_1 + (1-t) x_0$ between a data sample $x_1$ and a noise sample $x_0$. 
Given this sample, a model is trained to predict a conditional velocity $u_t(x_t | x_1) = x_1 - x_0$, using a squared loss:
\begin{equation}
    \mathcal{L}(\theta) = \mathbb{E}_{t, x_1, x_t} ~\| u^\theta(x_t, t) - u_t(x_t | x_1) \|^2
\end{equation}
It can be shown that the expectation over $x_1$ results in the model approximating the unconditional velocity $u_t(x_t) = \frac{d}{dt} x_t$ defining an ordinary differential equation (ODE) which can be used for both sampling and likelihood estimation. 

For sampling, we first generate a sample from the noise $p_0(x_0)$ and then use an ODE solver to transform it into a sample from the data distribution $p_1(x_1)$. To compute the likelihood of a given sample $x_1$, we employ the change of variable formula. This involves transforming $x_1$ back to a corresponding noise sample from the tractable distribution $p_0(x_0)$, and then calculating the likelihood of $x_0$ while correcting for the flow's volume change with an estimate of the Jacobian trace.

\section{Related Work}

\subsection{Neural Processes}

Neural Processes (NPs) \citep{garnelo2018neural} learn
conditional predictive distributions across related functions
or tasks. Given a context set $\{x^\ctx, y^\ctx\}$ of $M$ points
and target coordinates $x^\tgt$, a shared network
parameterized by $\theta$ predicts
$p_\theta(y^\tgt\mid x^\tgt,\{x^\ctx, y^\ctx\})$.
Training across tasks amortizes prediction for new context
sets, allowing uncertainty-aware inference through the
trained network. Conditional Neural Processes \citep{garnelo2018conditional} simplify the latent-variable formulation by directly predicting target values conditioned on the observed context, while Attentive Neural Processes \citep{kim2019attentive} improve context utilization through attention mechanisms. Subsequent work has further improved Neural Processes through convolutional architectures \citep{gordon2019convolutional}, Gaussian predictive models \citep{bruinsma2021gaussian}, autoregressive formulations \citep{bruinsma2023autoregressive}, and Transformer-based architectures \citep{nguyen2022transformer}, substantially improving predictive accuracy, scalability, and uncertainty estimation.

More recently, expressive generative models have been incorporated into the Neural Process framework. Bootstrapping Neural Processes \citep{lee2020bootstrapping} improve uncertainty estimation through resampling-based training, while Neural Diffusion Processes \citep{dutordoir2023neural} and Diffusion-Augmented Neural Processes \citep{bonito2023diffusionaugmentedneuralprocesses} introduce diffusion-based generative modeling for function-space prediction. These methods demonstrate the benefits of combining Neural Processes with modern generative models. Our work follows this direction, but replaces diffusion dynamics with conditional probability flows and introduces a step-amortized formulation for efficient inference.

\subsection{Probabilistic Modeling of Functions}

Probabilistic inference over functions has traditionally been dominated by Gaussian Processes \citep{rasmussen2006gaussian}, which define Bayesian distributions directly over continuous functions. Although highly expressive and well-calibrated, exact Gaussian Process inference scales poorly with the number of observations, motivating neural approaches that amortize inference across tasks. Neural Processes can be viewed as learned, data-driven analogues of Gaussian Processes that replace hand-designed kernels with flexible neural representations.

Beyond Neural Processes, several works have explored generative modeling directly in function space. These include neural fields and implicit neural representations \citep{dupont2021generative,sitzmann2020implicit,tancik2020fourier}, as well as infinite-dimensional diffusion models \citep{kerrigan2022diffusion,pidstrigach2023infinite,bond2023infty} that extend score-based generative modeling to continuous functions. Functional Flow Matching \citep{kerrigan2024functional} similarly studies flow-based generative modeling over function spaces. Unlike these approaches, our work focuses on conditional probabilistic inference, where predictions are conditioned on arbitrary context observations rather than generated unconditionally.

\subsection{Flow-Based Generative Modeling}

Flow-based generative models learn continuous transformations that transport samples from simple reference distributions to complex data distributions. Early normalizing flows \citep{rezende2015variational,durkan2019neural} achieved exact likelihood evaluation through invertible transformations. More recently, continuous-time formulations have become increasingly popular through Flow Matching \citep{lipman2022flow}, Rectified Flow \citep{liu2022flow}, stochastic interpolants \citep{albergo2022building,albergo2023stochastic}, and related probability transport formulations. These methods learn velocity fields that define probability flows while naturally supporting both sampling and likelihood computation.

Flow matching has also been applied to amortized simulation-based
inference. \citet{wildberger2023flow} introduce Flow Matching
Posterior Estimation (FMPE), which trains conditional continuous
normalizing flows to approximate posterior distributions over
simulator parameters given observations. Related work on amortized
Bayesian inference includes BayesFlow
\citep{radev2023bayesflow}, a framework for neural-network-based
Bayesian workflows. These approaches share our goal of amortizing
probabilistic inference across observations. Our focus is conditional
function prediction: FlowNP models the joint distribution of values
at queried target coordinates, conditioned on a variable-sized set
of context observations. D-FlowNP further addresses the sampling
cost of this conditional generative model through step amortization.

\subsection{Efficient Generative Inference}
\label{relatedwork_efficient}
A major limitation of both diffusion and flow-based generative models is the computational cost of inference. Generating high-quality samples typically requires solving an iterative denoising or probability-flow process involving many network evaluations. Consequently, considerable research has focused on accelerating inference. 

One line of work improves numerical integration through higher-order solvers, multistep methods, and optimized sampling schedules~\citep{lu2022dpm,Lu_2025,zhao2023unipcunifiedpredictorcorrectorframework,frankel2025s4ssolvingdiffusionmodel,stancevic2025entropictimeschedulersgenerative,williams2024scoreoptimaldiffusionschedules,sabour2024alignstepsoptimizingsampling}. A second line modifies the training objective to enable fewer inference steps. Representative examples include Consistency Models~\citep{song2023consistencymodels} and their extensions~\citep{luo2023latentconsistencymodelssynthesizing,kim2024consistencytrajectorymodelslearning,heek2024multistepconsistencymodels}, as well as Rectified Flow~\citep{liu2022flow}, which reduces trajectory curvature to improve the accuracy of coarse numerical integration.

A complementary direction amortizes the ODE solver itself. More broadly, this follows the general machine learning principle of replacing an expensive iterative computation with a learned direct predictor, an idea that has previously appeared in sparse-coding optimization~\citep{gregor2010learning} and discriminatively trained image priors~\citep{rosenbaum2015return}. Rather than relying on many small numerical integration steps, these methods learn transition operators that directly approximate the effect of larger integration intervals. An example in the context of difuusion models is progressive distillation~\citep{salimans2022progressive}, which starts from a pretrained diffusion model, trains a student to reproduce two deterministic teacher sampling steps in a single step, and repeats this procedure to progressively halve the sampling budget.

Such approaches are increasingly unified under the notion of \emph{flow maps}~\citep{boffi2024flowmapmatching,sabour2025alignyourflow}, which learn direct mappings between different points along the same probability-flow trajectory rather than only the instantaneous velocity, enabling few-step or one-step generation. Existing flow-map methods differ primarily in the objectives used to learn these transition operators. Shortcut Models~\citep{frans2025stepdiffusionshortcutmodels}, which our work builds upon, condition the network on a desired jump size $\Delta t$ and enforce a self-consistency objective in which a single large step is trained to match two consecutive smaller steps, effectively amortizing numerical integration. In contrast, MeanFlow~\citep{geng2025meanflowsonestepgenerative,zhang2025alphaflowunderstandingimprovingmeanflow} learns an average-velocity field and relates it to the instantaneous velocity, while other flow-map formulations enforce analogous consistency constraints between learned transition operators and the underlying velocity field~\citep{boffi2024flowmapmatching,sabour2025alignyourflow}.

Our proposed Direct Flow Neural Processes adopt the step-size-conditioned self-consistency objective of Shortcut Models, which trains a single model for all step sizes rather than a sequence of progressive distillation stages, and extend it to context-conditioned probability flows for Neural Processes, substantially reducing the number of function evaluations required for posterior sampling while preserving predictive quality.

\section{Flow Neural Processes}
\label{sec:flownp}

Our goal is to model conditional distributions over arbitrary context and target sets, as defined in Eq.~\ref{eq:np}. We achieve this by learning a conditional probability flow over the target values conditioned on the observed context.

\subsection{The FlowNP Model}
\label{sec:flownp_methpd}

\begin{figure}
    \centering
    \includegraphics[width=0.8\linewidth]{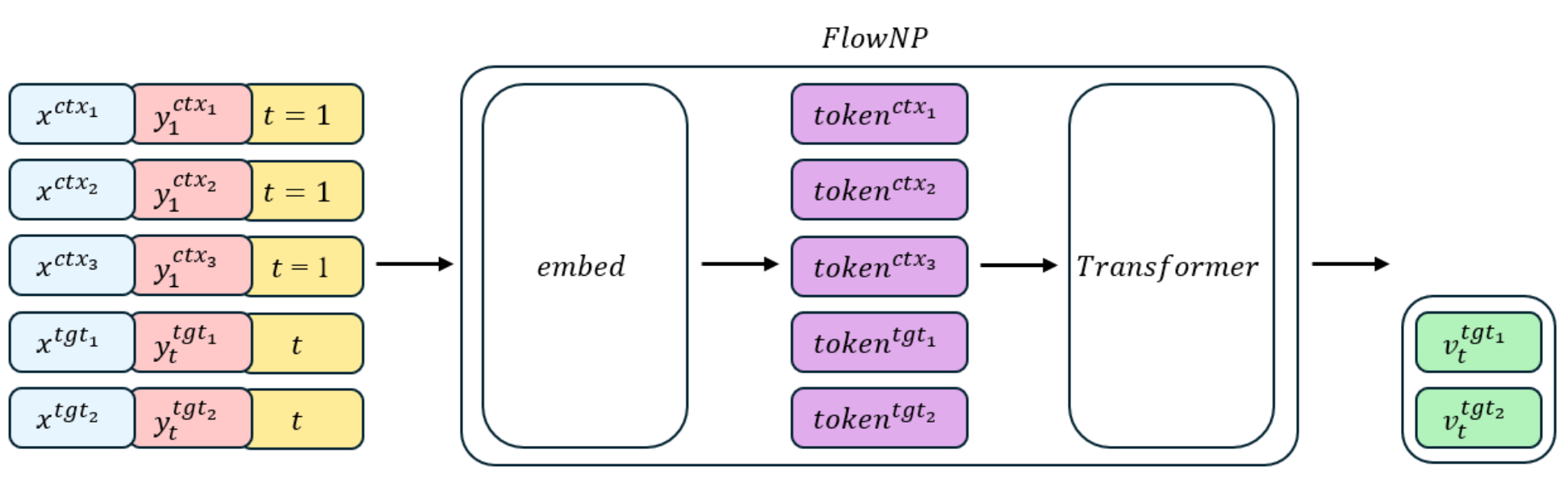}
    \caption{FlowNP models the probability flow over target values conditioned on observed context points. Context tokens remain fixed at the data distribution ($t=1$), while target tokens evolve along the probability flow. At each integration step, the model predicts the target velocity field conditioned on the context.}
    \label{fig:model}
\end{figure}

FlowNP is implemented using a Transformer~\citep{vaswani2017attention} that predicts the conditional velocity field along the probability flow. The model operates on two types of tokens: context tokens representing observed function values and target tokens representing intermediate target values along the flow (Fig.~\ref{fig:model}). 

\paragraph{Target tokens.}
Each target token represents an intermediate target value together with its spatial location and flow time:
\begin{equation}
\mathtt{token}^{\tgt_i}
=
\mathtt{embed}([x^{\tgt_i},\,t,\,y_t^{\tgt_i}]).
\end{equation}

\paragraph{Context tokens.}
Context tokens are constructed identically, except that they always contain the observed function value and correspond to the data distribution ($t=1$):
\begin{equation}
\mathtt{token}^{\ctx_i}
=
\mathtt{embed}([x^{\ctx_i},\,1,\,y^{\ctx_i}]).
\end{equation}

The output corresponding to each target token is projected to $\mathrm{dim}(\mathcal{Y})$ and interpreted as the predicted velocity field.

\subsubsection{Training}
\mbox{}\\

Training follows the standard Neural Process protocol. For each function, random context and target sets are sampled, and target values are interpolated with Gaussian noise to obtain intermediate states along the probability flow:
\begin{equation}
y_t^\tgt
=
t\,y_1^\tgt
+
(1-t)y_0^\tgt,
\qquad
y_0^\tgt\sim\mathcal N(0,I).
\end{equation}

The model is trained to predict the conditional flow velocity
$
v_t(y_t^\tgt|y_1^\tgt)=y_1^\tgt-y_0^\tgt
$
using the objective
\begin{equation}
\mathcal L(\theta)
=
\mathbb E
\left[
\left\|
v^\theta
(
y_t^\tgt,
t,
x^\tgt,
x^\ctx,
y_1^\ctx
)
-
(y_1^\tgt-y_0^\tgt)
\right\|^2
\right].
\end{equation}

The expectation is taken over
\[
f\sim\mathcal F,\;
\{x^\tgt,y_1^\tgt,x^\ctx,y_1^\ctx\}\sim f,\;
t\sim\mathcal U,\;
y_0^\tgt\sim\mathcal N.
\]

The complete training procedure is given in Alg.~\ref{alg:training}.

\subsubsection{Inference}
\mbox{}\\

After training, FlowNP supports both posterior sampling and likelihood evaluation.

For sampling, target values are initialized from
$
y_0^\tgt\sim\mathcal N(0,I)
$
and evolved from $t=0$ to $t=1$ using a numerical ODE solver. At each solver step, the velocity is predicted as
\[
v_t
\approx
v^\theta
(
y_t^\tgt,
t,
x^\tgt,
x^\ctx,
y_1^\ctx
).
\]
The sampling algorithm is provided in Alg.~\ref{alg:sampling}.

Likelihoods are computed by integrating the probability flow in the reverse direction, mapping observations to the base Gaussian distribution. The resulting likelihood is evaluated using the change-of-variables formula, where the Jacobian trace is estimated with the Hutchinson estimator.

\paragraph{Running time.}

Compared to TNP, FlowNP uses only $N+M$ tokens instead of $2N+M$ because it does not require causal masking. Sampling complexity is independent of the number of target points and depends only on the chosen ODE solver, whereas TNP requires $N$ autoregressive evaluations. The main computational disadvantage of FlowNP is likelihood evaluation, which requires multiple ODE evaluations rather than a single forward pass. Wall-clock comparisons are reported in Fig.~\ref{fig:gp} and Fig.~\ref{fig:mnist}.

\subsubsection{Exchangeability and Consistency}
\mbox{}\\

FlowNP is permutation invariant with respect to both the context and target sets, satisfying the exchangeability requirement described in Sec.~\ref{sec:np}. This follows directly from the Transformer architecture, which processes tokens as an unordered set and does not rely on sequence-dependent positional encodings.

Consistency, however, is not guaranteed by the architecture itself. Nevertheless, the Neural Process training procedure encourages both marginal and conditional consistency by repeatedly sampling context and target sets from the same underlying function, making the training objective a Monte Carlo approximation of the underlying stochastic process.

As with previous Neural Process models, this guarantee remains approximate. CNP, NP, and TNP satisfy marginal consistency (Eq.~\ref{eq:consistency1}) but not conditional consistency (Eq.~\ref{eq:consistency2}), whereas NDP exhibits the opposite behavior. Additional discussion is provided in Appendix~\ref{app:consistency}.

Detailed implementation specifications for the shared FlowNP and D-FlowNP backbone are provided in Appendix~\ref{app:impl}.

\subsection{Experiments}
\label{sec:exp}

Following the standard evaluation protocol of NP models, we compare conditional sampling and conditional likelihood across three domains: synthetic 1D Gaussian processes, image completion on EMNIST~\cite{cohen2017emnist} and CelebA~\cite{liu2018large}, and weather prediction on ERA5~\cite{hersbach2020era5}.

Unless stated otherwise, all experiments use the same FlowNP architecture, adapting only the input $\mathtt{dim}(\mathcal{X})$ and output $\mathtt{dim}(\mathcal{Y})$ dimensions. The model consists of a 6-layer Transformer with model dimension 64, feed-forward dimension 128, and 4 attention heads. We use sinusoidal encodings of the input coordinates $x$ and flow time $t$ with 10 frequencies per dimension (40 for ERA5), where the encoding depends on the coordinates rather than their order in the sequence. Sampling is performed using a 100-step Euler solver, while likelihoods are computed with the 100-step midpoint solver of \citet{lipman2024flowmatchingguidecode}. Training and sampling algorithms are provided in Alg.~\ref{alg:training} and Alg.~\ref{alg:sampling} in the appendix. Our implementation is based on the Transformer architecture of \citet{nguyen2022transformer}, and all experiments are performed on a single NVIDIA RTX4090 GPU. 

The appendix includes additional CelebA experiments using a larger model, as well as a modified sampling procedure that injects small amounts of noise during sampling.

\paragraph{Baselines.}
We compare FlowNP with CNP~\citep{garnelo2018conditional}, NP~\citep{garnelo2018neural}, ANP~\citep{kim2019attentive}, TNP~\citep{nguyen2022transformer}, and NDP~\citep{dutordoir2023neural}, using the implementations of \citet{nguyen2022transformer} and \citet{lee2020bootstrapping}. To isolate differences in probabilistic modeling rather than architecture, we implement FlowNP, TNP, and NDP using the same Transformer backbone. TNP differs only in its autoregressive maximum-likelihood objective and causal masking, while NDP is trained on unconditional joint distributions using a linear variance-preserving diffusion objective that predicts denoised samples rather than flow velocities. For a fair comparison, our NDP implementation omits the bidirectional attention used in the original model and performs conditional sampling via guidance. Likelihoods for both NDP and FlowNP are computed using the same probability flow ODE solver. On the Fixed-Noisy RBF and Fixed-Noisy Matérn benchmarks, our NDP implementation achieves higher log-likelihood than reported in the original paper.

\paragraph{Synthetic 1D functions}

We first evaluate FlowNP on the standard synthetic 1D Gaussian Process (GP) benchmarks used by TNP~\cite{nguyen2022transformer} and NDP~\cite{dutordoir2023neural}, following the evaluation protocols of \citet{lee2020bootstrapping} and \citet{bruinsma2021gaussian}. The first protocol consists of RBF (squared exponential), Matérn-$\frac{5}{2}$, and Periodic kernels with randomly sampled hyperparameters. Evaluation is performed on held-out functions using a random number of context and target points between 3 and 47, with at most 50 points in total. The second protocol uses fixed RBF and Matérn-$\frac{5}{2}$ kernels with Gaussian observation noise ($\sigma=0.05$), a random context size between 1 and 10, and 50 target points. We refer to these datasets as Fixed-Noisy RBF and Fixed-Noisy Matérn-$\frac{5}{2}$. Likelihoods for NP and ANP are estimated using variational importance sampling~\cite{burda2015importance} with 200 samples, while NDP and FlowNP use the 100-step midpoint ODE solver.

\begin{table*}[t]
\caption{Comparison of log-likelihood computed on the target set for various 1D GP datasets. We provide mean and standard deviation over five runs. FlowNP consistently achieves state-of-the-art performance, outperforming or matching all other models across all datasets.}
\label{tab:1dexp}
\vskip -1cm
\begin{center}
\begin{scriptsize}
\begin{sc}
\begin{tabular}{lcccccr}
\toprule
Model & RBF & Matern-$\frac{5}{2}$ & Periodic & {\tiny fixed-noisy} RBF & {\tiny fixed-noisy} Matérn-$\frac{5}{2}$ \\
\midrule
CNP     & 0.31 \tiny{ $\pm$ 0.04} & 0.12\tiny{ $\pm$ 0.02}  & -0.63\tiny{ $\pm$ 0.01} & -1.00\tiny{ $\pm$ 0.02}  &  -1.09\tiny{ $\pm$ 0.01} \\
NP      & 0.31 \tiny{ $\pm$ 0.04} & 0.13\tiny{ $\pm$ 0.05}  & -0.61\tiny{ $\pm$ 0.01} & -1.13\tiny{ $\pm$ 0.02}  & -1.18\tiny{ $\pm$ 0.01} \\
ANP     & 1.10 \tiny{ $\pm$ 0.04} & 0.85\tiny{ $\pm$ 0.04}  & -0.89\tiny{ $\pm$ 0.04} & -0.87\tiny{ $\pm$ 0.03}  & -0.98\tiny{ $\pm$ 0.02} \\
TNP     & 1.65 \tiny{ $\pm$ 0.02} & \tighthighlight{green!30}{1.29\tiny{ $\pm$ 0.02}} & -0.58\tiny{ $\pm$ 0.01} & ~~0.68\tiny{ $\pm$ 0.01} & ~~\tighthighlight{green!30}{0.30\tiny{ $\pm$ 0.01}}\\
NDP     & 1.20 \tiny{ $\pm$ 0.04 } & 0.94\tiny{ $\pm$ 0.03} & -0.54\tiny{ $\pm$ 0.01} & ~~\tighthighlight{green!30}{0.71\tiny{ $\pm$ 0.01}} & ~~0.27\tiny{ $\pm$ 0.02 }\\
FlowNP {\scriptsize(ours)} & \tighthighlight{green!30}{1.69 \tiny{ $\pm$ 0.02}} & \tighthighlight{green!30}{1.30\tiny{ $\pm$ 0.02}} & \tighthighlight{green!30}{-0.50\tiny{ $\pm$ 0.01}} & ~~\tighthighlight{green!30}{0.71\tiny{ $\pm$ 0.01}} & ~~\tighthighlight{green!30}{0.30\tiny{ $\pm$ 0.01}} \\
\bottomrule
\end{tabular}
\end{sc}
\end{scriptsize}
\end{center}
\vskip -0.1in
\end{table*}

\begin{figure}[t!]
    \centering
    \includegraphics[width=0.95\linewidth,trim={0cm 0.3cm 0.1cm 0cm},clip]{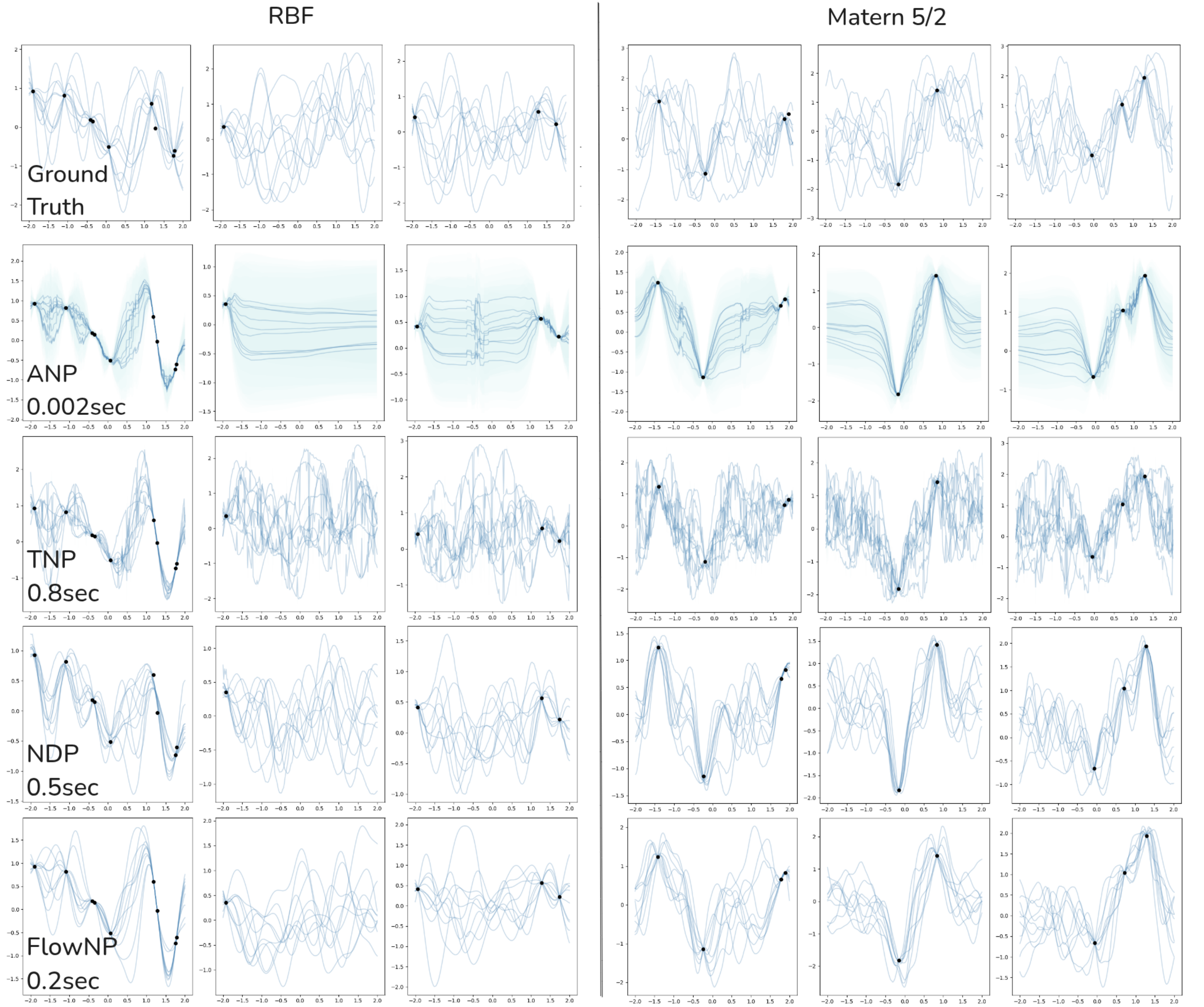}
    \caption{Samples from models trained on RBF (left) and Matérn-$\frac{5}{2}$ (right) kernels. ANP captures uncertainty mainly through local predictive variance (shaded area), whereas TNP, NDP, and FlowNP generate coherent posterior samples that capture global uncertainty. Unlike NDP, FlowNP performs conditional sampling directly without guidance. Unlike the autoregressive TNP, FlowNP generates all target points in parallel, resulting in smoother and faster sampling.}
    \label{fig:gp}
\end{figure}

Table~\ref{tab:1dexp} reports the mean and standard deviation over five runs with different random seeds and evaluation sets. All baselines outperform their originally reported results~\cite{nguyen2022transformer,bruinsma2021gaussian} due to our hyperparameter tuning (Appendix~\ref{app:training}). FlowNP consistently achieves the best or tied-best log-likelihood across all benchmarks.

Figure~\ref{fig:gp} provides qualitative comparisons on the fixed-parameter RBF and Matérn benchmarks. ANP primarily represents uncertainty through local predictive variance, whereas TNP, NDP, and FlowNP generate coherent posterior functions. Compared to TNP, FlowNP generates all target points in parallel, producing smoother samples with lower inference time. Compared to NDP, FlowNP performs conditional sampling directly without guidance. Figure~\ref{fig:sampling} in the appendix visualizes the sampling trajectory.


\paragraph{Images.}

\begin{table}[t]
\caption{Target log-likelihood (mean $\pm$ standard deviation) on the EMNIST, CelebA, and ERA5 datasets. FlowNP consistently achieves the best performance.}
\label{tab:images}
\vskip -1cm
\begin{center}
\begin{scriptsize}
\begin{sc}
\begin{tabular}{lcccc}
\toprule
Model & EMNIST 0-9 & EMNIST 10-46 & CelebA & ERA5 \\
\midrule
CNP     & 1.27 {\tiny $\pm$ 0.04}    & 0.73 {\tiny $\pm$ 0.04} & 2.10 {\tiny $\pm$ 0.01} & 4.06 {\tiny $\pm$ 0.06} \\
NP      & 1.17 {\tiny $\pm$ 0.03}    & 0.92 {\tiny $\pm$ 0.02} & 2.53 {\tiny $\pm$ 0.03} & 3.35 {\tiny $\pm$ 0.08} \\
ANP     & 1.35 {\tiny $\pm$ 0.02}    & 1.18 {\tiny $\pm$ 0.01} & 3.24 {\tiny $\pm$ 0.01} & 7.76 {\tiny $\pm$ 0.08} \\
TNP     & 2.08 {\tiny $\pm$ 0.02}    & 1.80 {\tiny $\pm$ 0.05} & 3.95 {\tiny $\pm$ 0.01} & 11.32 {\tiny $\pm$ 0.09} \\
NDP     & 1.58 {\tiny $\pm$ 0.02}    & 1.47 {\tiny $\pm$ 0.01} & 4.28 {\tiny $\pm$ 0.04} & 6.76 {\tiny $\pm$ 0.07} \\
FlowNP (ours) & \tighthighlight{green!30}{2.50 {\tiny $\pm$ 0.01}} &
\tighthighlight{green!30}{2.42 {\tiny $\pm$ 0.01}} &
\tighthighlight{green!30}{6.37 {\tiny $\pm$ 0.01}} &
\tighthighlight{green!30}{12.79 {\tiny $\pm$ 0.03}} \\
\bottomrule
\end{tabular}
\end{sc}
\end{scriptsize}
\end{center}
\vskip -0.1in
\end{table}

\begin{figure}[t]
    \centering
    \includegraphics[width=0.72\linewidth]{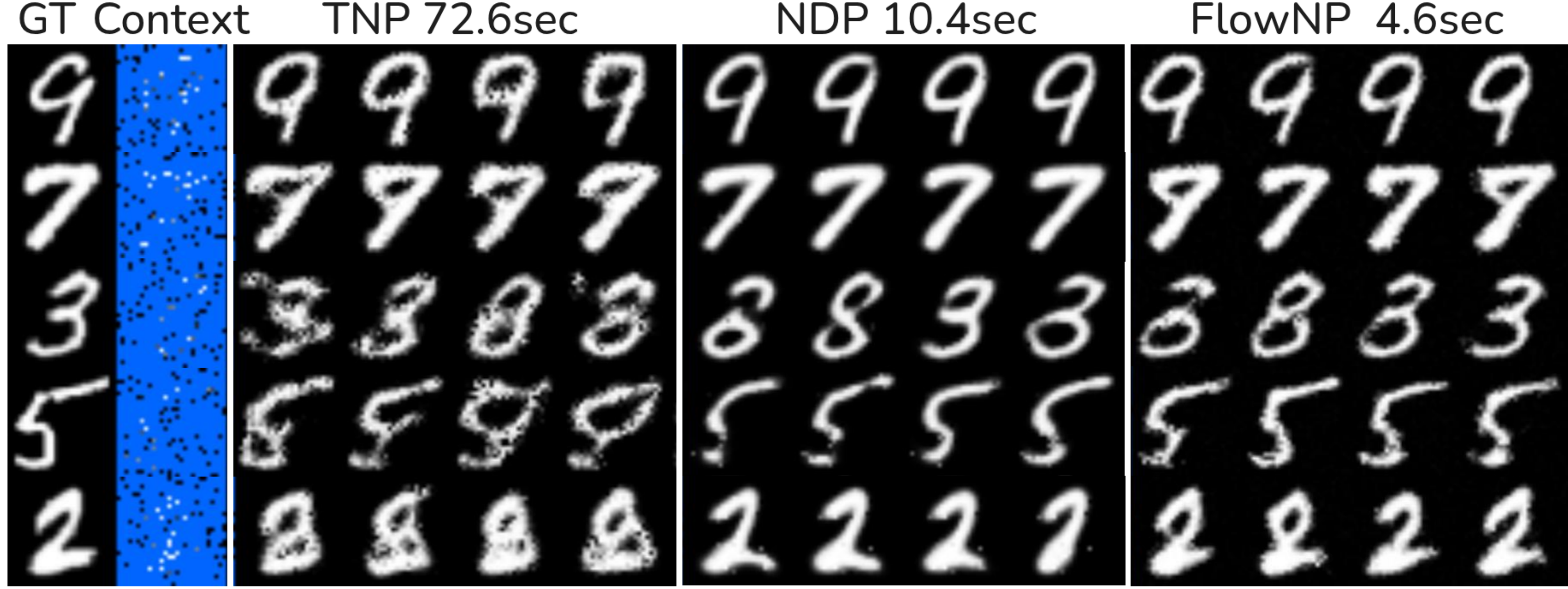}
    \caption{Conditional EMNIST samples generated by TNP, NDP, and FlowNP from 70 observed pixels. FlowNP produces sharp and diverse samples while requiring fewer function evaluations than TNP and no guidance for conditional generation, unlike NDP.}
    \label{fig:mnist}
\end{figure}

We next evaluate FlowNP on EMNIST~\cite{cohen2017emnist} and CelebA~\cite{liu2018large}, where the inputs $\mathcal{X}$ are 2D pixel coordinates and the outputs $\mathcal{Y}$ are grayscale or RGB pixel values. Models are trained from randomly sampled subsets of image pixels. For EMNIST, we train on the digit classes (0--9) and evaluate both in-distribution and on the remaining character classes. Following~\citet{lienen2024bsi}, Gaussian noise with variance $0.01^2$ is added to the images to avoid arbitrarily large likelihoods for continuous models.

Table~\ref{tab:images} shows that FlowNP achieves the highest log-likelihood on both EMNIST and CelebA, including the out-of-distribution EMNIST evaluation. Figure~\ref{fig:mnist} compares conditional samples using 70 observed pixels. FlowNP generates sharp and diverse samples while requiring approximately seven times fewer function evaluations than TNP and avoiding the guidance required by NDP, resulting in faster sampling.


\begin{figure}
    \centering
    \includegraphics[width=0.91\linewidth]{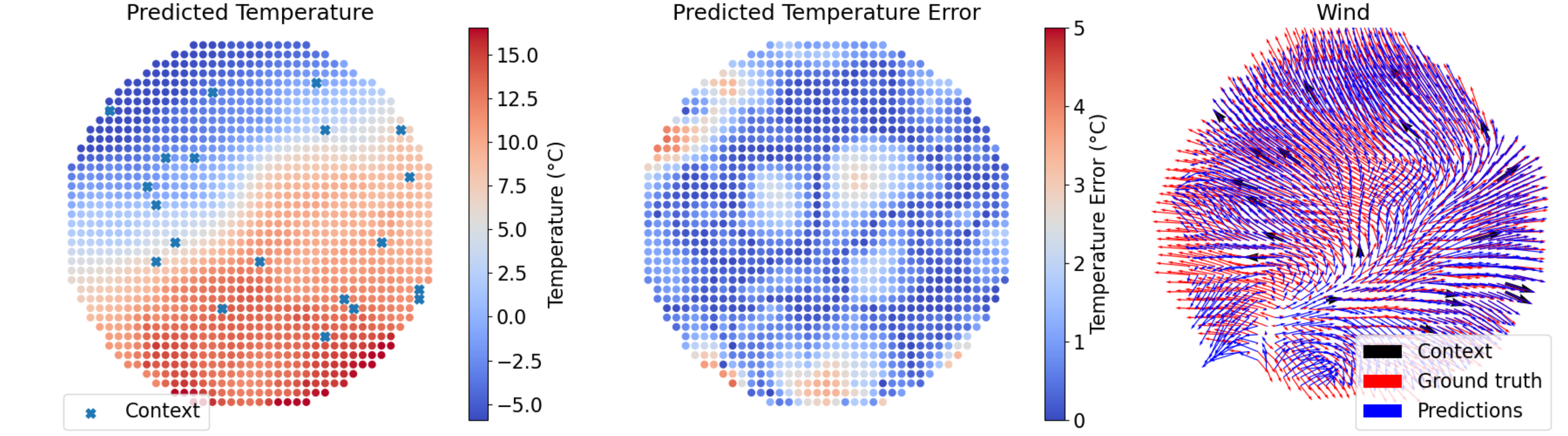} \\
    \includegraphics[width=0.91\linewidth]{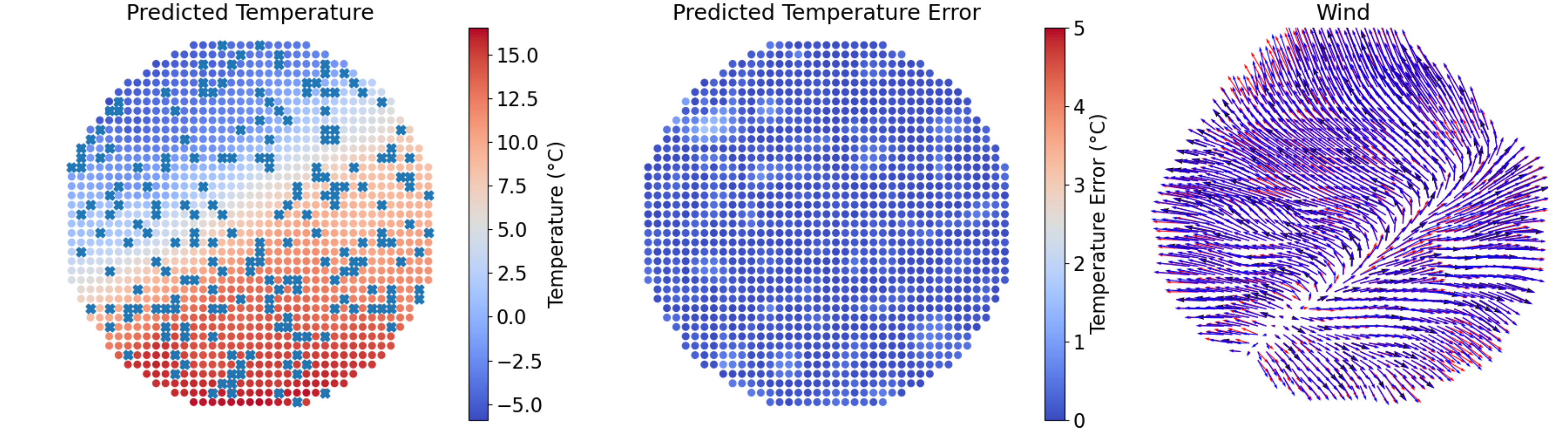}
    \caption{Visualization of temperature and wind prediction using conditional samples generated by FlowNP on two held-out data points from ERA5. The model generates coherent samples based on the context points. As more context points are given (bottom row) predictions become more accurate.}
    \label{fig:era5}
\end{figure}

\paragraph{Weather data.}

To assess the performance of the FlowNP model in real-world dynamic and multi-dimensional tasks, we use meteorological data from the ERA5 global dataset~\cite{hersbach2020era5}. 
We follow the setup in \citet{holderrieth2021equivariant} and extract data from a circular region with a 520km radius centered around Memphis, USA. Each sample represents a weather snapshot at a single point in time during the winter months from 1980 to 2018 and consists of 1245 grid points of multiple meteorological variables: temperature, pressure, and two wind components (eastward and northward). We split the data into 34K training samples and 17.5K evaluation samples. Training is performed using the NP setup where $\mathcal{X}$ represents the 2D longitude and latitude, $\mathcal{Y}$ represents the 4D meteorological variables, and random subsets out of the 1245 points are used as the context and target sets.  

The performance of FlowNP and the baselines are compared in Table~\ref{tab:images}, where the target set log-likelihood is reported for each model. FlowNP outperforms all other models.

For a qualitative evaluation, Figure~\ref{fig:era5} provides conditional samples of temperature and wind directions generated by FlowNP on the ERA5 weather data. The figure demonstrates how prediction quality scales with the size of the context set: the top row, using fewer context points, shows predictions with a greater degree of error compared to the bottom row, which is conditioned on a larger context set.
\subsection{Analysis}
\label{sec:flownp_analysis}

We provide analysis of FlowNP compared to the autoregressive approach of TNP and on different differentiating aspects compared to NDP. For more analysis on running times, different ODE solvers and the number of ODE steps for log-likelihood computation see Appendix~\ref{app:analysis}.

\begin{figure}[t!]
    \centering
    \hspace{3.3cm} \small{Samples} \hspace{3.7cm} $p(y^\tgt|x^\tgt=0, \{ \})$ \\
    \includegraphics[width=0.87\linewidth]{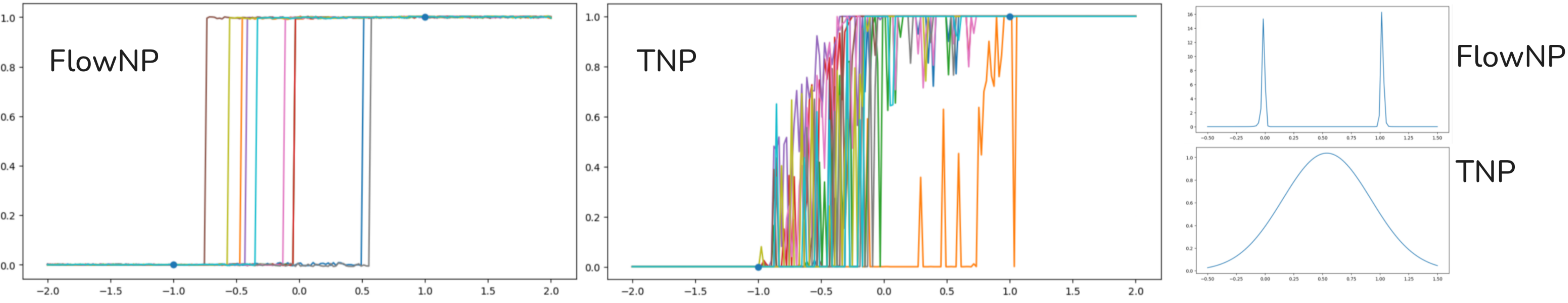}
    \caption{FlowNP vs. TNP for a random step function. FlowNP samples capture the sharp transition occurring in random positions, while TNP cannot model this function as each step in the autoregressive prediction is Gaussian. On the right: the marginal distribution of $y$ predicted for a single point where $x=0$ further demonstrates this and highlights FlowNP's capacity to capture multimodal distributions.}
    \label{fig:step}
\end{figure}

\paragraph{FlowNP vs. TNP}
We consider the 1D step function, where the output changes from $y=0$ to $y=1$ at a random point of $x$. This function was used in \citet{neal1998regression} and \citet{dutordoir2023neural} as an example that cannot be captured by Gaussian processes. Here we show that an autoregressive transformer-based model like TNP also cannot capture this function accurately. 
In Fig.~\ref{fig:step} we show samples from TNP and FlowNP. While TNP samples are noisy in the transition area, FlowNP samples are sharp. The reason is that even though TNP can model complex distributions via the autoregression, it is constrained to Gaussians at every step. This is evident when looking at the marginal distribution at $x=0$, shown on the right of Fig.~\ref{fig:step} for both models. 
Comparing the marginal distribution of a single point with samples from the entire function indicates that, even without a formal guarantee, FlowNP's training approximately preserves the consistency property (Eq.~\ref{eq:consistency1}).

\paragraph{FlowNP vs. NDP} We conduct an ablation study, summarized in Table~\ref{tab:ablation}, to investigate three key aspects differentiating FlowNP from the NDP baseline:
\begin{enumerate}[leftmargin=0.8cm, labelsep=0.5em]
    \item The output of the network at each step (clean target data $y_1$, noise $y_0$, or flow velocity $y_1-y_0$)
    \item The noise schedule used during training $y_t = \alpha_t y_1 + \beta_t y_0$
    \item Amortizing context conditioning vs. modeling joint distributions only and computing conditional likelihoods through the joint/context ratio:
    \begin{equation*}
    p\left(y^\tgt | x^\tgt, \{ x^\ctx, y^\ctx \} \right) =  p_\theta \left(y^{\tgt+\ctx} | x^{\tgt+\ctx} \right) / p_\theta \left( y^\ctx | x^\ctx \right)
    \end{equation*}
\end{enumerate}

Our results show that using the flow velocity as the network output and conditional optimal-transport noise schedule (cond-ot) yields superior performance across the models. We note that training FlowNP only on joint distributions (flow:joint) and using it to compute conditional likelihood through the joint/context ratio, achieves a slightly higher likelihood than a FlowNP model that is trained conditioned on contexts directly. This is perhaps expected as a model trained unconditionally dedicates its entire capacity to modeling the joint data distribution, a less demanding task than amortizing the conditioning on all possible context sets.
However, this slightly higher likelihood comes at a cost of requiring auxiliary methods to generate conditional samples. In contrast, conditional training of FlowNP provides slightly lower maximum log-likelihood but is inherently capable of direct, auxiliary-free conditional sampling.

\begin{table}[t!]
\begin{center}
\caption{Target log-likelihood for ablations on three aspects differentiating FlowNP from NDP.}\label{tab:ablation}

\begin{scriptsize}
\begingroup
\renewcommand{\arraystretch}{1.3} 
\begin{tabular}{lccc|cr}
\toprule
Model & network output &  noise schedule & conditioning &  RBF & EMNIST  \\
\midrule
NDP  & clean: $y_1$ & linear-vp: $\alpha_t=t, \beta_t=\sqrt{1-t^2}$ & unconditional & 1.20\tiny{$\pm$0.04} &  1.58\tiny{$\pm$0.02}  \\
diffusion:clean & clean: $y_1$ & linear-vp: $\alpha_t=t, \beta_t=\sqrt{1-t^2}$ & conditional & 1.38\tiny{$\pm$0.01} &  1.64\tiny{$\pm$0.01} \\ 
diffusion:noise & noise: $y_0$ & linear-vp: $\alpha_t=t, \beta_t=\sqrt{1-t^2}$ & conditional & 1.33\tiny{$\pm$0.04} &  1.56\tiny{$\pm$0.01} \\ 
flow:lin-vp & velocity: $y_1-y_0$ & linear-vp: $\alpha_t=t, \beta_t=\sqrt{1-t^2}$ & conditional & 0.41\tiny{$\pm$0.02} &  0.48\tiny{$\pm$0.01} \\
flow:poly2 & velocity: $y_1-y_0$ & polynomial-2: $\alpha_t=t^2, \beta_t=(1-t)^2$ & conditional & 1.08\tiny{$\pm$0.02} &  1.60\tiny{$\pm$0.02} \\
flow:cosine & velocity: $y_1-y_0$ & cosine: $\alpha_t=\sin(\frac{1}{2}\pi t), \beta_t=\cos(\frac{1}{2}\pi t)$ & conditional & 1.22\tiny{$\pm$0.02} &  1.80\tiny{$\pm$0.01} \\
flow:joint & velocity: $y_1-y_0$ & cond-ot: $\alpha_t=t, \beta_t=1-t$ & unconditional & \tighthighlight{green!30}{1.73\tiny{$\pm$0.04}} &  \tighthighlight{green!30}{2.54\tiny{$\pm$0.03}} \\
FlowNP & velocity: $y_1-y_0$ & cond-ot: $\alpha_t=t, \beta_t=1-t$ & conditional & \tighthighlight{green!10}{1.69\tiny{$\pm$0.02}} &  \tighthighlight{green!10}{2.50\tiny{$\pm$0.01}} \\ 
\bottomrule
\end{tabular}
\endgroup
\end{scriptsize}
\end{center}
\hfill
\end{table}

\paragraph{Towards efficient inference.}
The experiments above demonstrate that FlowNP provides expressive posterior modeling and strong predictive performance across a diverse range of Neural Process benchmarks. However, these gains come at the cost of iterative inference. Both posterior sampling and likelihood evaluation require numerically solving the probability flow ODE through multiple network evaluations, making inference substantially more expensive than direct prediction methods. While this cost is acceptable for many applications, it becomes a bottleneck in scenarios that require repeated posterior queries, such as Bayesian optimization, active learning, or uncertainty-aware decision making.

To address this limitation, we next introduce \emph{Direct Flow Neural Processes (D-FlowNP)} in Sec.~\ref{sec:dflownp}, which amortizes the integration process by learning large transitions along the probability flow trajectory. This substantially reduces the number of function evaluations required during inference while preserving the expressive posterior modeling capabilities of FlowNP.

\section{Direct Flow Neural Processes}
\label{sec:dflownp}

\begin{figure}
    \centering
    a) \includegraphics[width=0.9\linewidth]{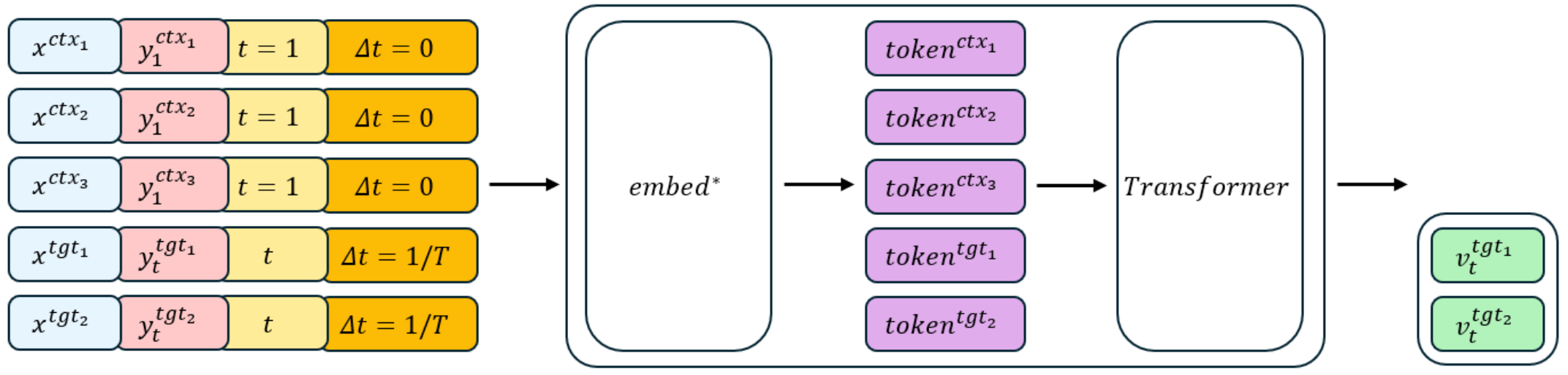} \\
    b) \includegraphics[width=0.6\linewidth]{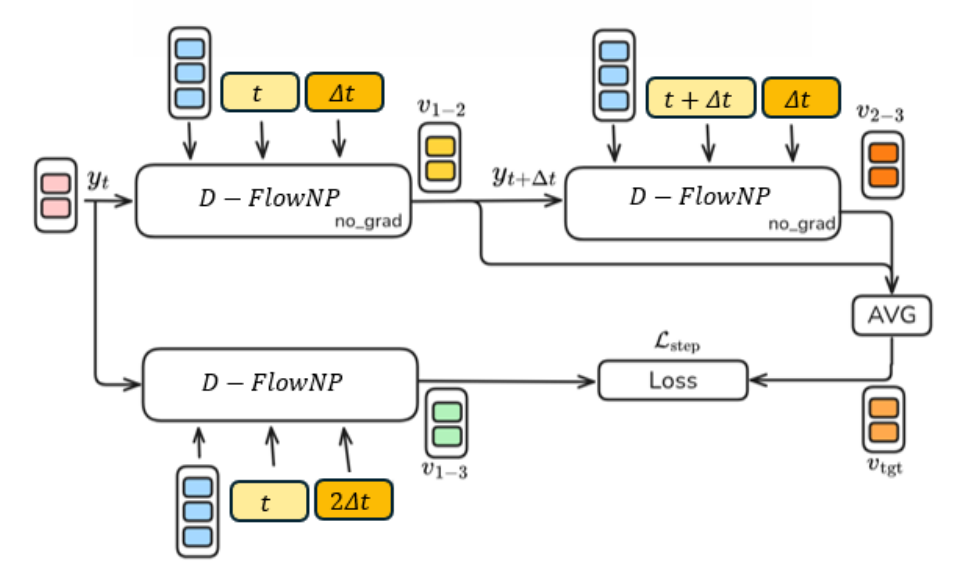}
    \caption{a) D-FlowNP architecture. The model extends FlowNP by replacing the original embedding module with a step-conditioned embedding ($\mathrm{embed}^\ast$), which additionally receives the desired integration step size $\Delta t$ as input. The remainder of the architecture is identical to FlowNP. b) Training D-FlowNP via Step Amortization. The model is trained to minimize the discrepancy between a single coarse step of size $2\Delta t$ (student) and two fine steps of size $\Delta t$ (teacher). This self-consistency objective $\mathcal{L}_\text{step}$ is added to the standard flow matching loss, enabling the model to learn accurate large-step transitions directly.} 
    \label{fig:dflownp_model}
\end{figure}

\subsection{Motivation}
\label{sec:dflownp_motivation}

As shown in the previous section, FlowNP (Sec~\ref{sec:flownp}) models conditional distributions over functions through a time-dependent probability flow, enabling expressive posterior sampling and likelihood evaluation. However, inference requires numerically integrating the learned velocity field from the base distribution ($t=0$) to the posterior distribution ($t=1$). Consequently, generating a single posterior sample requires multiple evaluations of the network, making repeated posterior queries computationally expensive.

Our goal is to retain the expressive posterior modeling capabilities of FlowNP while substantially reducing the computational cost of inference. Specifically, given an arbitrary context set $\mathcal{C}=(x^\ctx,y^\ctx)$ and target locations $x^\tgt$, we seek to generate accurate posterior samples using significantly fewer function evaluations than standard ODE integration.

To achieve this, we introduce \emph{Direct Flow Neural Processes (D-FlowNP)}, which amortizes the probability flow itself by learning large transitions along the trajectory. Rather than relying on many small numerical integration steps during inference, D-FlowNP learns to approximate these larger transitions directly, enabling accurate posterior sampling under a wide range of computational budgets.

\subsection{Method}
\label{sec:dflownp_method}

\subsubsection{Step-Amortized Flow}
\mbox{}\\

While FlowNP amortizes vector field computation, inference remains slow due to ODE integration, where using many small steps is accurate but costly, while fewer large steps are faster but degrade sample quality.

To address this, we propose to extend the principle of amortization to the numerical solver itself. Rather than relying on a generic integrator that is blind to the data distribution, we amortize the integration step by explicitly conditioning the model on the step size $\Delta t$.

Formally, we modify the network to accept the step size as an additional input:
\begin{equation}
    v_\theta(y^\tgt_t, t, 
    \Delta t, x^\tgt, \mathcal{C})
\end{equation}
This allows the model to predict a ``corrected'' velocity that accounts for the discretization error inherent in a step of size $\Delta t$.
In effect, the model learns to approximate the transition operator $y_t \rightarrow y_{t+\Delta t}$ directly.
This enables the use of significantly larger steps, requiring fewer function evaluations to cover the entire flow trajectory without the degradation in sample quality associated with standard solvers.

\subsubsection{Training an Amortized Inference Step}
\label{sec:training}
\mbox{}\\

In order to enable accurate inference with fewer integration steps, we adopt the approach of~\citet{frans2025stepdiffusionshortcutmodels} and augment the loss to minimize the discrepancy between a single coarse step of size $2\Delta t$ and two fine steps of size $\Delta t$ \emph{in velocity space}. 
Concretely, we form a \emph{teacher} velocity model as an exponential moving average (EMA) of the student parameters $v_{\bar{\theta}}$, and use it to define a stable target consisting of two steps of half the size.

Given a state $y_t$ at time $t$ and a step size $\Delta t$, we compute:
\begin{eqnarray}
v_{1-2} &=& v_{\bar{\theta}}\!\left(y^\tgt_t,\, t,\, \Delta t, x^\tgt, \mathcal{C} \right) \\
y^\tgt_{t+\Delta t} &=& y^\tgt_t + \Delta t \,v_{1-2} \\
v_{2-3} &=& v_{\bar{\theta}}\!\left(y^\tgt_{t+\Delta t},\, t+\Delta t,\, \Delta t , x^\tgt, \mathcal{C} \right) \\
v_{\text{tgt}} &=& \tfrac{1}{2}\left(v_{1-2}+v_{2-3}\right)
\end{eqnarray}
The student predicts the coarse step velocity
\begin{equation}
v_{1-3} \;=\; v_{\theta}\!\left(y^\tgt_t,\, t,\, 2\Delta t , x^\tgt, \mathcal{C} \right),
\end{equation}
and we minimize the loss
\begin{equation}
\mathcal{L}_{\text{step}}(\theta)
=
\mathbb{E}_{t,\Delta t}
\big\|
v_{1-3} - sg(v_{\text{tgt}})
\big\|_2^2
\label{eq:shortcut_teacher_velocity}
\end{equation}
where $sg$ denotes a stop-gradient.
The subscripts $1$, $2$ and $3$ refer to the times $t$, $t+\Delta t$ and $t+2\Delta t$. Since $v_{\text{tgt}}$ is the average of the two teacher velocities, one step of size $2\Delta t$ with velocity $v_{\text{tgt}}$ reaches the same state as the two teacher steps, so the student learns to take in one step what the teacher takes in two. The teacher is initialized as a copy of the student and receives no gradients.

By conditioning on $\Delta t$, the model learns to follow the flow manifold's curvature directly; as visualized in Appendix~\ref{app:shortcuts}, this allows D-FlowNP to accurately `shortcut' the trajectory where standard solver steps would otherwise diverge.

\paragraph{Final objective.}
The step loss is combined with the standard flow-matching
loss, evaluated with fixed step-size conditioning
$\Delta t_{\mathrm{base}}=1/T_{\mathrm{base}}$:
\[
\mathcal{L}_{\mathrm{base}}(\theta)
=
\mathbb{E}\left[
\left\|
v_\theta(y^\tgt_t,t,\Delta t_{\mathrm{base}},
x^\tgt,\mathcal{C})
-
(y^\tgt_1-y^\tgt_0)
\right\|_2^2
\right].
\]
Here, $T_{\mathrm{base}}=128$ is a fixed training parameter, distinct from the inference step count $T$.
The combined training objective is
\begin{equation}
\mathcal{L}(\theta)
=
\mathcal{L}_{\mathrm{base}}(\theta)
+
\mathcal{L}_{\mathrm{step}}(\theta).
\end{equation}

Figure~\ref{fig:dflownp_model} depicts the training process of step amortization.

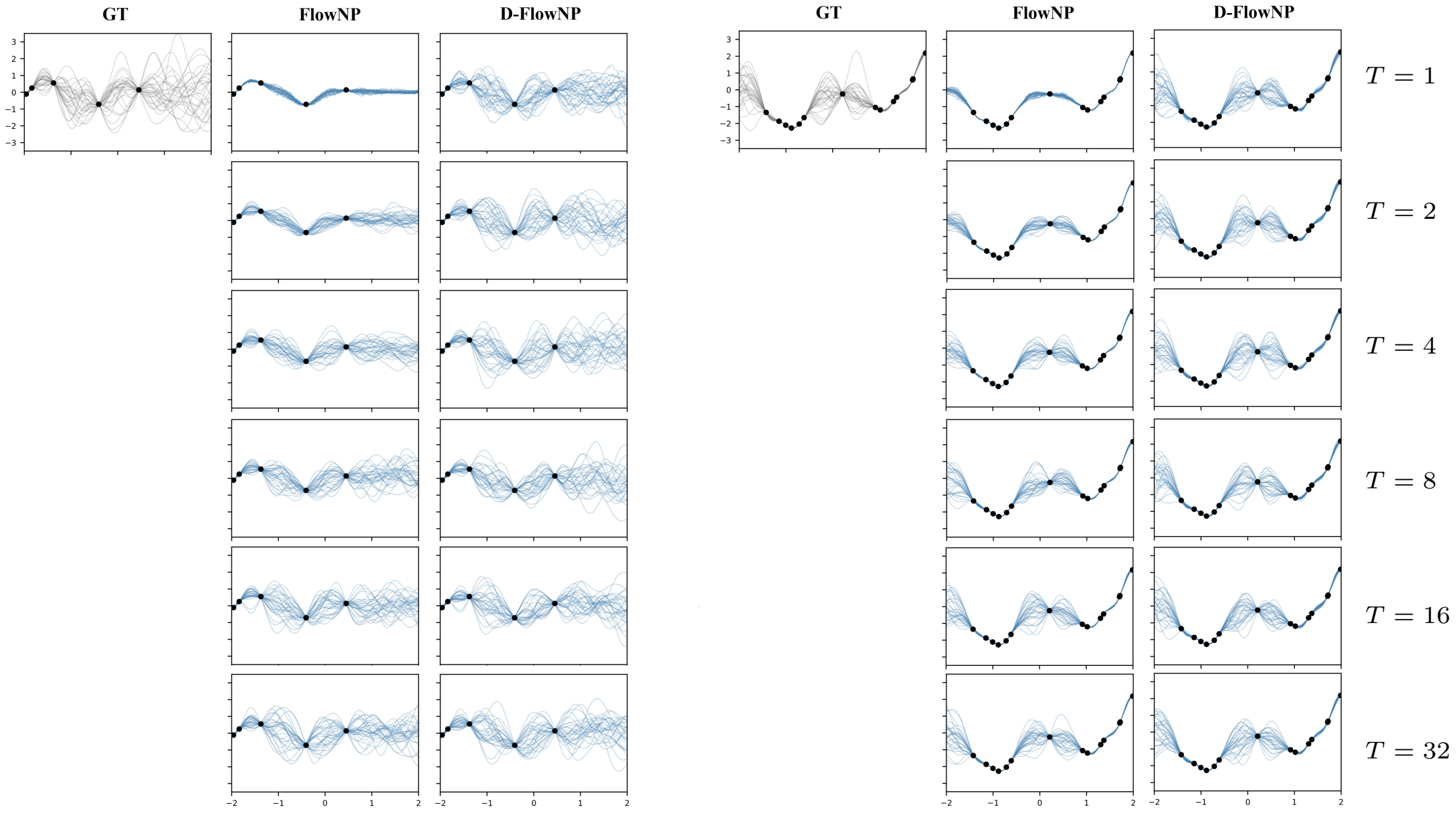
\begin{figure*}
    \centering
        \begin{tikzpicture}
          \node[anchor=south west, inner sep=0] (img) at (0,0)
            {\includegraphics[width=0.9\linewidth]{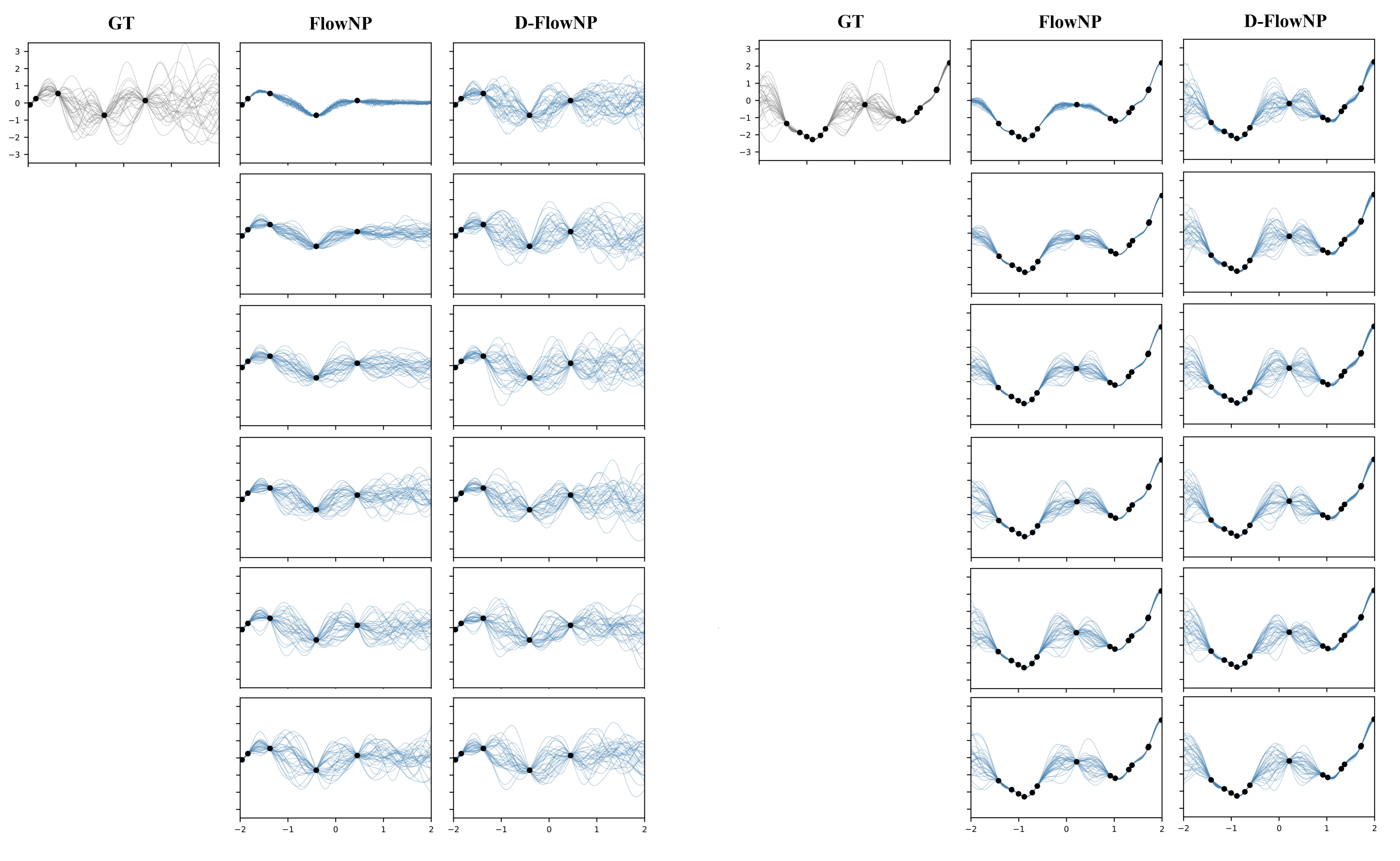}};
          \begin{scope}[x={(img.south east)}, y={(img.north west)}]
            \def\xlab{0.99}
            \def\ytop{0.90}
            \def\ystep{0.16}

            \node[anchor=west,font=\scriptsize] at (\xlab, \ytop-0*\ystep) {$T=1$};
            \node[anchor=west,font=\scriptsize] at (\xlab, \ytop-1*\ystep) {$T=2$};
            \node[anchor=west,font=\scriptsize] at (\xlab, \ytop-2*\ystep) {$T=4$};
            \node[anchor=west,font=\scriptsize] at (\xlab, \ytop-3*\ystep) {$T=8$};
            \node[anchor=west,font=\scriptsize] at (\xlab, \ytop-4*\ystep) {$T=16$};
            \node[anchor=west,font=\scriptsize] at (\xlab, \ytop-5*\ystep) {$T=32$};

            \def\lmar{0.06}
            \def\rmar{0.02}
            \def\yhdr{1.01}

            \pgfmathsetmacro{\xcolA}{\lmar + 0.3*(1-\lmar-\rmar)}
            \pgfmathsetmacro{\xcolB}{\lmar + 0.75*(1-\lmar-\rmar)}

          \end{scope}
        \end{tikzpicture}
    \caption{1D Gaussian Process Regression. Posterior samples from FlowNP and D-FlowNP conditioned on the same context sets. Rows correspond to different numbers of inference steps $T$, equivalent to the number of function evaluations (NFE) for the Euler solver used here. While FlowNP samples degrade into noise, lose coherence and collapse to the mean at low NFE, D-FlowNP maintains higher-quality, smoother and more diverse function samples even at $T=1$ (NFE=1).}
    \label{fig:gp_sc}
\end{figure*}

\subsubsection{Implementation}
\paragraph{Architecture and inference cost.}

The network backbone remains identical to FlowNP, namely, a transformer network where each token encodes one context or target point $(x,y)$, we only modify the input layer's projection dimension to accommodate the scalar step size $\Delta t$.

Consequently, our inference-time procedure has the same computational cost as FlowNP for a given number of solver steps T, which corresponds to the number of function evaluations (NFE) for the Euler solver used in our main experiments.

The only additional cost introduced by D-FlowNP occurs during training, due to the extra forward passes required to construct the teacher-consistent step target in Eq.~\eqref{eq:shortcut_teacher_velocity}.

\paragraph{Discrete step sizes.}
For step amortization, we restrict the integration step sizes to a dyadic set
\begin{equation}
\Delta t \in \left\{ \tfrac{1}{2}, \tfrac{1}{4}, \tfrac{1}{8}, \ldots, \tfrac{1}{256}\right\}
= \left\{2^{-n}\right\}_{n=1}^{8}.
\end{equation}
At each training iteration, we sample $\Delta t$ uniformly from this set.
Given a sampled step size $\Delta t$, we sample the flow time $t$ on a grid that is compatible with the step,
\begin{equation}
t \sim \mathrm{U}\left(\left\{0, 2\Delta t, 4\Delta t, \ldots, 1-2\Delta t\right\}\right),
\end{equation}
so that both $t$ and $t+2\Delta t$ remain valid times in $[0,1]$.
This ensures the teacher construction (two steps) is well-defined and avoids boundary effects near $t=0$ and $t=1$.

\paragraph{Training procedure.}
During training, each function uses randomly sampled $(t,\Delta t)$ pairs as above.
We optimize the combined objective
$\mathcal{L}(\theta)=\mathcal{L}_{\text{base}}(\theta)+\mathcal{L}_{\text{step}}(\theta)$,
where $\mathcal{L}_{\text{base}}$ uses fixed step-size conditioning
$\Delta t_{\mathrm{base}}=1/128$, while $\mathcal{L}_{\text{step}}$ uses sampled
dyadic student step sizes, and trains the model to perform larger jumps using an EMA teacher.

\paragraph{Inference procedure.}
At inference time, we choose the number of solver steps as $T=2^n$ with $n\in\{0,1,\ldots,7\}$ and use a fixed step size $1/T$, which corresponds to the student step $2\Delta t$ above.
We then integrate from $t=0$ to $t=1$ using the same solver as FlowNP, but with the velocity field explicitly conditioned on the chosen $\Delta t$.

More implementation details are available in Appendix~\ref{app:impl}.

\paragraph{Scope of acceleration.}
D-FlowNP is designed and evaluated for accelerated posterior
sampling. FlowNP likelihood estimation instead requires
integrating the continuous velocity field together with its
divergence through the instantaneous change-of-variables
formula. The shortcut objective learns finite-step transitions
for sampling and does not directly provide the corresponding
density correction. Consequently, accurate few-step sampling
does not imply accurate few-step likelihood evaluation, and
we do not claim likelihood acceleration for D-FlowNP. Step amortization does, however, preserve the likelihood itself: evaluated with the fixed base step size and fine integration, as in FlowNP, D-FlowNP attains a target log-likelihood of $3.20 \pm 0.04$ on the 1D GP, against $2.78 \pm 0.02$ for FlowNP, and $-1.148 \pm 0.001$ against $-1.150 \pm 0.002$ on the 2D GP (four training runs each).
\subsection{Experimental Setup}
\label{sec:dflownp_exp}

\begin{figure}[tbp]
    \centering

    \def\imgw{0.6\linewidth}

    \begin{tikzpicture}
      \node[anchor=south west, inner sep=0] (img) at (0,0)
        {\includegraphics[width=\imgw]{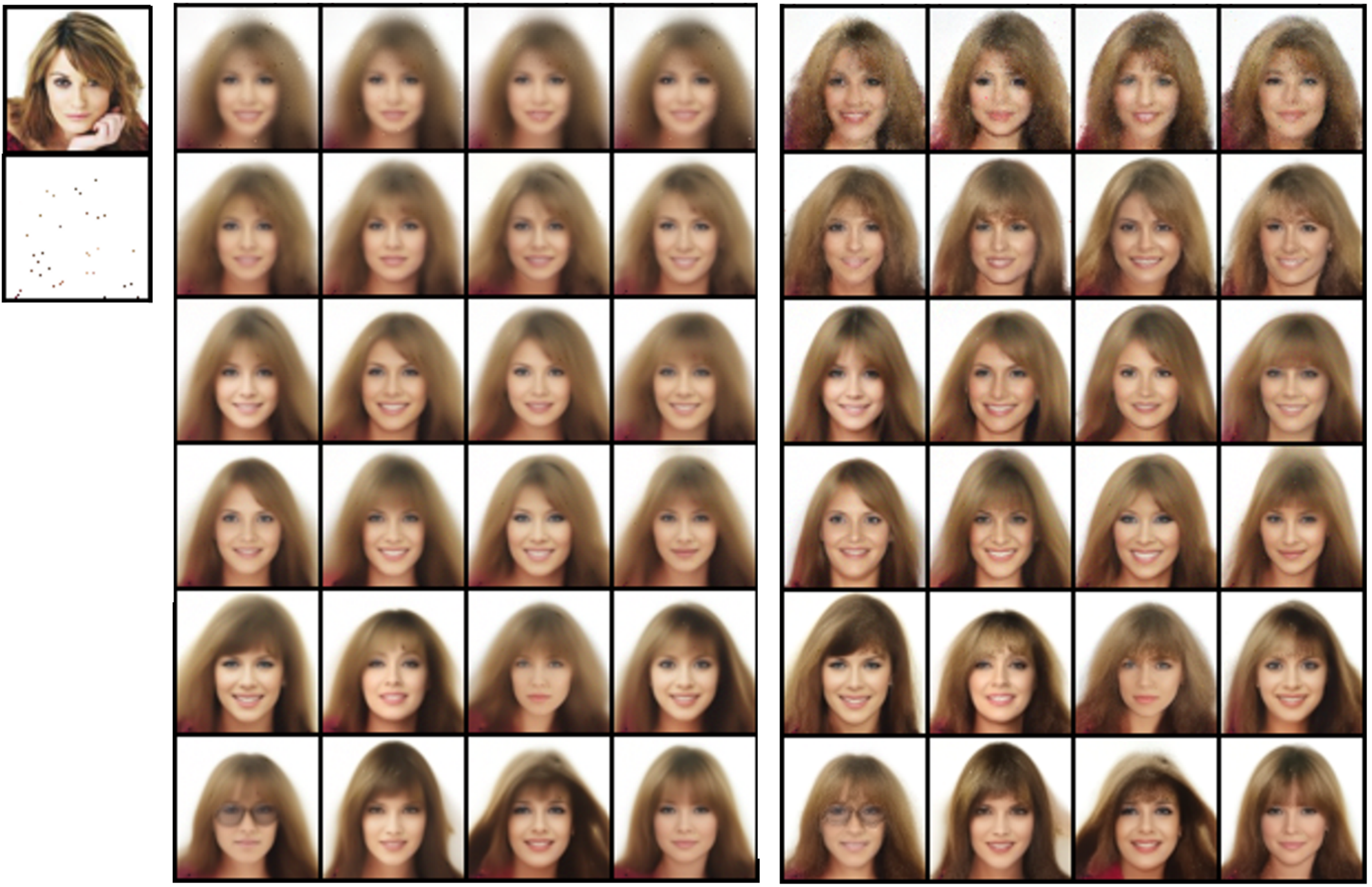}};

      \begin{scope}[x={(img.south east)}, y={(img.north west)}]

        \def\lmar{0.02}
        \def\rmar{0.02}
        \def\yhdr{1.006} 

        \pgfmathsetmacro{\xcolA}{\lmar + 0.30*(1-\lmar-\rmar)}
        \pgfmathsetmacro{\xcolB}{\lmar + 0.75*(1-\lmar-\rmar)}

        \node[anchor=base, font=\scriptsize\bfseries] at (\xcolA,\yhdr) {FlowNP};
        \node[anchor=base, font=\scriptsize\bfseries] at (\xcolB,\yhdr) {D-FlowNP};

        \def\xlab{0.99}   
        \def\ytop{0.90}
        \def\ystep{0.16}

        \node[anchor=west,font=\scriptsize] at (\xlab, \ytop-0*\ystep) {$T=1$};
        \node[anchor=west,font=\scriptsize] at (\xlab, \ytop-1*\ystep) {$T=2$};
        \node[anchor=west,font=\scriptsize] at (\xlab, \ytop-2*\ystep) {$T=4$};
        \node[anchor=west,font=\scriptsize] at (\xlab, \ytop-3*\ystep) {$T=8$};
        \node[anchor=west,font=\scriptsize] at (\xlab, \ytop-4*\ystep) {$T=16$};
        \node[anchor=west,font=\scriptsize] at (\xlab, \ytop-5*\ystep) {$T=32$};

      \end{scope}
    \end{tikzpicture}

    \caption{CelebA Image Completion. Target predictions conditioned on sparse context pixels. As the number of solver steps $T$ decreases, standard FlowNP produces increasingly blurry samples and exhibits mode collapse. D-FlowNP preserves high-frequency detail and sample diversity even in the single-step setting.}
    \label{fig:dflownp_celeba}
\end{figure}
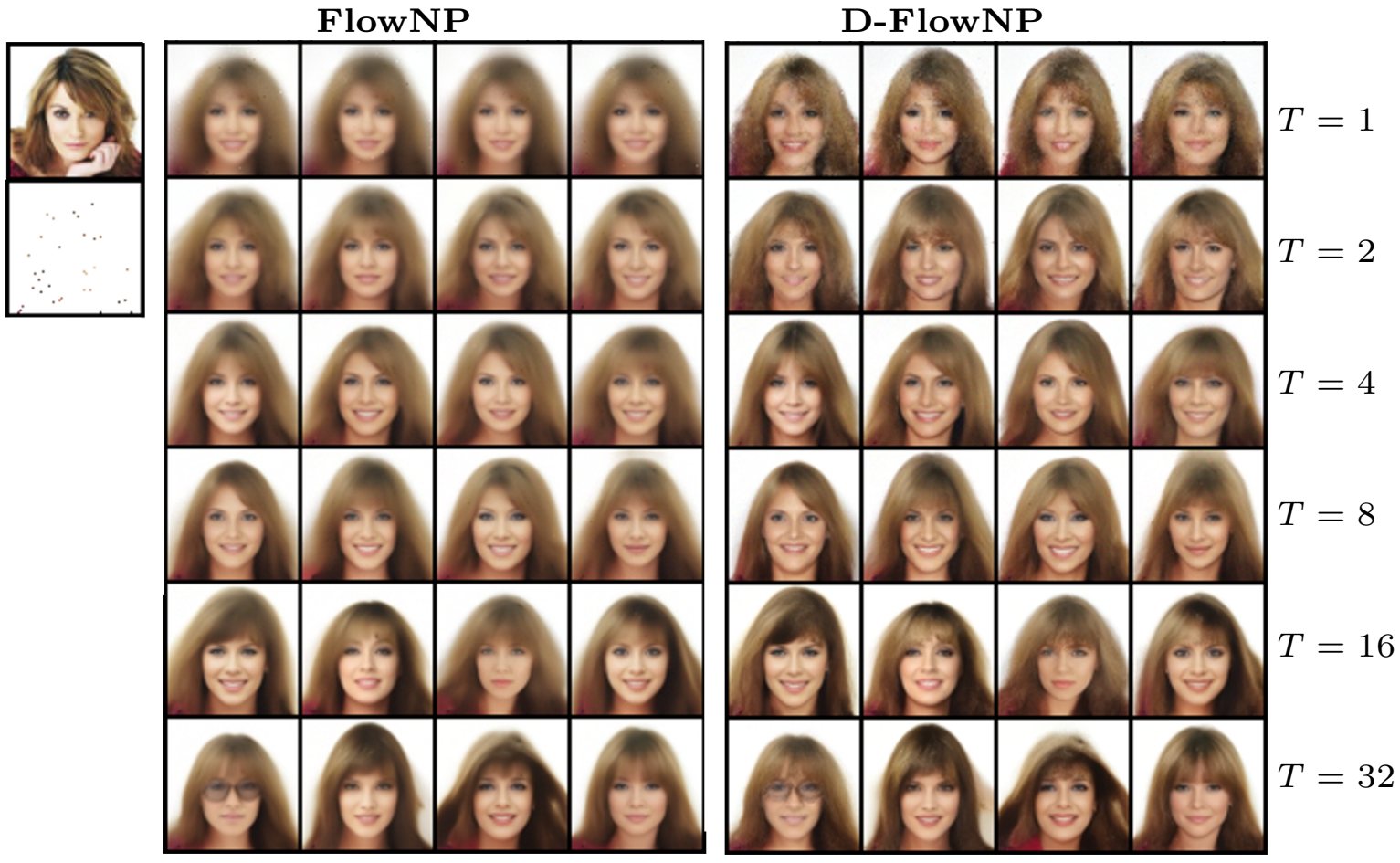

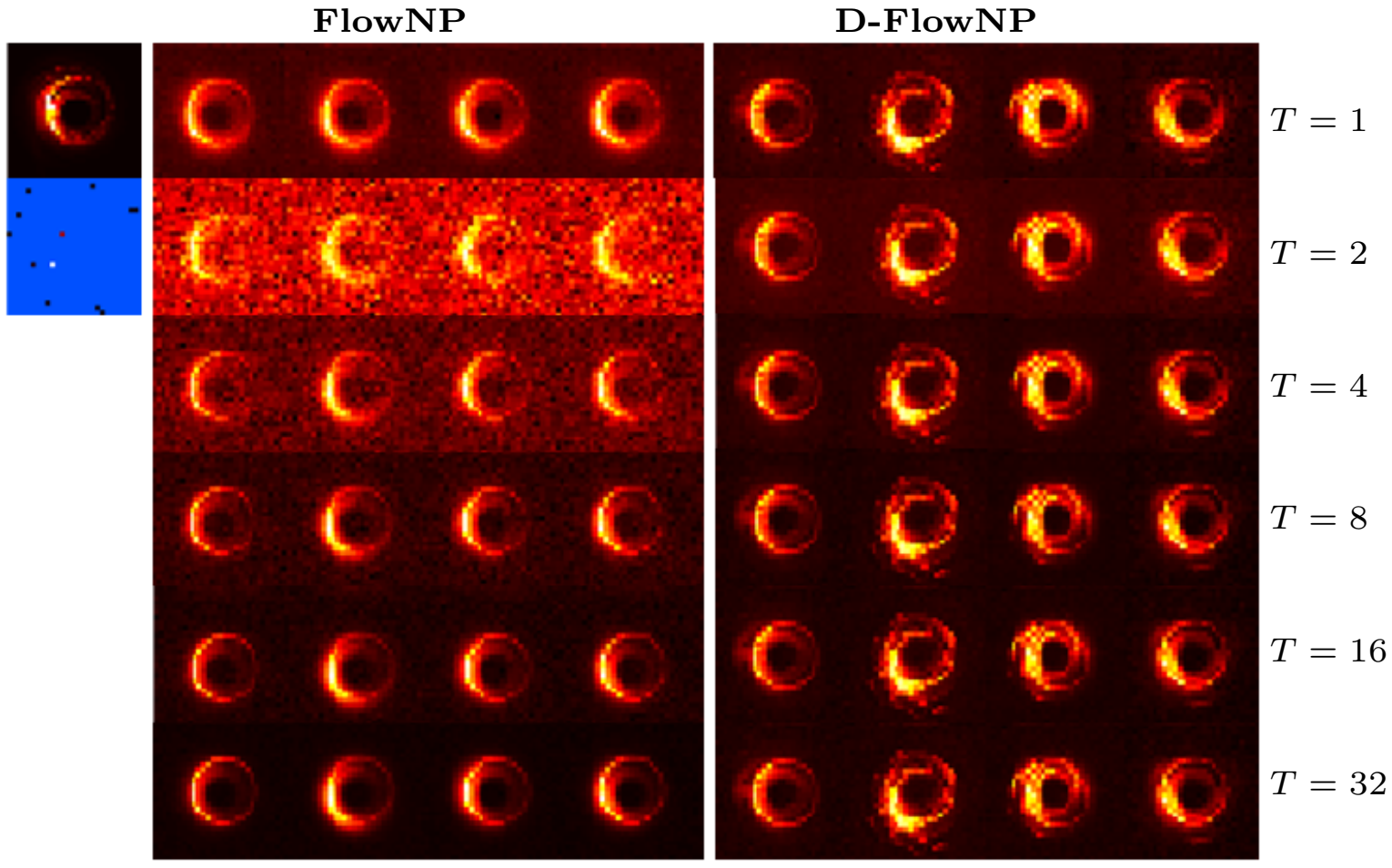
\begin{figure}[tbp]
    \centering

    \def\imgw{0.6\linewidth}

    \begin{tikzpicture}
      \node[anchor=south west, inner sep=0] (img) at (0,0)
        {\includegraphics[width=\imgw]{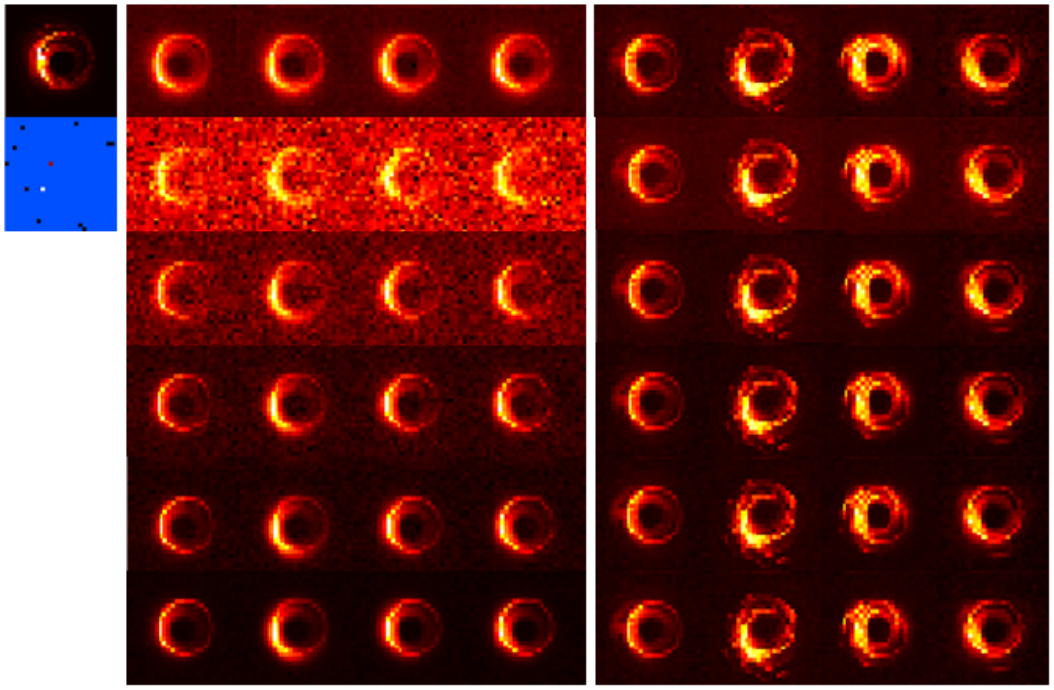}};

      \begin{scope}[x={(img.south east)}, y={(img.north west)}]

        \def\lmar{0.02}
        \def\rmar{0.02}
        \def\yhdr{1.006} 

        \pgfmathsetmacro{\xcolA}{\lmar + 0.30*(1-\lmar-\rmar)}
        \pgfmathsetmacro{\xcolB}{\lmar + 0.75*(1-\lmar-\rmar)}

        \node[anchor=base, font=\scriptsize\bfseries] at (\xcolA,\yhdr) {FlowNP};
        \node[anchor=base, font=\scriptsize\bfseries] at (\xcolB,\yhdr) {D-FlowNP};

        \def\xlab{0.99}   
        \def\ytop{0.90}
        \def\ystep{0.16}

        \node[anchor=west,font=\scriptsize] at (\xlab, \ytop-0*\ystep) {$T=1$};
        \node[anchor=west,font=\scriptsize] at (\xlab, \ytop-1*\ystep) {$T=2$};
        \node[anchor=west,font=\scriptsize] at (\xlab, \ytop-2*\ystep) {$T=4$};
        \node[anchor=west,font=\scriptsize] at (\xlab, \ytop-3*\ystep) {$T=8$};
        \node[anchor=west,font=\scriptsize] at (\xlab, \ytop-4*\ystep) {$T=16$};
        \node[anchor=west,font=\scriptsize] at (\xlab, \ytop-5*\ystep) {$T=32$};

      \end{scope}
    \end{tikzpicture}


    \caption{Black Hole Imaging. Reconstruction of simulated black hole disks from sparse data. D-FlowNP successfully reconstructs coherent and diverse ring structures even at $T=1$, whereas the baseline samples degrade significantly with lower $T$.}
    \label{fig:Blackhole}
\end{figure}

We validate D-FlowNP across four diverse datasets, spanning synthetic Gaussian processes, natural images, and complex physical simulations. For each domain, we compare D-FlowNP against a baseline FlowNP with an identical backbone architecture to isolate the impact of the amortization objective. 
Detailed model configurations and hyperparameter settings are provided in Appendices~\ref{app:impl}--\ref{app:bo}.

\paragraph{Gaussian Processes (GP)} We first use synthetic datasets of functions sampled from GP priors \cite{rasmussen2006gaussian} with an \textbf{RBF} kernel with fixed hyperparameters (length scale $0.25$, unit output scale, observation noise $2\times10^{-3}$), for $f:\mathbb{R}^1 \to \mathbb{R}^1$ (1D) and $f:\mathbb{R}^2 \to \mathbb{R}^1$ (2D). For every function, at most $50$ points are sampled, with $3$ to $46$ context points. These points are partitioned into context and target sets, testing the model's capacity to quantify uncertainty and preserve structural priors (e.g., smoothness) under variable-sized observations.\paragraph{CelebA Images} Following standard NP benchmarks, we treat the CelebA dataset \cite{liu2015faceattributes} as a distribution of continuous functions $f:\mathbb{R}^2 \to \mathbb{R}^3$ mapping $64 \times 64$ pixel coordinates to RGB values. During training, we sample context sizes $n_c$ uniformly from $[10, N/4]$ and target sets $n_t = N/3$ from a shared random ordering. This controlled overlap setup evaluates the model's ability to maintain high-frequency facial features and sample diversity.

\paragraph{Scientific Simulations} We further assess the method on two 2D physical fields ($f:\mathbb{R}^2 \to \mathbb{R}^1$) represented as $28 \times 28$ grids: (1) \textbf{Navier-Stokes} fluid velocity fields \cite{shi2025meshinformedneuraloperator} and (2) simulated \textbf{Black Hole} accretion disks \cite{karras_blackhole_dnn_github}. The training sets consist of 50,000 (Navier-Stokes) and 28,000 (black hole) fields. Following the GP partitioning protocol, we evaluate conditional reconstruction of these simulated fields from sparse observations, assessing predictive accuracy,
uncertainty calibration, and sample diversity.
The acceleration concerns the learned probability-flow sampler, rather than the physical simulator used to generate the data.

\paragraph{Evaluation metrics} We evaluate sample quality using metrics appropriate to the available ground-truth information. For the GP experiments, where samples from the true posterior are available, we measure distributional agreement using Maximum Mean Discrepancy (MMD; lower is better), together with sample Precision and Recall (higher is better), which quantify sample fidelity and posterior coverage, respectively. For the Navier–Stokes and black-hole datasets, only one ground-truth target is available for each context set. We therefore report Calibration Error, which measures agreement between predicted and empirical uncertainty levels; Coverage, defined as the minimum RMSE among the generated samples; Diversity, measured by the standard deviation across samples; and a Coverage–Diversity Score that jointly rewards accurate and diverse posterior samples. Full definitions are provided in Appendix~\ref{app:metrics}.

\begin{figure*}[!t]
    \centering
    \includegraphics[width=0.8\linewidth]{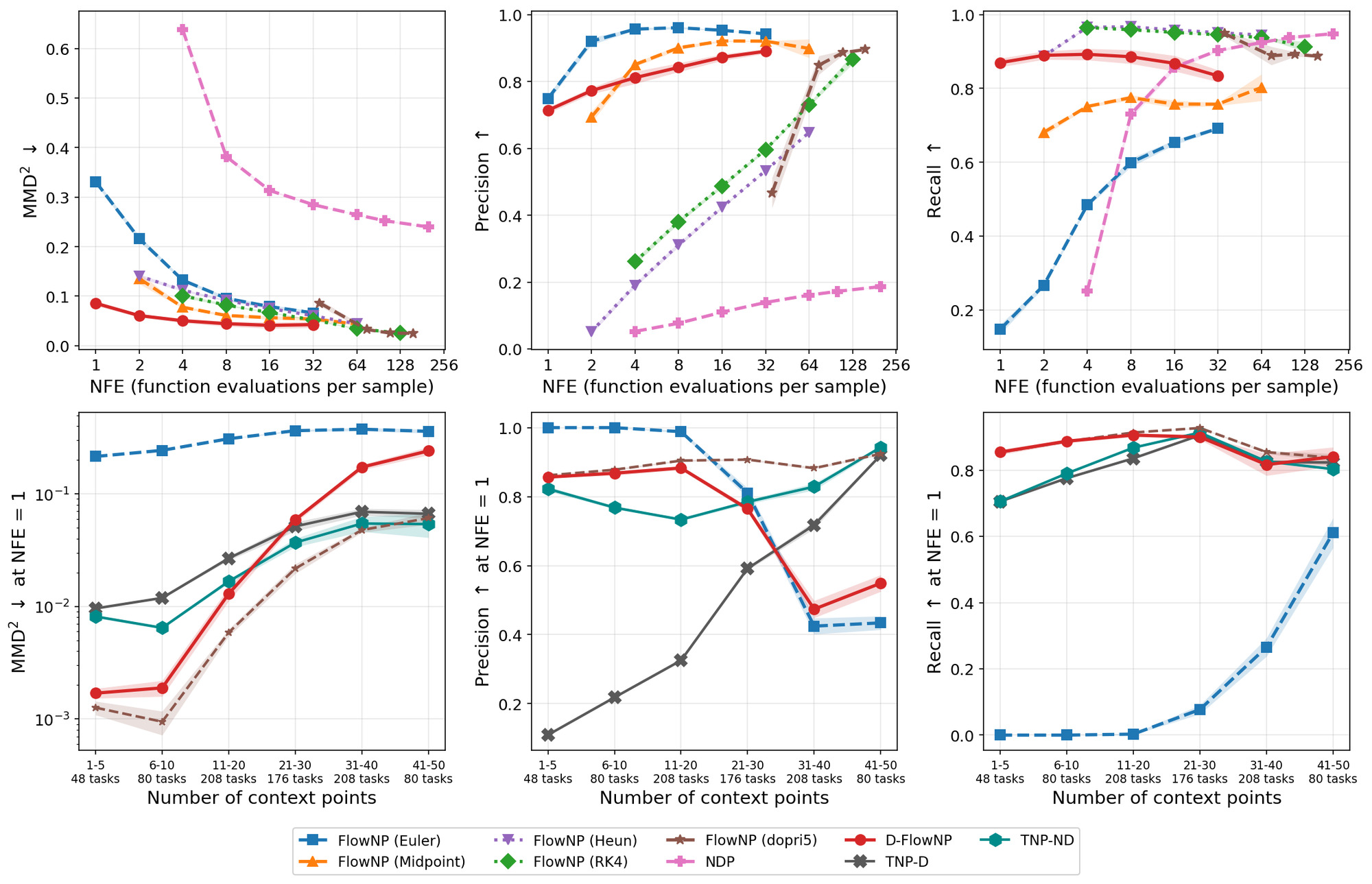}
    \caption{Efficiency-quality tradeoff on the 1D GP. Top: MMD, Precision and Recall as a function of NFE. D-FlowNP achieves the lowest MMD among the numerical solvers at low NFE. It maintains high Recall (diversity) even at $T=1$, whereas baseline solvers suffer from integration drift or mode-collapse. Bottom: the same metrics at NFE$=1$ as a function of the number of context points (bins of the test tasks), for D-FlowNP ($T=1$), FlowNP (Euler, $T=1$) and the single-pass baselines TNP-D and TNP-ND, with FlowNP using the adaptive dopri5 solver as a reference (MMD on a logarithmic scale). Curves show the mean over four independent training runs and shaded bands $\pm 1$ standard deviation; the standard deviations are small (in the top row, median 0.003 for MMD and 0.006 for Precision and Recall), so many bands are narrower than the markers.}
    \label{fig:pareto_main}
\end{figure*}

\paragraph{Runs and baselines} The efficiency results in Figures~\ref{fig:pareto_main}, \ref{fig:cross_domain_pareto} and~\ref{fig:wallclock_analysis} report the mean and standard deviation over four independent training runs of FlowNP, D-FlowNP and NDP, evaluated on the same fixed test tasks, context sets and sampling seeds. As single-pass baselines we add TNP-D and TNP-ND~\citep{nguyen2022transformer}, trained on the same data with the same training budget as FlowNP. On Navier-Stokes and black-hole imaging, D-FlowNP is trained for 400 epochs instead of 200. FlowNP trained for 400 epochs does not close the gap (Appendix~\ref{app:loss}). More details are given in Appendix~\ref{app:single_pass}.


\subsection{Analysis}
\label{sec:dflownp_analysis}

\subsubsection{Sampling Quality}
\label{sec:sampling_qual}
\mbox{}\\

We evaluate the generative performance of D-FlowNP across varying computational budgets $T$. In standard FM models, reducing $T$ introduces integration drift that manifests as noise, blurriness, or mode collapse. D-FlowNP is designed to maintain sample fidelity even at $T=1$ by learning the manifold curvature directly.
\paragraph{Low-Dimensional Regression} On 1D GP tasks, baseline FlowNP samples exhibit significant degradation as $T$ decreases; integration error causes trajectories to diverge from the true posterior, resulting in noisy functions that violate the GP prior's smoothness (see Fig.~\ref{fig:gp_sc}). Furthermore, the sample variance artificially tightens, underestimating uncertainty. In contrast, D-FlowNP produces coherent, smooth samples with consistent predictive variance across all values of $T$, effectively correcting for discretization error.

This degradation persists even when employing higher-order numerical solvers; as shown in Appendix~\ref{app:solver_comp}, while solvers such as Midpoint and RK4 improve trajectory accuracy at higher budgets, they still produce poor samples at their lowest budgets (one step, i.e.\ NFE$=2$ for Midpoint and NFE$=4$ for RK4), whereas D-FlowNP produces coherent samples with a single evaluation.

\paragraph{High-Dimensional and Physical Fields}
Across image generation on CelebA and physical domains such as Navier--Stokes and black-hole imaging, standard FlowNP exhibits increasingly mean-seeking behavior as the number of solver steps decreases, resulting in blurry samples and a loss of high-frequency structural detail. D-FlowNP substantially mitigates this degradation, producing sharper and more diverse samples even at $T=1$. As shown in Figure~\ref{fig:dflownp_celeba}, D-FlowNP preserves fine facial details and sample diversity in the low-$T$ regime, whereas FlowNP produces increasingly blurry and over-smoothed completions. This improvement is also reflected in FID: at $T=1$, D-FlowNP achieves 64.65 compared with 115.42 for FlowNP, and at $T=2$ it achieves 33.70 compared with 57.28; the complete results are reported in Appendix~\ref{app:grids}. Similarly, in Figure~\ref{fig:Blackhole}, FlowNP tends toward sample averaging at low step counts, while D-FlowNP generates a diverse set of coherent ring configurations. Additional qualitative grids for CelebA, Navier--Stokes, and black-hole imaging are provided in Appendix~\ref{app:grids}.


\subsubsection{Quantitative Benchmarking and Tradeoffs}
\label{sec:quant_bench}
\mbox{}\\

To evaluate the efficiency-quality tradeoff of flow amortization, we compare D-FlowNP against a baseline FlowNP with standard numerical solvers (Euler, Midpoint, RK4) and the Neural Diffusion Process (NDP) \citep{dutordoir2023neural} baseline. All efficiency comparisons in this section concern posterior sample generation. We do not evaluate few-step likelihood estimation for D-FlowNP.

\paragraph{Efficiency-Quality Pareto Fronts}
We characterize the relationship between computational budget and generative quality using Maximum Mean Discrepancy (MMD) and Precision/Recall metrics (Fig.~\ref{fig:pareto_main}). In the low-NFE regime ($\mathrm{NFE} \le 4$), D-FlowNP achieves lower MMD than both iterative numerical solvers and the diffusion-based NDP, in each of four independent training runs. Notably, one D-FlowNP step ($T=1$, NFE$=1$) achieves
lower MMD and higher Precision than one RK4 step
($T=1$, NFE$=4$), while requiring one-quarter
as many network evaluations.

\paragraph{Single-pass baselines}
Single-pass variants of the Transformer Neural Process, TNP-D and TNP-ND~\citep{nguyen2022transformer}, predict a Gaussian distribution over the targets in one forward pass (NFE$=1$); TNP-D samples each target independently, while TNP-ND models their joint covariance. Such models perform well when the posterior over the targets is close to Gaussian and narrow, so that its covariance is easy to fit or the targets are nearly independent, but less so when the posterior is wide. The bottom row of Figure~\ref{fig:pareto_main} shows this on the 1D GP task by splitting the test tasks by the number of context points. With up to 20 context points, where the posterior is wide, D-FlowNP at $T=1$ attains a lower MMD than both TNP variants (with 1--5 context points, $0.0017$ vs.\ $0.0096$ for TNP-D and $0.0081$ for TNP-ND), together with higher Precision and Recall, and with up to 10 context points its MMD is close to that of the adaptive dopri5 solver. TNP-D has a much lower Precision there ($0.11$--$0.33$), because its independently sampled targets do not form coherent functions (Figure~\ref{fig:gp1d_samples_tnp} in Appendix~\ref{app:single_pass}). With more than 20 context points, where the posterior is narrow, both TNP variants attain a lower MMD than one D-FlowNP step, which overestimates the posterior variance, and with more than 30 context points also a higher Precision. More D-FlowNP steps reduce this gap. 

\begin{figure}[tbp]
    \centering
    \begin{subfigure}[b]{0.8\textwidth}
        \includegraphics[width=\textwidth]{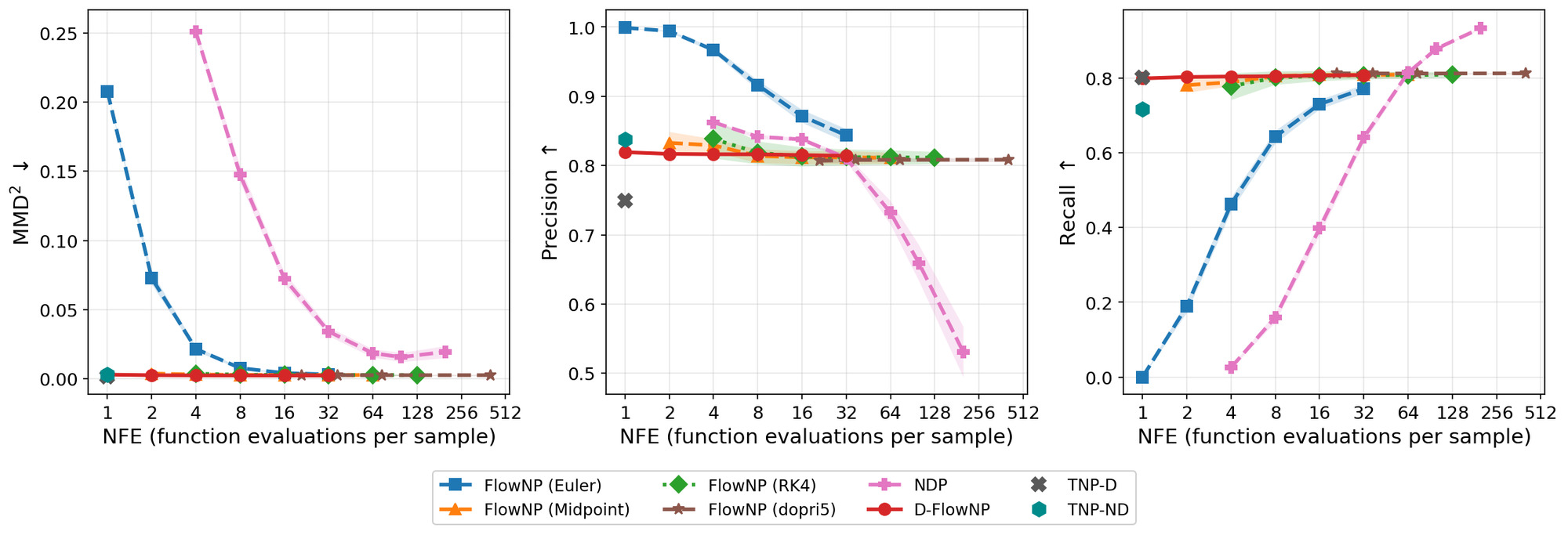}
        \caption{2D GP Metrics}
        \label{fig:pareto_2d}
    \end{subfigure}
    \hfill
    \begin{subfigure}[b]{1.0\textwidth}
        \includegraphics[width=\textwidth]{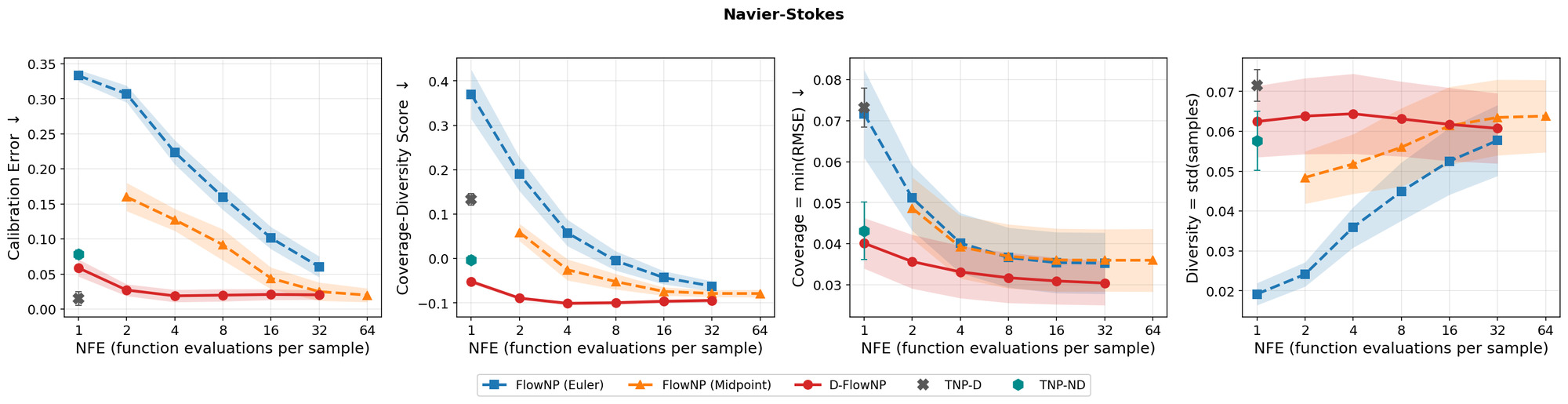}
        \caption{Navier-Stokes Metrics}
        \label{fig:pareto_ns}
    \end{subfigure}
    \vskip\baselineskip
    \begin{subfigure}[b]{1.0\textwidth}
        \includegraphics[width=\textwidth]{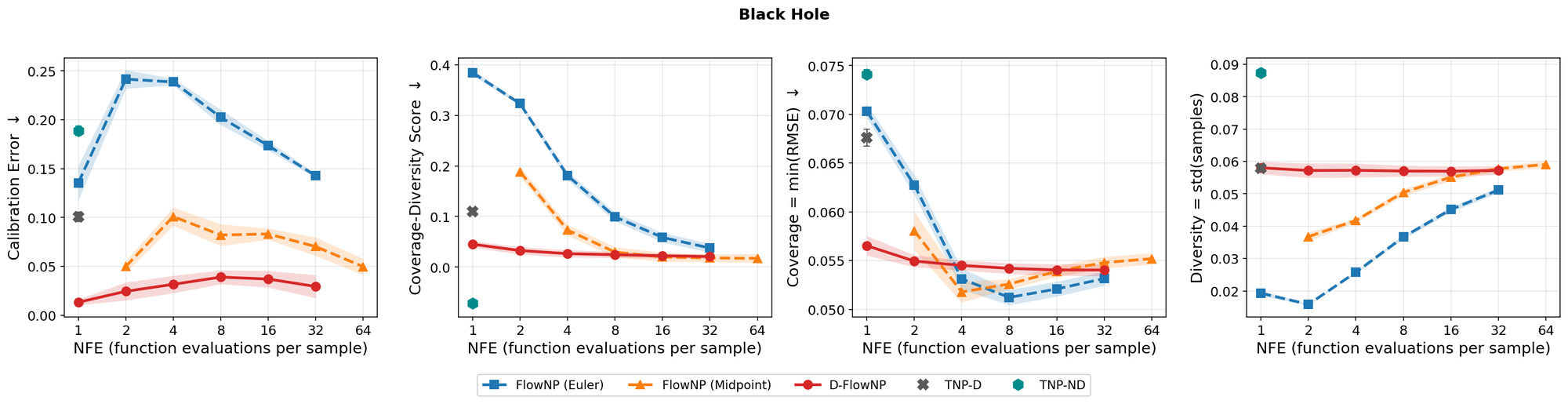}
        \caption{Black Hole Imaging Metrics}
        \label{fig:pareto_bh}
    \end{subfigure}
    \caption{Cross-domain efficiency--quality tradeoffs on (a) 2D Gaussian processes, (b) Navier-Stokes reconstruction, and (c) black-hole imaging. Across domains, D-FlowNP provides improved posterior quality in the low-computational-budget regime. Curves show the mean over four independent training runs and shaded bands $\pm 1$ standard deviation; the standard deviations are small (median 0.0004 for MMD and 0.009 for Precision and Recall in (a), and a median of at most 0.013 for every metric in (b) and (c)), so many bands are narrower than the markers. TNP-D and TNP-ND are single-pass (NFE=1) Gaussian baselines. They are comparable to D-FlowNP at $T=1$ on the Gaussian 2D GP task, while on the non-Gaussian tasks (b, c) D-FlowNP at $T=1$ is better on most metrics.}
\label{fig:cross_domain_pareto}
\end{figure}

\paragraph{Cross-domain performance} Figure~\ref{fig:cross_domain_pareto} shows that the low-NFE advantage of D-FlowNP extends beyond the 1D GP setting. On the 2D GP task, D-FlowNP maintains low MMD together with stable Precision and Recall at one and two function evaluations, whereas one Euler step collapses the samples onto the posterior mean and NDP requires many more steps to recover comparable posterior coverage. The Precision of the FlowNP solvers decreases with NFE because samples collapsed toward the posterior mean have a high Precision but a low Recall. As more steps spread the samples out, both metrics approach those of the dopri5 reference. On Navier-Stokes and black-hole imaging, D-FlowNP similarly achieves substantially lower Calibration Error and Coverage–Diversity Score in the low-NFE regime. It also maintains competitive best-sample Coverage while avoiding the loss of sample diversity exhibited by the baseline solvers. Figure~\ref{fig:cross_domain_pareto} also includes the single-pass Gaussian baselines TNP-D and TNP-ND. On the 2D GP task, whose posterior is Gaussian, they are comparable to D-FlowNP at $T=1$: TNP-D reaches a lower MMD ($0.0014$ vs.\ $0.0031$) with a lower Precision, and TNP-ND a similar MMD with a lower Recall. On the non-Gaussian Navier-Stokes and black-hole tasks, which a Gaussian predictive distribution cannot represent, D-FlowNP at $T=1$ is better on most metrics, with a Coverage at least as good as both baselines and a much lower Calibration Error on black-hole imaging ($0.013$ vs.\ $0.099$ and $0.189$). The two exceptions follow from what the metrics reward: the independent per-pixel samples of TNP-D give the lowest per-point Calibration Error on Navier-Stokes, and the over-dispersed samples of TNP-ND the lowest Coverage--Diversity Score on black-hole imaging, both with the worst Coverage. These results indicate that step amortization improves not only individual reconstruction quality but also the calibration and diversity of the predicted posterior.

\paragraph{Inference Latency and Capacity Tradeoffs}
Beyond discretization steps, we evaluate performance against actual wall-clock inference time to ensure the overhead of step-conditioning is negligible. As shown in Appendix~\ref{app:wallclock}, D-FlowNP's low-NFE advantage holds when measured in milliseconds, confirming its utility for latency-sensitive applications. At high budgets ($\mathrm{NFE} \geq 32$), higher-order solvers such as RK4 reach a lower MMD than D-FlowNP. This reflects an inherent architectural tradeoff: since the backbone is identical, D-FlowNP must allocate a portion of its representational capacity to learn the large-step shortcut mappings in addition to the instantaneous velocity field. However, in the low-budget settings often required for sequential decision-making loops, D-FlowNP provides the best quality-to-speed tradeoff among the iterative samplers tested.

\subsection{Application}
\label{dflownp_downstream}

\begin{figure*}[t]
    \centering
    \includegraphics[width=0.73\linewidth]{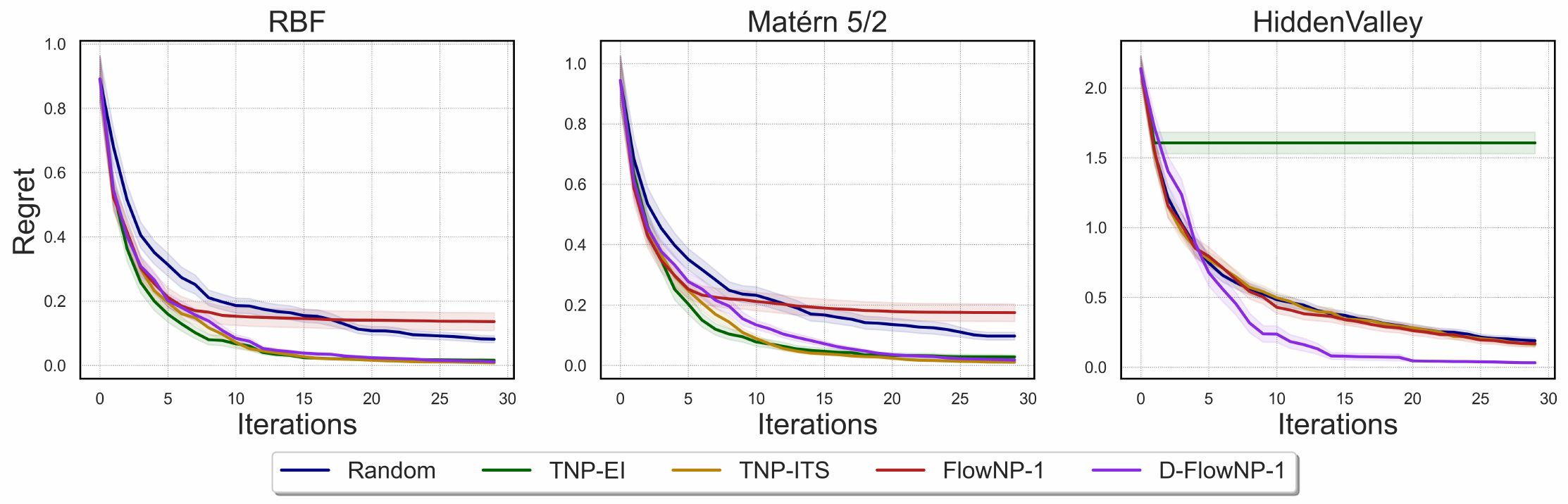}
    \caption{Bayesian optimization regret over 1D functions. On standard GPs, D-FlowNP with a single step ($T=1$) performs similarly to the Gaussian baseline (TNP) and generally outperforms FlowNP ($T=1$). On the \emph{Hidden Valley} task, which is designed to confound Gaussian predictors with a specific non-Gaussian posterior, TNP with EI strategy fails completely, while D-FlowNP successfully identifies the valley, and significantly outperforms TNP with Thompson Sampling and FlowNP-1 which are at random level.}
    \label{fig:GP_BO}
\end{figure*}

\begin{figure}[t]
\centering
\includegraphics[width=0.4\linewidth]{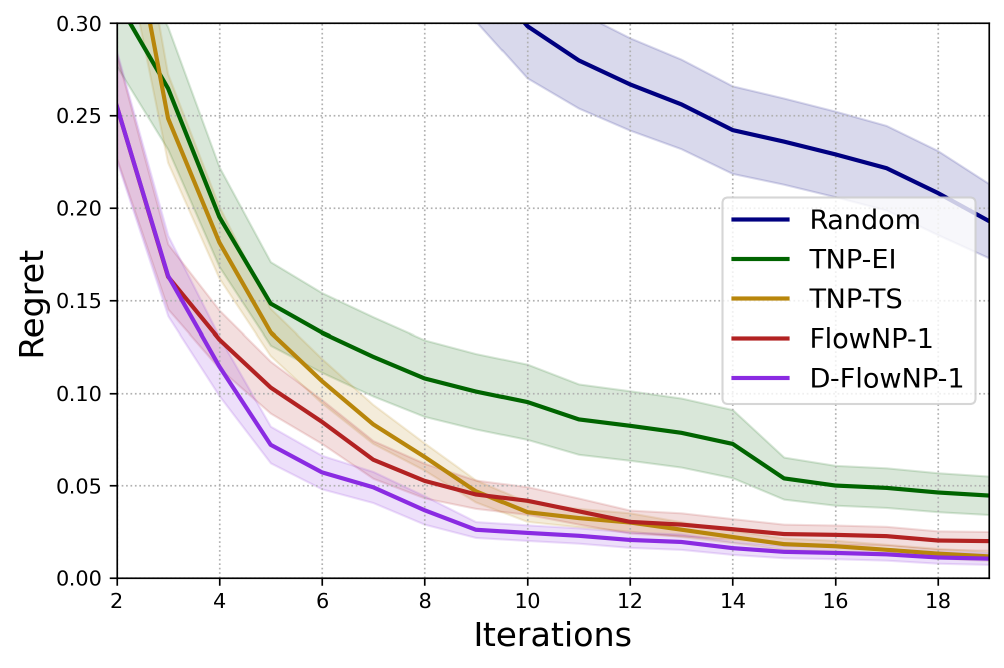}
    \caption{Bayesian optimization regret on Navier Stokes Flows.  D-FlowNP with one sampling step ($T=1$) consistently achieves lower regret compared to both the Gaussian baseline (TNP) and standard FlowNP with one step.}
    \label{fig:NS_BO}
\end{figure}

\begin{figure}[t]
\centering

\def\imgw{0.5\linewidth}

\begin{tikzpicture}
  \node[anchor=south west, inner sep=0] (img) at (0,0)
    {\includegraphics[width=\imgw]{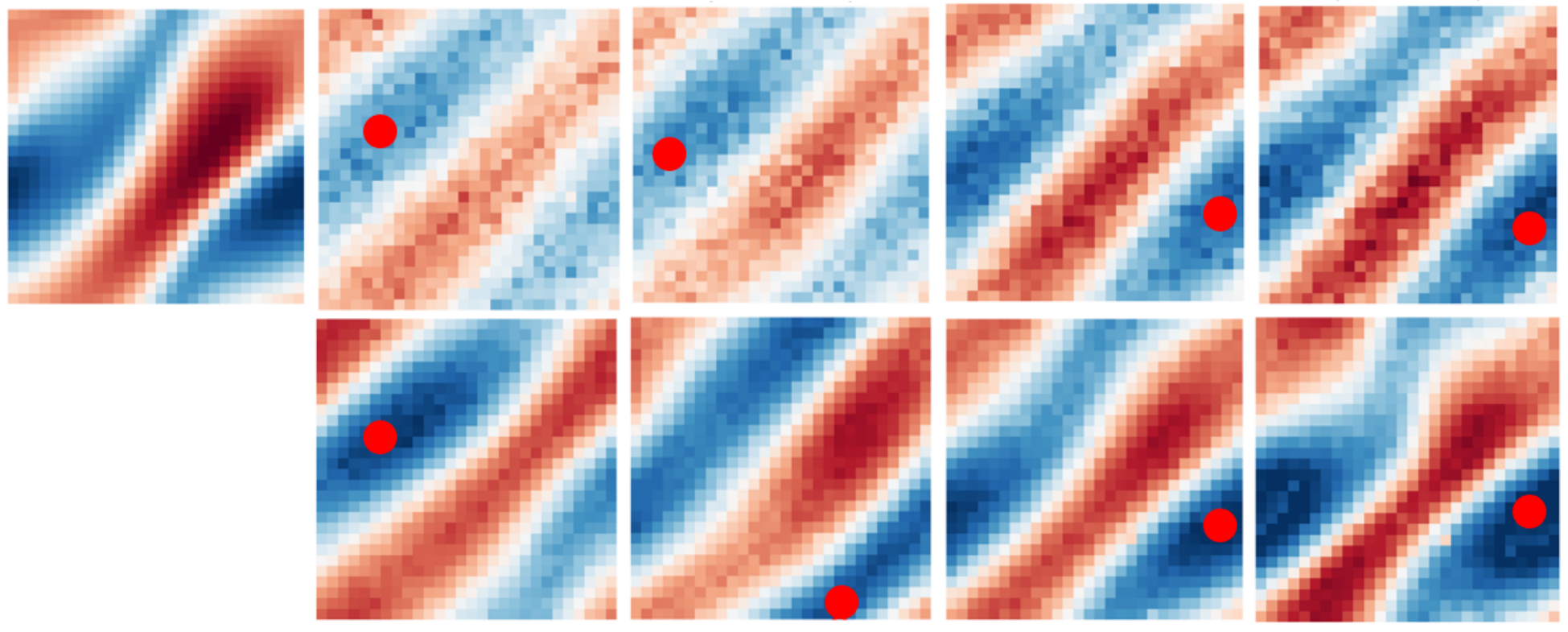}};

  \begin{scope}[x={(img.south east)}, y={(img.north west)}, font=\scriptsize]

    \def\xlab{0.98}   
    \def\ytop{0.75}
    \def\ystep{0.5}

    \node[anchor=west] at (\xlab, \ytop-0*\ystep) {FlowNP};
    \node[anchor=west] at (\xlab, \ytop-1*\ystep) {D-FlowNP};

  \end{scope}
\end{tikzpicture}

\caption{A comparison of the first four steps of the Bayesian optimization process on the Navier Stokes dataset using FlowNP and D-FlowNP with low step counts ($T=2$). FlowNP produces noisier, less coherent field predictions, causing Thompson Sampling to suggest poor candidate points. In contrast, D-FlowNP  generates coherent predictions that allow the optimization loop to effectively target the minimum.}
\label{fig:BO_ns_vis}
\end{figure}

We demonstrate the practical utility of our method on Bayesian Optimization (BO), a sequential decision-making task involving inference in the loop, where the model must repeatedly query the posterior in order to select the next evaluation point and find the function's minimum~\cite{garnelo2018neural}.
We employ Thompson Sampling, drawing samples from the model's posterior and choosing the next evaluation point as the minimum value in the sample. 

We evaluate the performance using the difference between the lowest evaluated point and the true minimum (regret) and compare D-FlowNP against (1) FlowNP (2) Random search - choosing the points at random which should serve as the upper bound of regret, and (3) Transformer Neural Process (TNP)~\cite{nguyen2022transformer} - a Gaussian baseline sharing the same transformer architecture as our flow models but outputting a Gaussian distribution per point rather than a flow velocity. For TNP we report results using both Expected Improvement (EI) and Independent Thompson Sampling (ITS) by generating a sample for each point independently (which can also be considered a stochastic version of UCB).
In appendix~\ref{app:bo} we also compare D-FlowNP with FlowNP in more detail, using various step counts $T = \{1, 2, 4, 16 \}$ for both models.

On standard 1D GP regression tasks with RBF and Mat\'ern-$5/2$ kernels (Fig.~\ref{fig:GP_BO}), D-FlowNP generally outperforms FlowNP using one sampling step (see Fig.~\ref{fig:GP_BO2} for more step counts).   
Compared to the Gaussian baseline TNP, the performance of D-FlowNP is very similar. This is expected, as the true data generation process is Gaussian, and thus the added expressivity of the flow is not strictly required.


To evaluate performance under non-Gaussian posteriors, we introduce a synthetic "Hidden Valley" task designed to confound Gaussian predictors. The function exhibits a rare, low-valued region that is difficult to identify without maintaining sufficient posterior diversity. In this setting, Gaussian models fail to explore effectively, while D-FlowNP successfully captures the underlying multimodal structure and consistently identifies the valley (Fig.~\ref{fig:GP_BO}). Full details of the task construction are provided in Appendix~\ref{app:hidden_valley}.


Finally, we evaluate performance on the Navier Stokes dataset (Fig.~\ref{fig:NS_BO}). 
D-FlowNP with one sampling step consistently achieves lower regret than both TNP and FlowNP with one step (see Fig.~\ref{fig:NS_BO2} for more step counts). 
To visualize this difference, we examine the first 4 steps of the optimization process (Fig.~\ref{fig:BO_ns_vis}). At low step counts ($T=2$), FlowNP produces noisier and less coherent field predictions, leading Thompson Sampling to suggest poor candidate points. D-FlowNP with $T=2$ generates coherent predictions that allow the optimization loop to effectively target the minimum, demonstrating that amortized inference can unlock complex downstream tasks previously infeasible for flow-based models.

\section{Conclusion}

We presented a unified framework for probabilistic inference over continuous functions based on conditional probability flows. First, we introduced \textbf{Flow Neural Processes (FlowNP)}, which formulates Neural Processes through Flow Matching to learn expressive conditional distributions over arbitrary context and target sets. Unlike previous Neural Process formulations based on latent-variable or autoregressive objectives, FlowNP enables direct posterior sampling and likelihood estimation within a single coherent probabilistic framework. Across Gaussian process regression, image completion, weather forecasting, and scientific simulation datasets, FlowNP consistently achieves strong predictive performance while producing coherent posterior samples and well-calibrated uncertainty estimates.

We then addressed the principal limitation of flow-based inference: the computational cost of iterative ODE integration. To this end, we proposed \textbf{Direct Flow Neural Processes (D-FlowNP)}, which amortizes the integration process by learning large transitions along the probability flow trajectory through self-consistency objectives. This substantially reduces the number of function evaluations
required for posterior sampling while preserving sample quality
and diversity. Our experiments demonstrate that D-FlowNP maintains competitive predictive performance even in the extreme low-NFE regime, enabling accurate one-step and few-step posterior generation across diverse continuous domains.

Our approach also has limitations that point to future work. First, the acceleration we demonstrate concerns sampling, whereas likelihood evaluation still requires integrating the velocity field and its divergence with many steps, and accelerating it remains an open problem. Second, as with other learned prediction and amortized inference models, it is not clear how well FlowNP and D-FlowNP generalize beyond the distribution of their training data, and the learned shortcut provides no explicit numerical error control. Our scientific-data experiments evaluate conditional reconstruction within the tested data regimes and do not test physical conservation or stability, so such models should be used with caution in scientific applications, as a complement to physical numerical solvers rather than a replacement.

Within these limits, our results show that conditional probability flows are an effective foundation for Neural Processes and that inference-step amortization substantially improves their practical applicability. We hope this work encourages further research on efficient probabilistic inference for Neural Processes and other continuous generative models.

\section*{Data availability statement}
The Gaussian process data are generated synthetically. EMNIST~\citep{cohen2017emnist}, CelebA~\citep{liu2018large} and the ERA5 reanalysis from the Copernicus Climate Data Store~\citep{hersbach2020era5} are publicly available. The black-hole images are the simulated accretion-disk images of~\citet{karras_blackhole_dnn_github}, and the Navier-Stokes vorticity fields are simulated with the code of~\citet{shi2025meshinformedneuraloperator}. The code of FlowNP and D-FlowNP, together with the configurations of the experiments, is available at \url{https://github.com/danrsm/flowNP}.

\section*{Acknowledgments}
We gratefully acknowledge the funding provided by the Data Science Research Center (DSRC) at the University of Haifa.

\newpage
{
    \small
    \bibliographystyle{plainnat}
    \bibliography{references}
}

\newpage
\appendix

\section{Consistency of NP Models}
\label{app:consistency}

We discuss the consistency property of different models in more detail. The original CNP and NP models use architectures that ensure that given a context, all target points are predicted independently. 
This implies that consistency over marginalization (Eq.~\ref{eq:consistency1}) holds. However, the model structure does not guarantee consistency over conditioning (Eq.~\ref{eq:consistency2}) because computing the model conditioned on different contexts cannot be guaranteed to lead to consistent results that comply with an underlying joint distribution.

TNP, which is based on a transformer performs best when it is used as an autoregressive model. In that case it does not comply neither with exchangeability nor consistency, since even when using clever masking to make the model invariant to the context order, the joint distribution of the target still depends on the ordering of the autoregression in the target points. While the authors of TNP propose different variants of the models that make it exchangeable and consistent with marginalization, they lead to a significant drop in performance, and are still not guaranteed to be consistent in terms of conditioning.

The reason that NDP is consistent over conditioning is that it only models joint distributions and therefore computes conditionals using the conditional definition:
\begin{equation*}
    p\left(y^\tgt | x^\tgt, \{ x^\ctx, y^\ctx \} \right) =  p_\theta \left(y^{\tgt+\ctx} | x^{\tgt+\ctx} \right) / p_\theta \left( y^\ctx | x^\ctx \right)
\end{equation*}

However the full self-attention architecture leads to predictions of target points that cannot be separated into independent factors and therefore cannot ensure consistency over marginalizations.

\section{Training and Sampling} \label{app:training}
The algorithms for training and sampling are provided in Alg.~\ref{alg:training} and Alg.~\ref{alg:sampling}. 

\begin{figure}
    \centering
    \begin{small}
    \begin{tabular}{rl} 
    \begin{tabular}{r}
    $t=0$ \\[1.3cm] $t=0.25$ \\[1.3cm] $t=0.5$ \\[1.3cm] $t=0.75$ \\[1.3cm] $t=0.9$ \\[1.3cm] $t=0.95$ \\[1.3cm] $t=0.98$ \\[1.3cm] $t=0.99$ \\[1.3cm] $t=1$ 
    \end{tabular}\begin{tabular}{l}
    \includegraphics[width=0.85\linewidth]{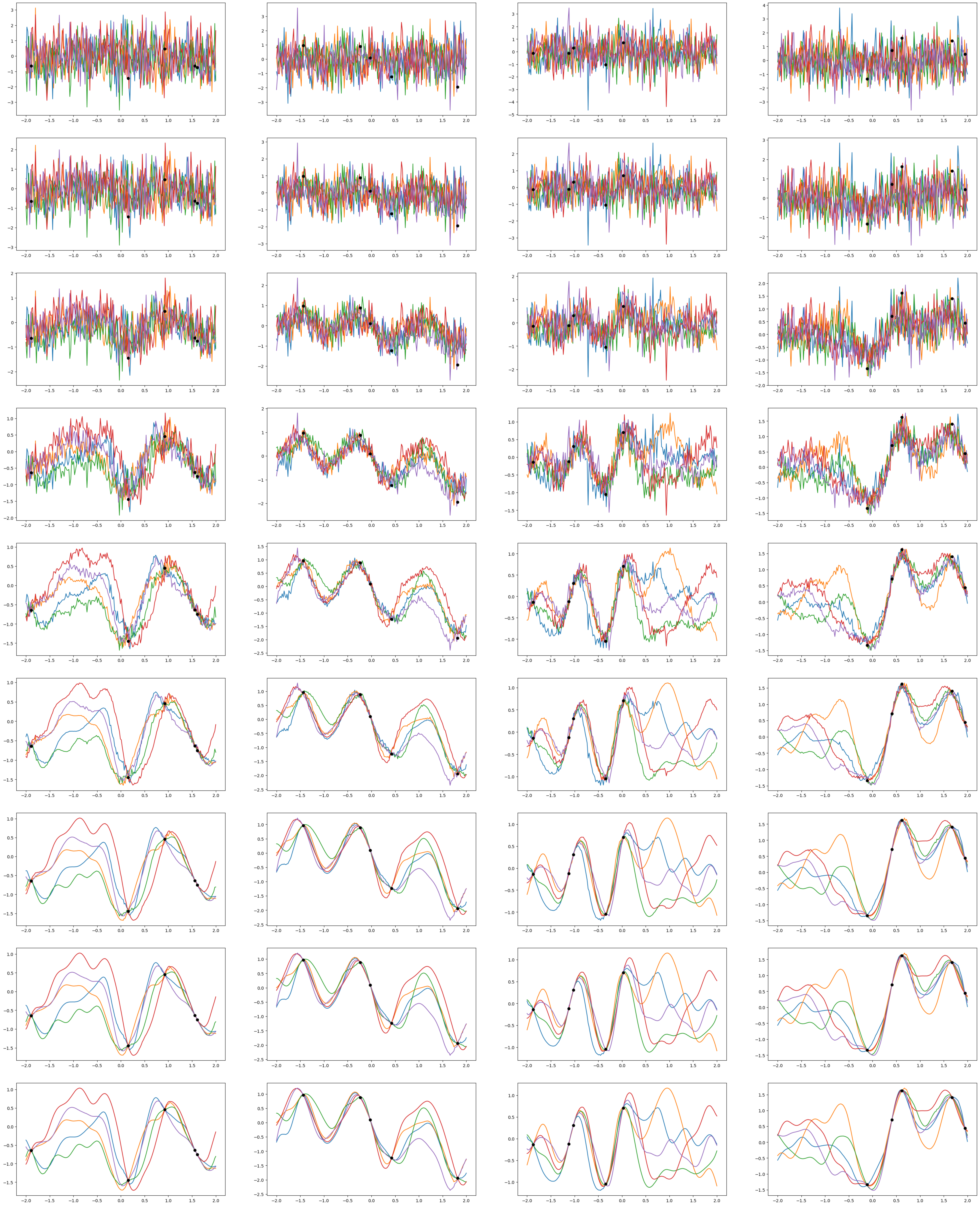} \end{tabular}
    \end{tabular}
    \end{small}
    \caption{A visualization of the sampling process, showing the intermediate values $y_t^\tgt$ for different time steps. Each column is conditioned on a different context and each color represents a different random sample generated by FlowNP. }
    \label{fig:sampling}
\end{figure}

Fig.~\ref{fig:sampling} provides a demonstration of the sampling process for 1D GP data by visualizing the transformation from random noise to samples from the conditional distribution of $p(y^\tgt|x^\tgt, \{x^\ctx, y^\ctx \})$.

The hyperparameters of the baselines are tuned to improve their performance. Namely, we find that for CNP and TNP no bound on the output variance is required, while for the models trained by variational inference,  NP and ANP, we set the output variance bound to $0.05^2$ and use 8 importance samples for training.

\begin{figure*}[t]
\centering

\begin{minipage}[t]{0.48\textwidth}
\footnotesize
\hrule
\vspace{1mm}
\captionof{algorithm}{Training}
\label{alg:training}
\vspace{1mm}
\hrule
\vspace{1mm}
\begin{algorithmic}
   \STATE {\bfseries input:} dataset of functions $\mathcal{F}$
   \REPEAT
      \STATE $f_i \sim \mathcal{F}$
      \STATE $M,N \sim \mathcal{U}$
      \STATE $x^\ctx \sim \mathcal{X}^M,\; x^\tgt \sim \mathcal{X}^N$
      \STATE $y^\ctx \leftarrow f_i(x^\ctx),\; y^\tgt \leftarrow f_i(x^\tgt)$
      \STATE $t \sim \mathcal{U}[0,1]$
      \STATE $y_0^\tgt \sim \mathcal{N}(0,I)$
      \STATE $y_t^\tgt \leftarrow t y^\tgt + (1-t)y_0^\tgt$
      \STATE $\mathtt{tokens}^\ctx \leftarrow \{\mathtt{embed}_\theta([x^\ctx,1,y^\ctx])\}$
      \STATE $\mathtt{tokens}^\tgt \leftarrow \{\mathtt{embed}_\theta([x^\tgt,t,y_t^\tgt])\}$
      \STATE $\hat{u}_t \leftarrow u_\theta([\mathtt{tokens}^\ctx,\mathtt{tokens}^\tgt])$
      \STATE $\mathcal{L}(\theta) \leftarrow \|\hat{u}_t-(y^\tgt-y_0^\tgt)\|^2$
      \STATE $\theta \leftarrow \mathtt{update}\!\left(\nabla_\theta\mathcal{L}(\theta)\right)$
   \UNTIL{convergence}
   \STATE {\bfseries output:} trained parameters $\theta$
\end{algorithmic}
\vspace{1mm}
\hrule
\end{minipage}
\hfill
\begin{minipage}[t]{0.48\textwidth}
\footnotesize
\hrule
\vspace{1mm}
\captionof{algorithm}{Sampling}
\label{alg:sampling}
\vspace{1mm}
\hrule
\vspace{1mm}
\begin{algorithmic}
   \STATE {\bfseries input:} context $x^\ctx,y^\ctx$, target positions $x^\tgt$
   \STATE $\mathtt{tokens}^\ctx \leftarrow \{\mathtt{embed}_\theta([x^\ctx,1,y^\ctx])\}$
   \STATE $y^\tgt \sim \mathcal{N}(0,I)$
   \STATE $\delta \leftarrow 1/\mathtt{n\_steps}$
   \STATE $t \leftarrow 0$
   \WHILE{$t < 1$}
      \STATE $\mathtt{tokens}^\tgt \leftarrow \{\mathtt{embed}_\theta([x^\tgt,t,y^\tgt])\}$
      \STATE $\hat{u}_t \leftarrow u_\theta([\mathtt{tokens}^\ctx,\mathtt{tokens}^\tgt])$
      \STATE $y^\tgt \leftarrow y^\tgt+\delta\hat{u}_t$
      \STATE $t \leftarrow t+\delta$
   \ENDWHILE
   \STATE {\bfseries output:} predicted sample $y^\tgt$
\end{algorithmic}
\vspace{1mm}
\hrule
\end{minipage}

\end{figure*}

\newpage

\section{Analysis}
\label{app:analysis}

\begin{figure}
    \centering
    \begin{minipage}[b]{0.33\linewidth}
    \centering
    \begin{footnotesize}
    \begin{tabular}{lr}
    \toprule
    ODE-solver & log-likelihood  \\
        \midrule
    Euler & 1.7941 \\
    Midpoint & 1.6890 \\
    RK4 & 1.6856 \\
    Dopri5 & 1.6857 \\
        \bottomrule
        \\
        \\
    \end{tabular}
    \end{footnotesize}
    \captionof{table}{Comparing different ODE solvers on the RBF GP data.\\}
    \label{tab:odesolvers}
    \end{minipage}
    \hspace{1cm}
    \begin{minipage}[b]{0.5\linewidth}
    \includegraphics[width=\textwidth]{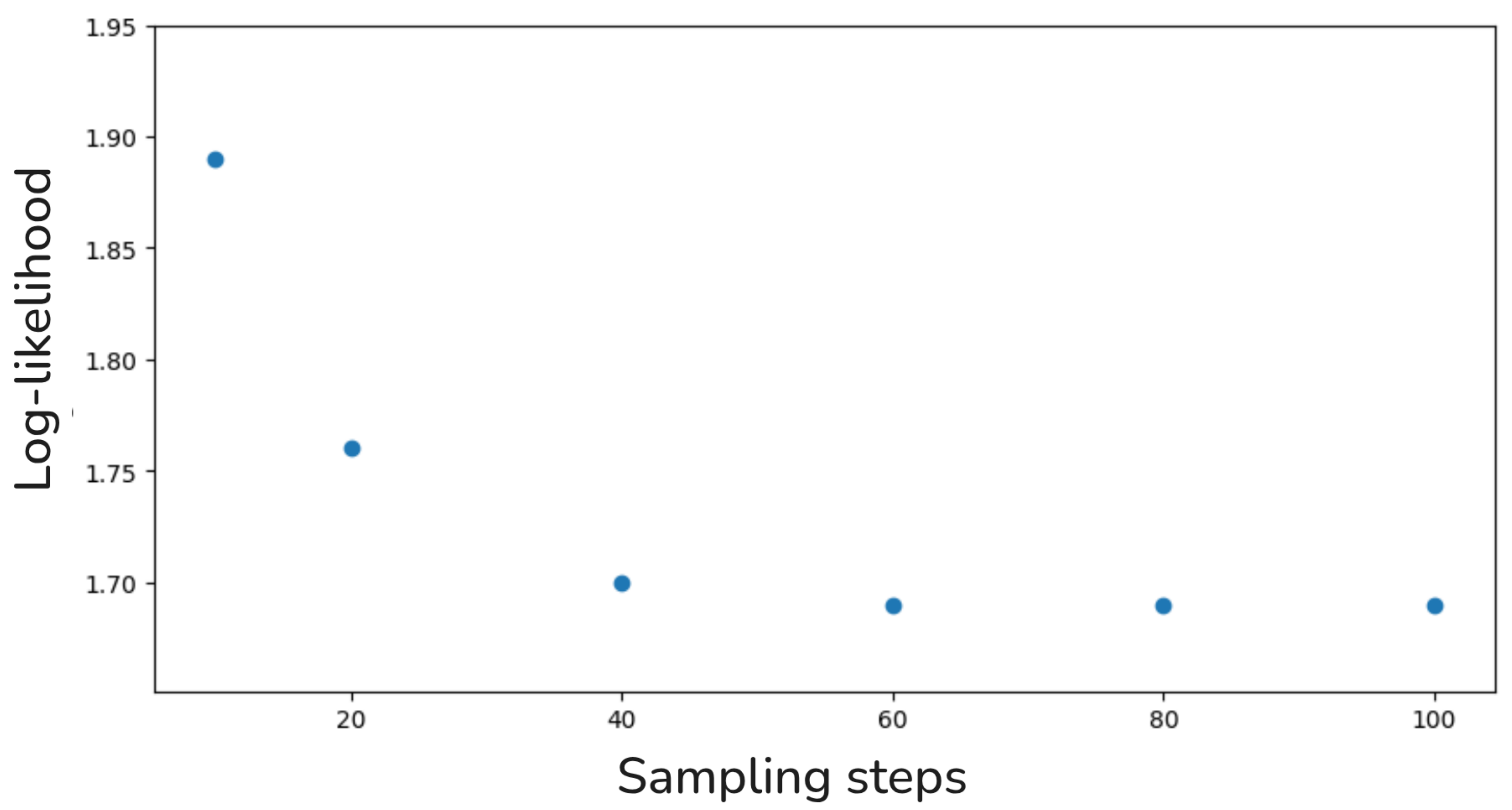}    
    \caption{Log-likelihood as a function of number of ODE steps, computed using the midpoint ODE solver on the RBF GP data.}\label{fig:odesteps}
    \end{minipage}
    
\end{figure}

\paragraph{ODE solver} We compute the likelihood using several different ODE solvers for the FlowNP model on the RBF experiment. The results, presented in Table~\ref{tab:odesolvers}, show that except for the Euler method which overestimates the likelihood, all other solvers compute very similar values. 

\paragraph{Number of ODE steps} We run an ablation on sampling and log-likelihood evaluation for different numbers of steps in the ODE solver using the midpoint method. For GP-RBF data, the mean of 5 random seeds with different number of steps is presented in Fig.~\ref{fig:odesteps}. The standard deviation is 0.014 across all settings. This shows that the evaluation plateaus after T=60 steps. We observe similar behavior for sample quality.

\paragraph{Running time} Comparing the sampling time between FlowNP, NDP and TNP using an NVIDIA RTX4090 GPU and 100 sampling steps for FlowNP: the time to generate 1 sample in the GP experiment with 200 target points is 0.2sec for FlowNP, 0.5sec for NDP and 0.8sec for TNP. The time to generate 1 EMNIST sample with 748 target points is 4.6sec for FlowNP, 10.4sec for NDP and 72.6sec for TNP.

\section{Geometric Analysis}
\label{app:shortcuts}

\begin{figure}[ht]
    \centering
    \includegraphics[width=1.0\linewidth]{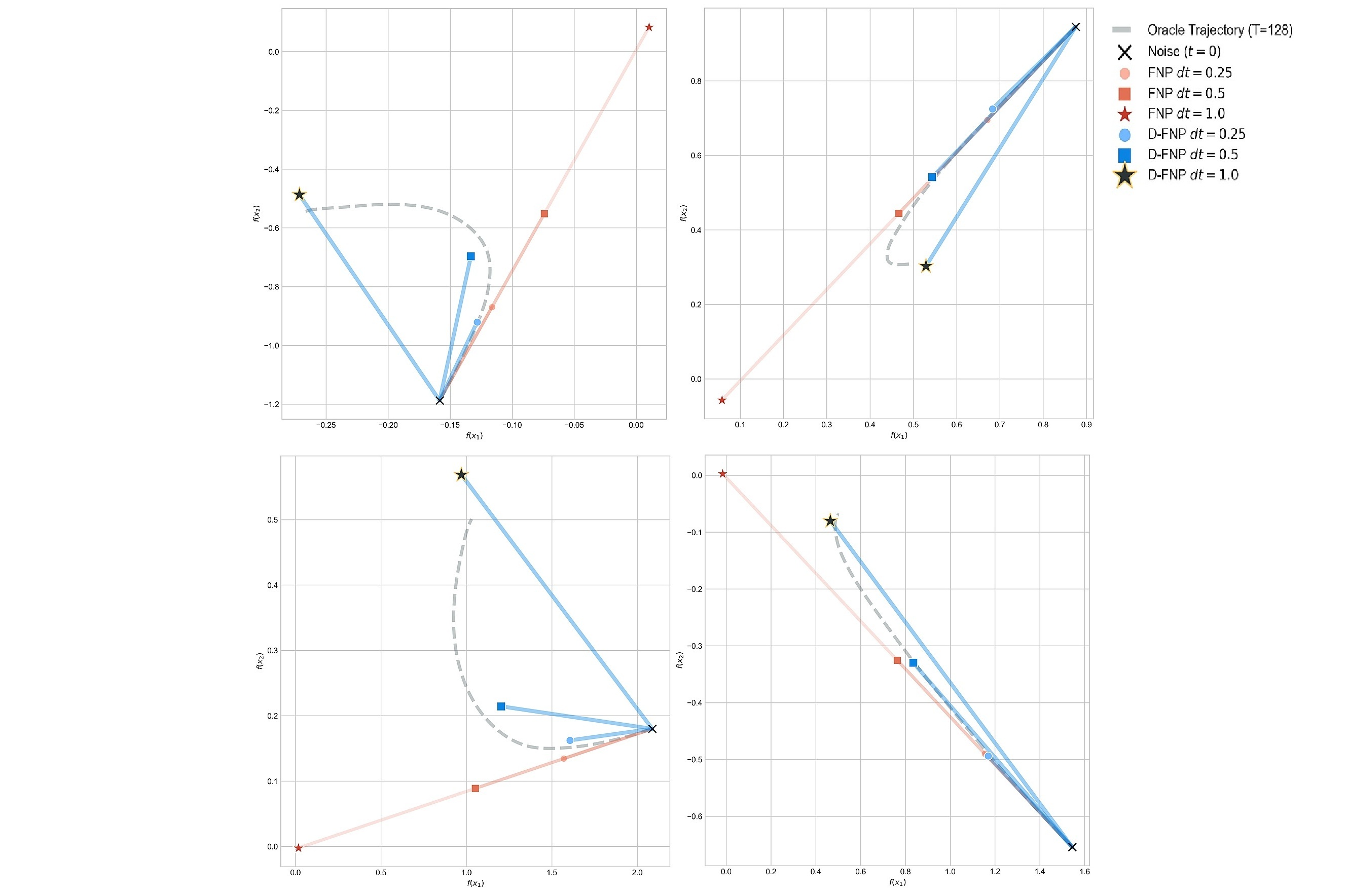}
    \caption{Comparison of Sampling Trajectories. We visualize the flow from the prior (noise) to the posterior for a 2-target GP. Standard FlowNP steps (red) diverge into low-probability regions when NFE is small due to the lack of curvature awareness. In contrast, D-FlowNP (blue) learns to follow the curved manifold, enabling accurate "shortcuts" in a single step.}
    \label{fig:shortcut_trajectory_vis}
\end{figure}

To verify that D-FlowNP effectively amortizes the ODE integration, we compare its sampling trajectories against standard FlowNP in a 2-target Gaussian Process setting. 
In standard FlowNP, using a small NFE (e.g., $\mathrm{NFE}=1$) forces the model to use a large, locally linear Euler step. As shown in Figure~\ref{fig:shortcut_trajectory_vis}, these linear steps (red) fail to account for the flow's curvature, causing the samples to diverge into low-probability regions. In contrast, D-FlowNP (blue) is trained to predict the integral over $\Delta t$ directly. The visualization confirms that D-FlowNP learns a curved mapping that stays on the high-probability manifold, explaining its superior performance and diversity at low computational budgets.

\newpage
\section{Implementation Details for FlowNP and D-FlowNP}
\label{app:impl}

This appendix describes the implementation shared by FlowNP and D-FlowNP, followed by the modifications specific to D-FlowNP. Both models use the same token construction, attention mechanism, positional encoding, and Transformer backbone. D-FlowNP additionally conditions the model on the integration step size $\Delta t$ and is trained with the step-amortization objective described in Sec.~\ref{sec:dflownp_method}.

\subsection{Token construction and context/target packing}
\label{app:tokens}

We model each training instance as a set of context observations
$\mathcal{C} = \{(x_i^\mathrm{ctx}, y_i^\mathrm{ctx})\}_{i=1}^{N_\mathrm{ctx}}$
and target query locations
$\mathcal{T} = \{x_j^\mathrm{tgt}\}_{j=1}^{N_\mathrm{tgt}}$.
At training time, for each target location we additionally provide a \emph{noised} target value
$y^\mathrm{tgt}(t)$ along a linear interpolation between Gaussian noise and the ground-truth target value:
\begin{equation}
y^\mathrm{tgt}(t) \;=\; t\,y^\mathrm{tgt}(1) \;+\; (1-t)\,y^\mathrm{tgt}(0), 
\quad y^\mathrm{tgt}(0)\sim\mathcal{N}(0, I).
\end{equation}
The velocity target for flow matching is $v^\star = y^\mathrm{tgt}(1)-y^\mathrm{tgt}(0)$.

We build a single token sequence by concatenating context tokens and target tokens:
\begin{equation}
\mathrm{tokens} \;=\; [\,\tau^\mathrm{ctx}_1,\dots,\tau^\mathrm{ctx}_{N_\mathrm{ctx}},\;
\tau^\mathrm{tgt}_1,\dots,\tau^\mathrm{tgt}_{N_\mathrm{tgt}}\,].
\end{equation}
Each token is an embedding of \emph{(position, auxiliary scalars, value)}:
\begin{align}
\tau^\mathrm{ctx}_i &= \mathrm{MLP}_\mathrm{emb}\Big(
\mathrm{PE}([x_i^\mathrm{ctx},\; t=1,\; \Delta t=0]) \;\Vert\; y_i^\mathrm{ctx}\Big), \\
\tau^\mathrm{tgt}_j &= \mathrm{MLP}_\mathrm{emb}\Big(
\mathrm{PE}([x_j^\mathrm{tgt},\; t,\; \Delta t]) \;\Vert\; y_j^\mathrm{tgt}(t)\Big),
\end{align}
where $\Vert$ denotes concatenation.
We explicitly append two scalars to each coordinate: for context tokens we use $(t=1,\Delta t=0)$ (a fixed marker),
and for target tokens we use the current ODE time $t$ and the solver step size $\Delta t$.
This allows the model to condition on both the integration time and the discretization used at inference.


\paragraph{Attention masking.}
We apply a causal-style block mask so that context tokens cannot attend to target tokens,
preventing leakage of target information into the context representation.
Optionally, for the independent-prediction setting we additionally mask target-to-target attention
(while keeping each target token self-visible) to enforce per-target conditional independence.

\subsection{Positional encoding}
\label{app:posenc}

We use a fixed Fourier positional encoding (sin/cos) applied per input coordinate dimension.
Given a scalar coordinate $u$, we map it to:
\begin{equation}
\mathrm{PE}(u) \;=\;
\big[\sin(\omega_1 u),\dots,\sin(\omega_{K} u),\;
\cos(\omega_1 u),\dots,\cos(\omega_{K} u)\big],
\end{equation}
with $K=\tfrac{1}{2}\,\texttt{dim\_posenc}$ frequencies.
For a vector coordinate (e.g.\ $[x, t, \Delta t]$), we apply the encoding to each component and concatenate.
In our implementation, the frequency bank uses powers of two (scaled by $2\pi$), yielding
multi-scale features spanning low to high frequencies.
The resulting encoded coordinate is concatenated with the corresponding value $y$ before entering the token embedder MLP.

\subsection{Time conditioning and adaptive LayerNorm (AdaLN)}
\label{app:adaln}

Each transformer layer uses Adaptive Layer Normalization, where the LayerNorm affine parameters are predicted from
a learned time embedding.
We compute sinusoidal embeddings for both $t$ and $\Delta t$, project them with an MLP, and use the result as the
conditioning vector $e \in \mathbb{R}^{d_\mathrm{model}}$:
\begin{equation}
e \;=\; \mathrm{MLP}_t\big(\mathrm{emb}(t) \Vert \mathrm{emb}(\Delta t)\big).
\end{equation}

Within each transformer block, we use two LayerNorms with \texttt{elementwise\_affine=False}.
A small modulation MLP produces scale/shift parameters for attention and MLP sublayers:
\begin{equation}
(\gamma_\mathrm{attn}, \beta_\mathrm{attn}, \gamma_\mathrm{mlp}, \beta_\mathrm{mlp})
= \mathrm{MLP}_\mathrm{mod}(e),
\end{equation}
and applies them as
\begin{equation}
\mathrm{AdaLN}(h;\gamma,\beta) = \mathrm{LN}(h)\odot(1+\gamma)+\beta.
\end{equation}
We use standard residual connections around attention and the feed-forward sublayer.

\subsection{Transformer and MLP sizes}
\label{app:sizes}

The model consists of:
(i) a token embedding MLP that maps the concatenated $\mathrm{PE}(\cdot)$ features and $y$ into $d_\mathrm{model}$,
(ii) $L$ Transformer blocks with multi-head self-attention and AdaLN modulation, and
(iii) a predictor MLP that maps the final target-token states to the output dimension $d_y$.
The embedding MLP contains \texttt{emb\_depth} linear layers, with a ReLU activation applied after each layer except the final one.
Unless otherwise stated, the feed-forward hidden size is \texttt{dim\_feedforward}, the number of attention heads is \texttt{nhead}, the number of Transformer blocks is \texttt{num\_layers}, and the dropout rate is denoted by \texttt{dropout}.
The model configurations used for the GP, Navier-Stokes, black-hole, and ERA5 experiments are summarized in Table~\ref{tab:cfg_all_compact}.

\begin{table}[ht]
\centering
\caption{Model architecture hyperparameters of the FlowNP and D-FlowNP models in Section~\ref{sec:dflownp_exp} (GP, Navier-Stokes, black hole) and of the FlowNP ERA5 model in Section~\ref{sec:exp}.}
\label{tab:cfg_all_compact}
\begin{tabular}{lrrrr}
\hline
Parameter & GP & Navier-Stokes & Black Hole & ERA5 \\
\hline
\texttt{dim\_x}           & 1   & 2   & 2   & 2   \\
\texttt{dim\_y}           & 1   & 1   & 1   & 4   \\
\texttt{dim\_posenc}      & 40  & 20  & 20  & 80  \\
\texttt{d\_model}         & 128 & 64  & 64  & 64  \\
\texttt{emb\_depth}       & 4   & 4   & 4   & 4   \\
\texttt{dim\_feedforward} & 256 & 128 & 128 & 128 \\
\texttt{nhead}           & 8   & 4   & 4   & 4   \\
\texttt{dropout}         & 0.0 & 0.0 & 0.0 & 0.0 \\
\texttt{num\_layers}      & 8   & 6   & 6   & 6   \\
\hline
\end{tabular}
\end{table}

\subsection{D-FlowNP training objective}
\label{app:loss}

Training mixes two losses:
\begin{enumerate}
\item \textbf{Flow matching:} for a subset of batch elements, we sample $t\sim\mathcal{U}(\{0,\dots,\frac{127}{128}\})$ with fixed step size $\Delta t_{base} = \frac{1}{128}$ and regress the true velocity $v^\star$ using MSE.
\item \textbf{Step amortization:} for the remaining batch elements, we sample a dyadic step size
$\Delta t \in \{ \tfrac12, \tfrac14, \dots,\frac{1}{256}\}$ and a valid $t$ such that $t+2\Delta t\le 1$.
A teacher model produces a two-step velocity estimate (at $t\!\to\!t+\Delta t\!\to\!t+2\Delta t$),
and the student is trained to match this with a single step of size $2\Delta t$.
\end{enumerate}
The total loss is
\begin{equation}
\mathcal{L} = \mathcal{L}_\mathrm{base} + \mathcal{L}_\mathrm{step}.
\end{equation}

\paragraph{Optimization and training budgets.}
For the GP, Navier-Stokes, black-hole, and ERA5 experiments,
we use Adam with an initial learning rate of $5\times10^{-4}$
and cosine annealing to zero over the training budget,
without warmup. GP models are trained for $400{,}000$
optimization steps with batch size 64. Navier-Stokes,
black-hole, and ERA5 models are trained with batch size 100,
for 200 epochs, except D-FlowNP on Navier-Stokes and black-hole
imaging, which is trained for 400 epochs. Within each dataset, FlowNP and
D-FlowNP use the same optimizer settings and batch size.
To verify that the low-NFE advantage of D-FlowNP on Navier-Stokes and
black-hole imaging is not a consequence of its longer training, we also
trained FlowNP for 400 epochs on both datasets (four runs). The longer training does not close the gap: at NFE$=1$, FlowNP trained for 400 epochs has a Calibration Error of $0.332 \pm 0.017$ on Navier-Stokes and $0.189 \pm 0.020$ on black-hole imaging, against $0.059 \pm 0.012$ and $0.013 \pm 0.003$ for D-FlowNP, and D-FlowNP keeps a lower Calibration Error and Coverage--Diversity Score at two and four function evaluations. The update budgets do not imply equal
training time, since D-FlowNP requires additional teacher evaluations.

\paragraph{Teacher and loss weighting.}
The D-FlowNP teacher is initialized as a copy of the student
and updated after every optimization step using an
exponential moving average with decay $0.999$.
We allocate 25\% of each batch to the shortcut objective
and the remaining 75\% to the base flow-matching objective.
Each loss is averaged separately over its assigned examples
and target components, and the two losses are added with
equal weight.


\subsection{CelebA (DiT-B backbone with \texorpdfstring{$\Delta t$}{Delta t} conditioning)}
\label{app:celebA_dit}

For CelebA we use a different architecture based on a
DiT-B transformer backbone \cite{peebles_scalable_2022}.
We train on $64\times64$ RGB images using AdamW with
a constant learning rate of $10^{-4}$, zero weight decay,
and a global batch size of 256 for 50 epochs.
Gradients are clipped to a maximum norm of 1.0.
The EMA model is initialized from the student and updated
after every optimization step with decay $0.9999$.
We use $T_{\mathrm{base}}=128$ and allocate 25\% of each
batch to shortcut training, sampling student step sizes
uniformly from $\{1,1/2,\ldots,1/128\}$.
Images are resized and center-cropped, augmented with
random horizontal flips, and normalized to $[-1,1]$.

\paragraph{How $\Delta t$ is incorporated.}
In addition to the usual timestep embedding of $t$, we embed the solver step size $\Delta t$ with a second timestep embedder of the same dimensionality and inject it through the same DiT conditioning pathway:
\begin{equation}
c \;=\; e_t(t) \;+\; e_{\Delta t}(\Delta t),
\end{equation}
where $e_t(\cdot)$ and $e_{\Delta t}(\cdot)$ are two independent DiT-style timestep embedding networks (MLPs).
The resulting conditioning vector $c\in\mathbb{R}^{D}$ is passed to every DiT block and the final prediction layer,
modulating their AdaLN parameters (scale/shift) exactly as in standard DiT, but now conditioned on both $t$ and $\Delta t$.

\paragraph{Target/context token packing.}
We apply Fourier positional encoding to the coordinates and concatenate with the token values:
\begin{equation}
h = \mathrm{Linear}\Big(\big[\mathrm{PE}(x^{\tgt}) \Vert y^{\tgt}\big] \;\Vert\; \big[\mathrm{PE}(x^{\ctx}) \Vert y^{\ctx}\big]\Big),
\end{equation}
then process the full sequence with DiT blocks conditioned on $c$.
Only the first (target) segment of the output tokens is used to form the final prediction.

\newpage
\section{Qualitative Sampling Grids}
\label{app:grids}

We compare D-FlowNP with a baseline FlowNP using an identical backbone architecture, allowing us to isolate the effect of the amortization objective. In each figure, the ground truth and observed context points are shown on the left, followed by four independent samples from FlowNP and D-FlowNP at each inference budget. As the number of solver steps $T$ decreases, FlowNP exhibits increasing blurriness, sample averaging, and signs of mode collapse. In contrast, D-FlowNP maintains sharper reconstructions, richer high-frequency detail, and greater sample diversity, including in the single-step setting.

\begin{figure*}[h]
    \centering

    \def\blockw{0.495\linewidth}
    \def\imgw{0.88\linewidth}

    \begin{minipage}{\blockw}
        \centering
        \begin{tikzpicture}
            \node[anchor=south west, inner sep=0] (img) at (0,0)
            {\includegraphics[width=\imgw]{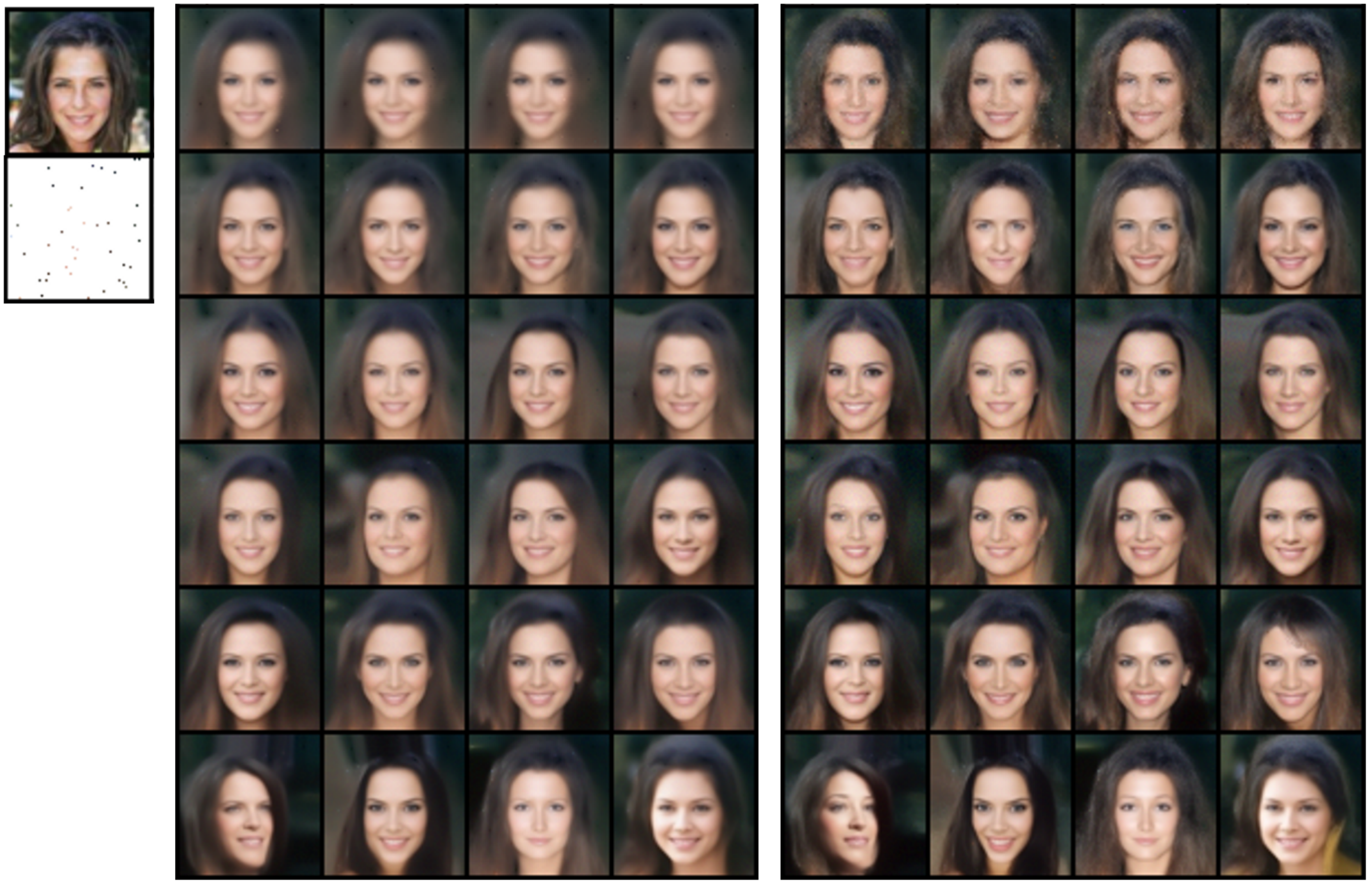}};

            \begin{scope}[x={(img.south east)}, y={(img.north west)}]

                \def\lmar{0.02}
                \def\rmar{0.02}
                \def\yhdr{1.006}

                \pgfmathsetmacro{\xcolA}{\lmar + 0.30*(1-\lmar-\rmar)}
                \pgfmathsetmacro{\xcolB}{\lmar + 0.75*(1-\lmar-\rmar)}

                \node[anchor=base, font=\scriptsize\bfseries] at (\xcolA,\yhdr) {FlowNP};
                \node[anchor=base, font=\scriptsize\bfseries] at (\xcolB,\yhdr) {D-FlowNP};

            \end{scope}
        \end{tikzpicture}
    \end{minipage}
    \hfill
    \begin{minipage}{\blockw}
        \centering
        \begin{tikzpicture}
            \node[anchor=south west, inner sep=0] (img) at (0,0)
            {\includegraphics[width=\imgw]{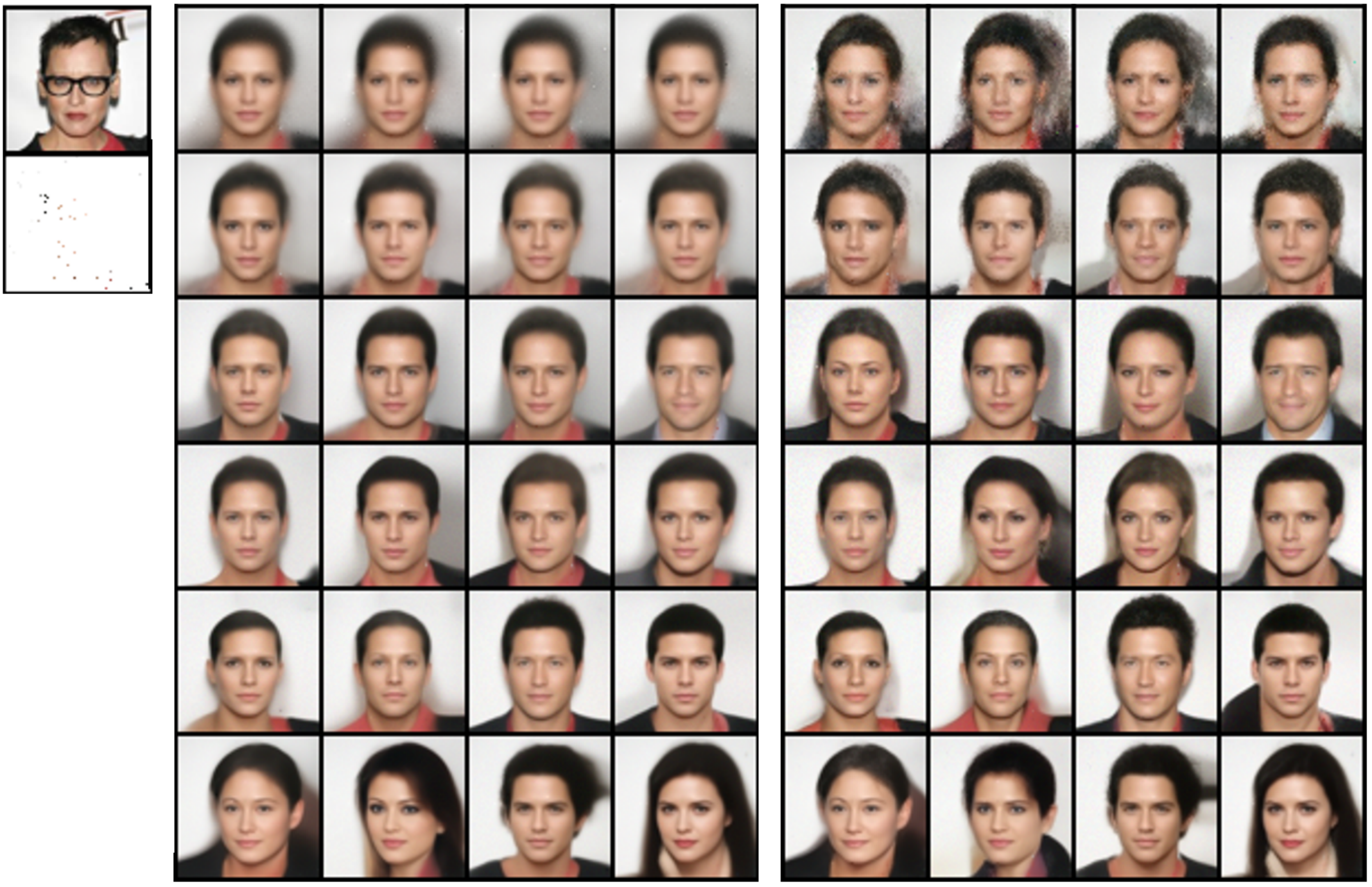}};

            \begin{scope}[x={(img.south east)}, y={(img.north west)}]

                \def\lmar{0.02}
                \def\rmar{0.02}
                \def\yhdr{1.006}

                \pgfmathsetmacro{\xcolA}{\lmar + 0.30*(1-\lmar-\rmar)}
                \pgfmathsetmacro{\xcolB}{\lmar + 0.75*(1-\lmar-\rmar)}

                \node[anchor=base, font=\scriptsize\bfseries] at (\xcolA,\yhdr) {FlowNP};
                \node[anchor=base, font=\scriptsize\bfseries] at (\xcolB,\yhdr) {D-FlowNP};

                \def\xlab{0.99}
                \def\ytop{0.90}
                \def\ystep{0.16}

                \node[anchor=west,font=\scriptsize] at (\xlab, \ytop-0*\ystep) {$T=1$};
                \node[anchor=west,font=\scriptsize] at (\xlab, \ytop-1*\ystep) {$T=2$};
                \node[anchor=west,font=\scriptsize] at (\xlab, \ytop-2*\ystep) {$T=4$};
                \node[anchor=west,font=\scriptsize] at (\xlab, \ytop-3*\ystep) {$T=8$};
                \node[anchor=west,font=\scriptsize] at (\xlab, \ytop-4*\ystep) {$T=16$};
                \node[anchor=west,font=\scriptsize] at (\xlab, \ytop-5*\ystep) {$T=32$};

            \end{scope}
        \end{tikzpicture}
    \end{minipage}

    \vspace{0.5em}

    \begin{minipage}{\blockw}
        \centering
        \begin{tikzpicture}
            \node[anchor=south west, inner sep=0] (img) at (0,0)
            {\includegraphics[width=\imgw]{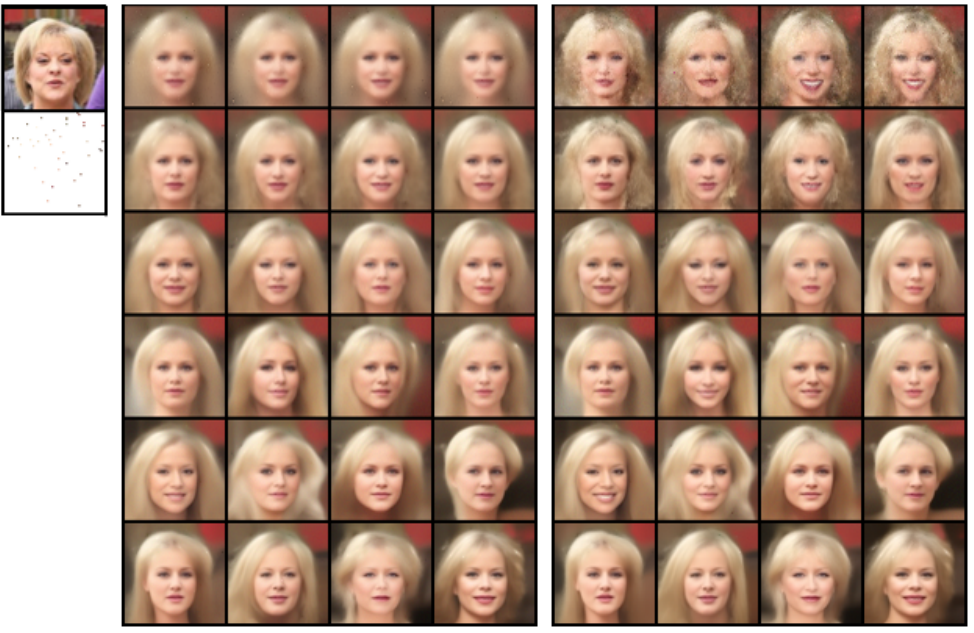}};
        \end{tikzpicture}
    \end{minipage}
    \hfill
    \begin{minipage}{\blockw}
        \centering
        \begin{tikzpicture}
            \node[anchor=south west, inner sep=0] (img) at (0,0)
            {\includegraphics[width=\imgw]{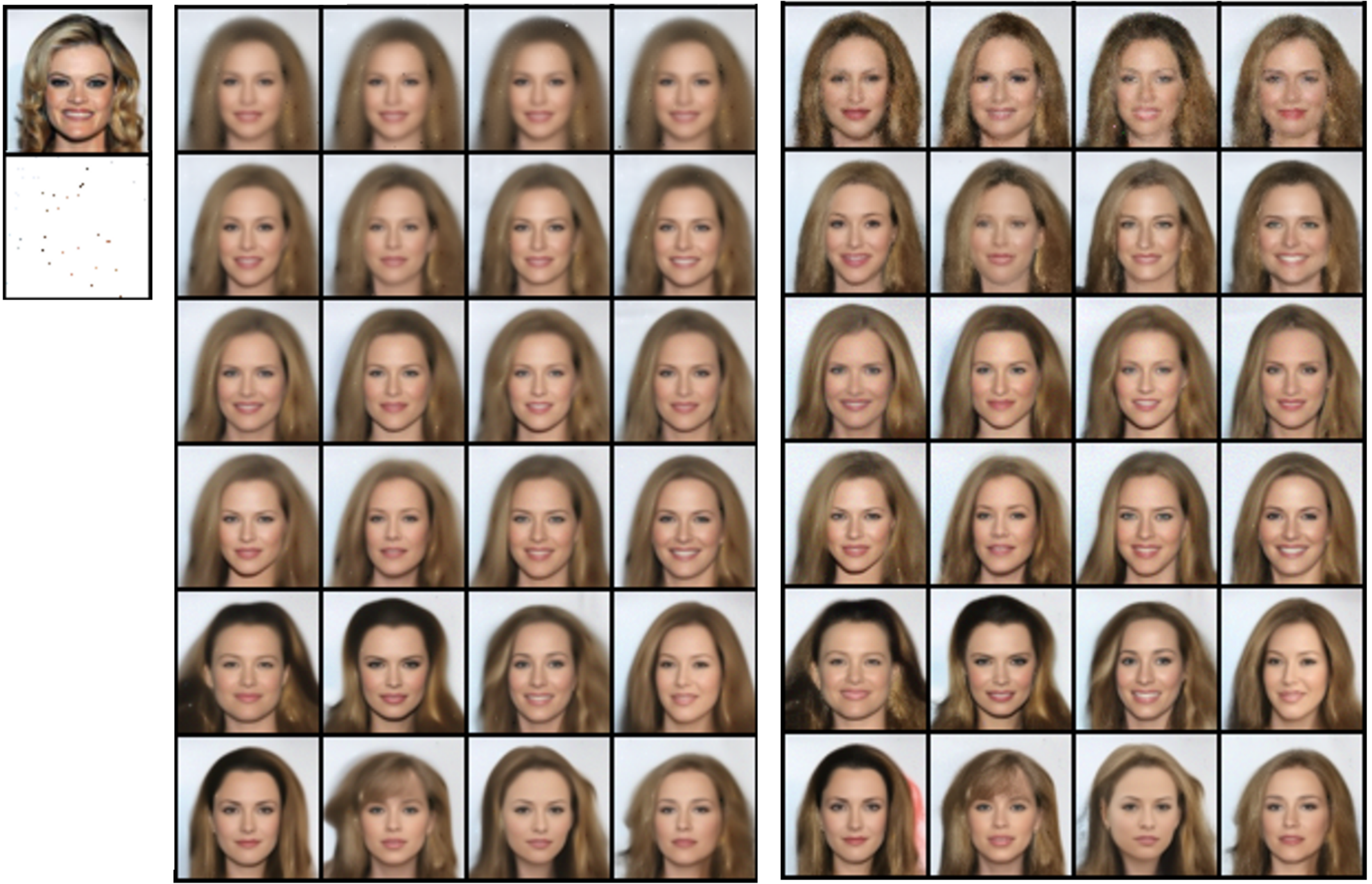}};

            \begin{scope}[x={(img.south east)}, y={(img.north west)}]

                \def\xlab{0.99}
                \def\ytop{0.90}
                \def\ystep{0.16}

                \node[anchor=west,font=\scriptsize] at (\xlab, \ytop-0*\ystep) {$T=1$};
                \node[anchor=west,font=\scriptsize] at (\xlab, \ytop-1*\ystep) {$T=2$};
                \node[anchor=west,font=\scriptsize] at (\xlab, \ytop-2*\ystep) {$T=4$};
                \node[anchor=west,font=\scriptsize] at (\xlab, \ytop-3*\ystep) {$T=8$};
                \node[anchor=west,font=\scriptsize] at (\xlab, \ytop-4*\ystep) {$T=16$};
                \node[anchor=west,font=\scriptsize] at (\xlab, \ytop-5*\ystep) {$T=32$};

            \end{scope}
        \end{tikzpicture}
    \end{minipage}

    \caption{CelebA Image Completion. Target predictions conditioned on sparse context pixels. As the number of solver steps $T$ decreases, standard FlowNP exhibits increasing blurriness and mode collapse, while D-FlowNP preserves sharper high-frequency details and maintains greater sample diversity, even in the single-step regime.}
    \label{fig:celeba_multi}
\end{figure*}

\begin{figure}[H]
\centering

\def\blockw{0.45\linewidth}
\def\imgw{\linewidth}

\begin{minipage}[t]{\blockw}
\centering
\begin{tikzpicture}
  \node[anchor=south west, inner sep=0] (img) at (0,0)
    {\includegraphics[width=\imgw]{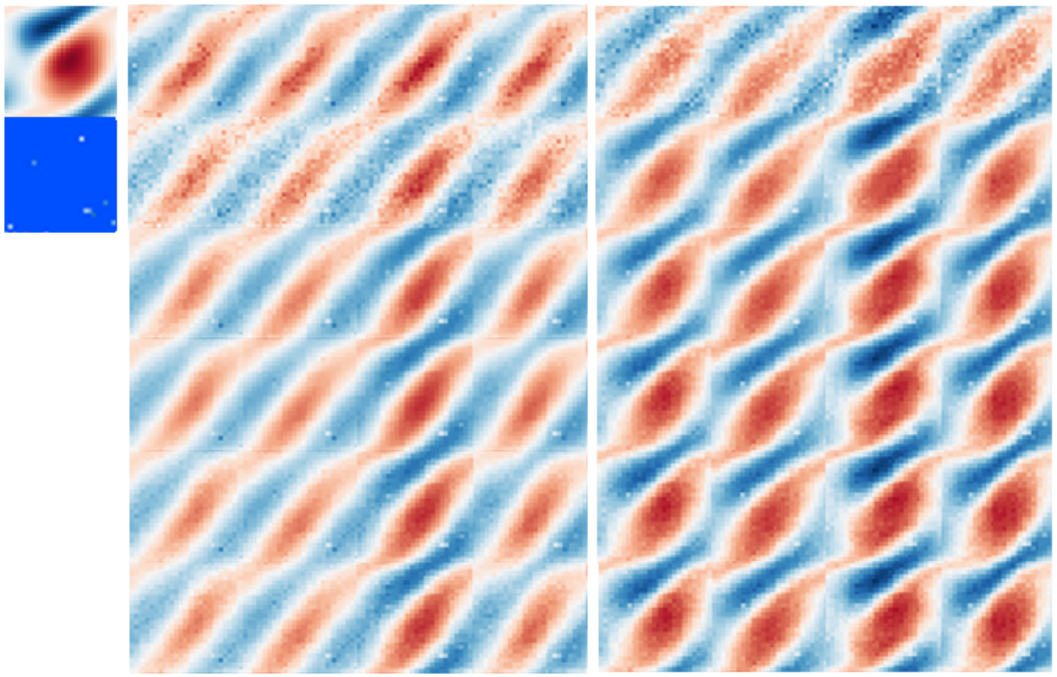}};

  \begin{scope}[x={(img.south east)}, y={(img.north west)}]
    \def\lmar{0.02}
    \def\rmar{0.02}
    \def\yhdr{1.006}

    \pgfmathsetmacro{\xcolA}{\lmar + 0.30*(1-\lmar-\rmar)}
    \pgfmathsetmacro{\xcolB}{\lmar + 0.75*(1-\lmar-\rmar)}

    \node[anchor=base, font=\scriptsize\bfseries] at (\xcolA,\yhdr) {FlowNP};
    \node[anchor=base, font=\scriptsize\bfseries] at (\xcolB,\yhdr) {D-FlowNP};
  \end{scope}
\end{tikzpicture}
\end{minipage}
\hspace{0.01\linewidth}
\begin{minipage}[t]{\blockw}
\centering
\begin{tikzpicture}
  \node[anchor=south west, inner sep=0] (img) at (0,0)
    {\includegraphics[width=\imgw]{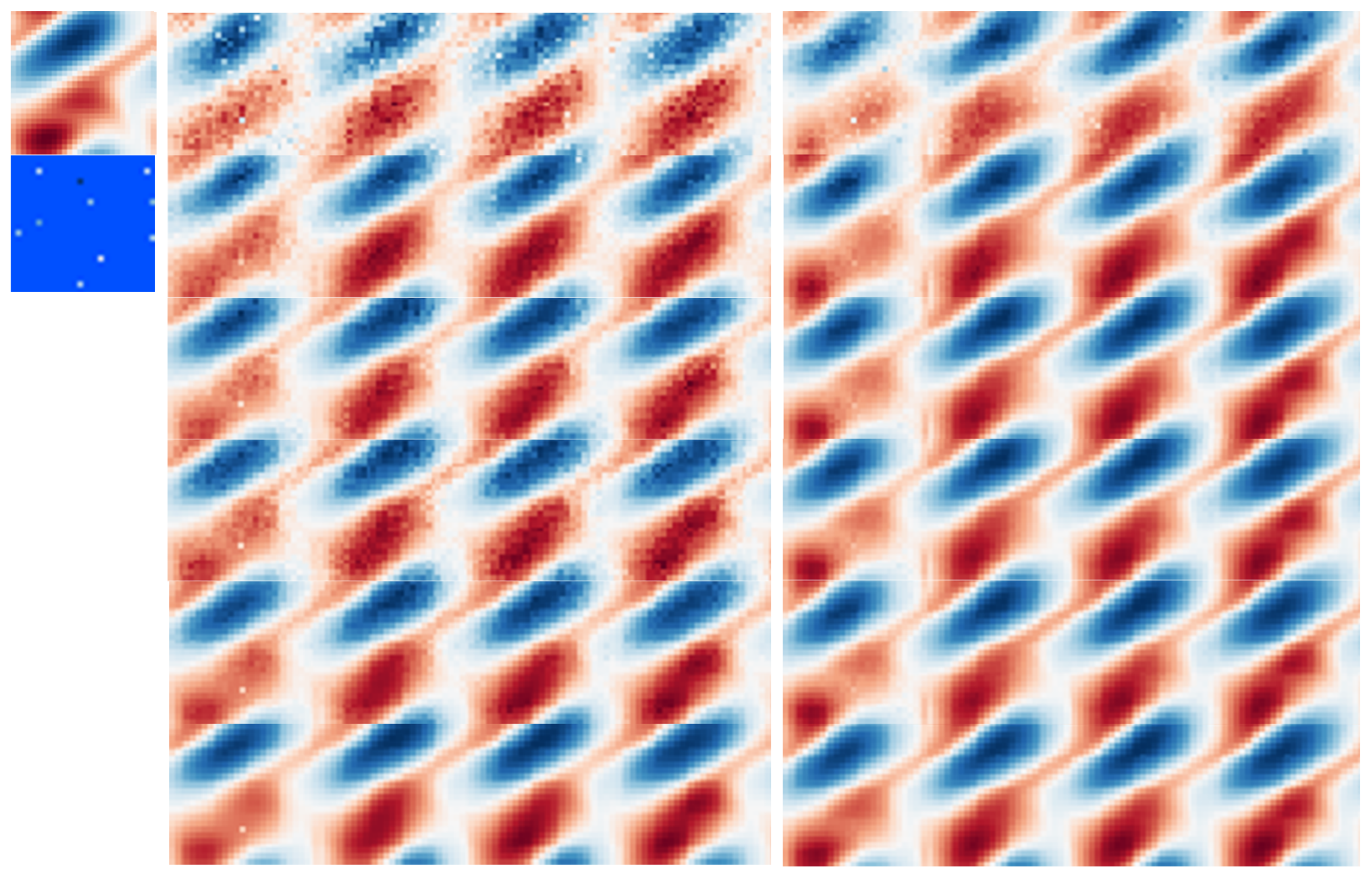}};

  \begin{scope}[x={(img.south east)}, y={(img.north west)}]
    \def\lmar{0.02}
    \def\rmar{0.02}
    \def\yhdr{1.006}

    \pgfmathsetmacro{\xcolA}{\lmar + 0.30*(1-\lmar-\rmar)}
    \pgfmathsetmacro{\xcolB}{\lmar + 0.75*(1-\lmar-\rmar)}

    \node[anchor=base, font=\scriptsize\bfseries] at (\xcolA,\yhdr) {FlowNP};
    \node[anchor=base, font=\scriptsize\bfseries] at (\xcolB,\yhdr) {D-FlowNP};

    \def\xlab{0.99}
    \def\ytop{0.90}
    \def\ystep{0.16}

    \node[anchor=west,font=\scriptsize] at (\xlab, \ytop-0*\ystep) {$T=1$};
    \node[anchor=west,font=\scriptsize] at (\xlab, \ytop-1*\ystep) {$T=2$};
    \node[anchor=west,font=\scriptsize] at (\xlab, \ytop-2*\ystep) {$T=4$};
    \node[anchor=west,font=\scriptsize] at (\xlab, \ytop-3*\ystep) {$T=8$};
    \node[anchor=west,font=\scriptsize] at (\xlab, \ytop-4*\ystep) {$T=16$};
    \node[anchor=west,font=\scriptsize] at (\xlab, \ytop-5*\ystep) {$T=32$};
  \end{scope}
\end{tikzpicture}
\end{minipage}

\caption{Navier-Stokes Fluid Dynamics. Posterior samples of fluid velocity fields given sparse sensor measurements. D-FlowNP produces sharper reconstructions across all values of $T$.}
\label{fig:Navier-stokes-train}
\end{figure}

\begin{figure}[H]
\centering

\def\blockw{0.45\linewidth}
\def\imgw{\linewidth}

\begin{minipage}[t]{\blockw}
\centering
\begin{tikzpicture}
  \node[anchor=south west, inner sep=0] (img) at (0,0)
    {\includegraphics[width=\imgw]{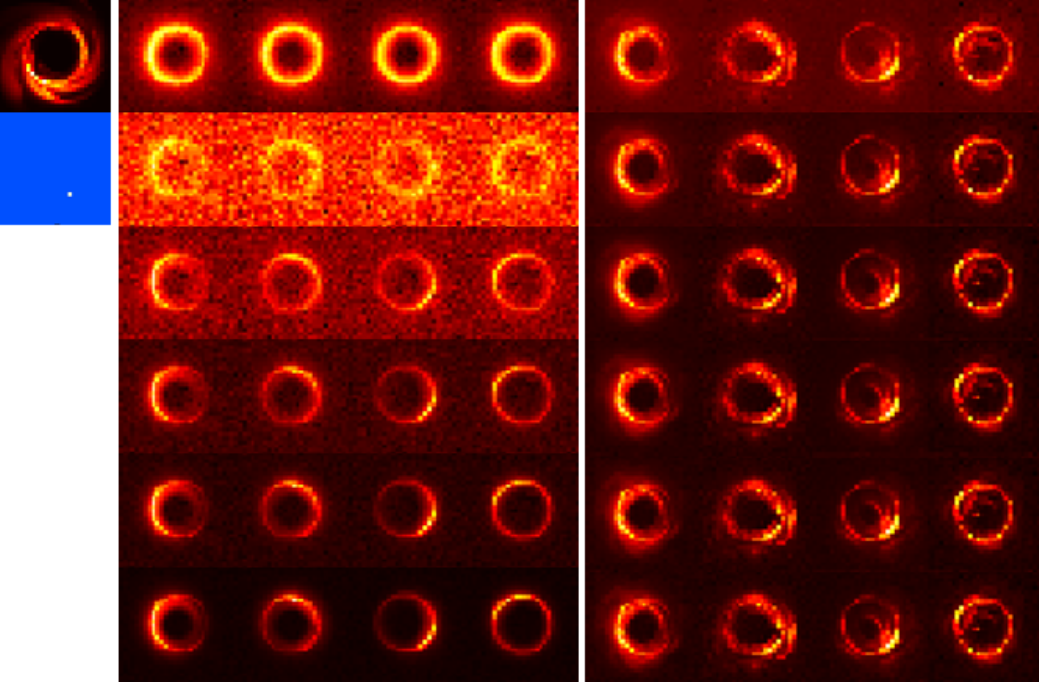}};

  \begin{scope}[x={(img.south east)}, y={(img.north west)}]

    \def\lmar{0.02}
    \def\rmar{0.02}
    \def\yhdr{1.006}

    \pgfmathsetmacro{\xcolA}{\lmar + 0.30*(1-\lmar-\rmar)}
    \pgfmathsetmacro{\xcolB}{\lmar + 0.75*(1-\lmar-\rmar)}

    \node[anchor=base, font=\scriptsize\bfseries] at (\xcolA,\yhdr) {FlowNP};
    \node[anchor=base, font=\scriptsize\bfseries] at (\xcolB,\yhdr) {D-FlowNP};

  \end{scope}
\end{tikzpicture}
\end{minipage}
\hspace{0.01\linewidth}
\begin{minipage}[t]{\blockw}
\centering
\begin{tikzpicture}
  \node[anchor=south west, inner sep=0] (img) at (0,0)
    {\includegraphics[width=\imgw]{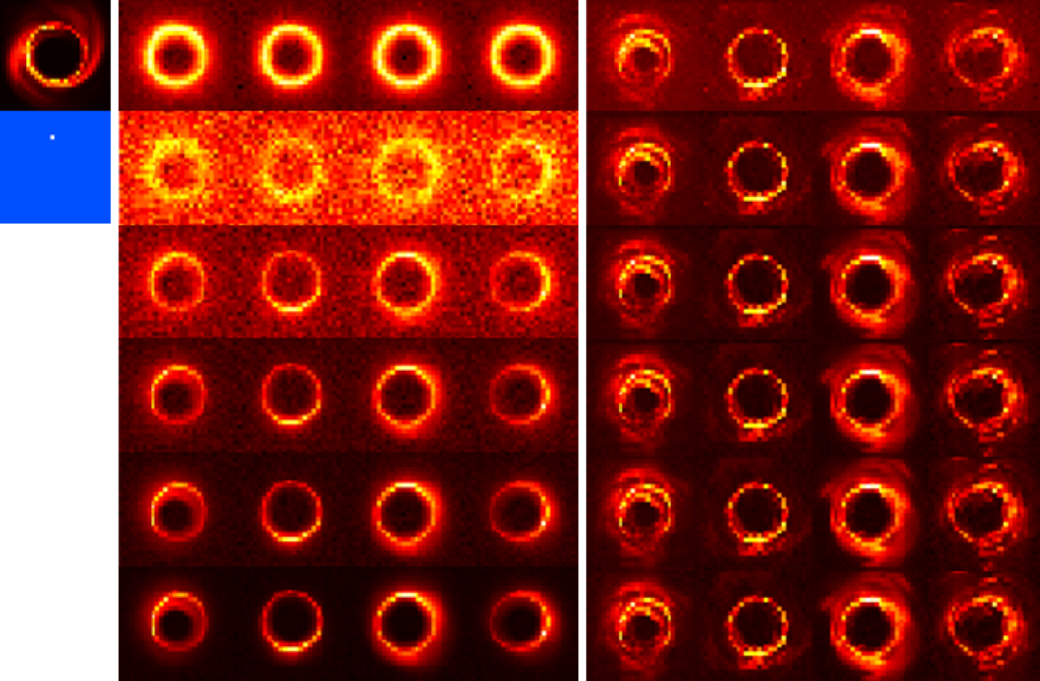}};

  \begin{scope}[x={(img.south east)}, y={(img.north west)}]

    \def\lmar{0.02}
    \def\rmar{0.02}
    \def\yhdr{1.006}

    \pgfmathsetmacro{\xcolA}{\lmar + 0.30*(1-\lmar-\rmar)}
    \pgfmathsetmacro{\xcolB}{\lmar + 0.75*(1-\lmar-\rmar)}

    \node[anchor=base, font=\scriptsize\bfseries] at (\xcolA,\yhdr) {FlowNP};
    \node[anchor=base, font=\scriptsize\bfseries] at (\xcolB,\yhdr) {D-FlowNP};

    \def\xlab{0.99}
    \def\ytop{0.90}
    \def\ystep{0.16}

    \node[anchor=west,font=\scriptsize] at (\xlab, \ytop-0*\ystep) {$T=1$};
    \node[anchor=west,font=\scriptsize] at (\xlab, \ytop-1*\ystep) {$T=2$};
    \node[anchor=west,font=\scriptsize] at (\xlab, \ytop-2*\ystep) {$T=4$};
    \node[anchor=west,font=\scriptsize] at (\xlab, \ytop-3*\ystep) {$T=8$};
    \node[anchor=west,font=\scriptsize] at (\xlab, \ytop-4*\ystep) {$T=16$};
    \node[anchor=west,font=\scriptsize] at (\xlab, \ytop-5*\ystep) {$T=32$};

  \end{scope}
\end{tikzpicture}
\end{minipage}

\caption{Black Hole Imaging. Reconstruction of simulated black hole disks from very sparse data. D-FlowNP reconstructs coherent and diverse ring structures even at $T=1$, whereas the baseline samples become increasingly averaged and degraded as $T$ decreases.}
\label{fig:Black-hole-train}

\end{figure}

CelebA examples are presented in Figure~\ref{fig:celeba_multi}, with FID scores across inference budgets reported in Table~\ref{tab:celeba_fid}. Figures~\ref{fig:Navier-stokes-train} and~\ref{fig:Black-hole-train} provide additional qualitative results for Navier--Stokes fluid dynamics and black-hole imaging, respectively.

The CelebA FID scores vary non-monotonically with the number of sampling steps for both FlowNP and D-FlowNP (Table~\ref{tab:celeba_fid}). A possible explanation is that fewer steps affect FID in two opposite ways: the samples average toward the conditional mean and lose diversity, which increases FID, but they also become smoother, with fewer of the high-frequency artifacts to which FID is sensitive, which decreases it. The balance between these effects need not change monotonically with the number of steps, and for D-FlowNP, changing the number of steps also changes the step-size conditioning. We have not verified this explanation experimentally. The largest improvements of D-FlowNP over FlowNP occur at one and two steps.


\begin{table}[H]
\centering
\caption{FID scores on CelebA for varying number of solver steps $T$ (lower is better).}
\label{tab:celeba_fid}
\small
\setlength{\tabcolsep}{4pt}
\begin{tabular}{lcccccc}
\toprule
Model & $T=1$ & $T=2$ & $T=4$ & $T=8$ & $T=16$ & $T=32$ \\
\midrule
FlowNP   & 115.42 & 57.28 & 71.49 & 75.44 & 65.81 & 43.72 \\
D-FlowNP  & 64.65  & 33.70 & 67.06 & 74.18 & 64.64 & 41.49 \\
\bottomrule
\end{tabular}
\end{table}


\newpage

\section{Qualitative Comparison with Higher-Order Solvers}
\label{app:solver_comp}

D-FlowNP has the same computational cost per function evaluation as FlowNP because they use the same architecture. For the Euler updates used by FlowNP and D-FlowNP, each integration step requires one function evaluation. Midpoint and RK4 require twice and four times as many function evaluations per integration step, respectively. D-FlowNP is able to produce high-quality samples using only one or a few evaluations, whereas standard FlowNP generally requires substantially more evaluations to achieve comparable quality.

We visualize posterior samples for 1D GP tasks using Euler, Midpoint, and RK4 solvers compared against D-FlowNP.

\begin{figure}[H]
    \centering
    \begin{tikzpicture}
          \node[anchor=south west, inner sep=0] (img) at (0,0)
            {\includegraphics[width=0.9\linewidth]{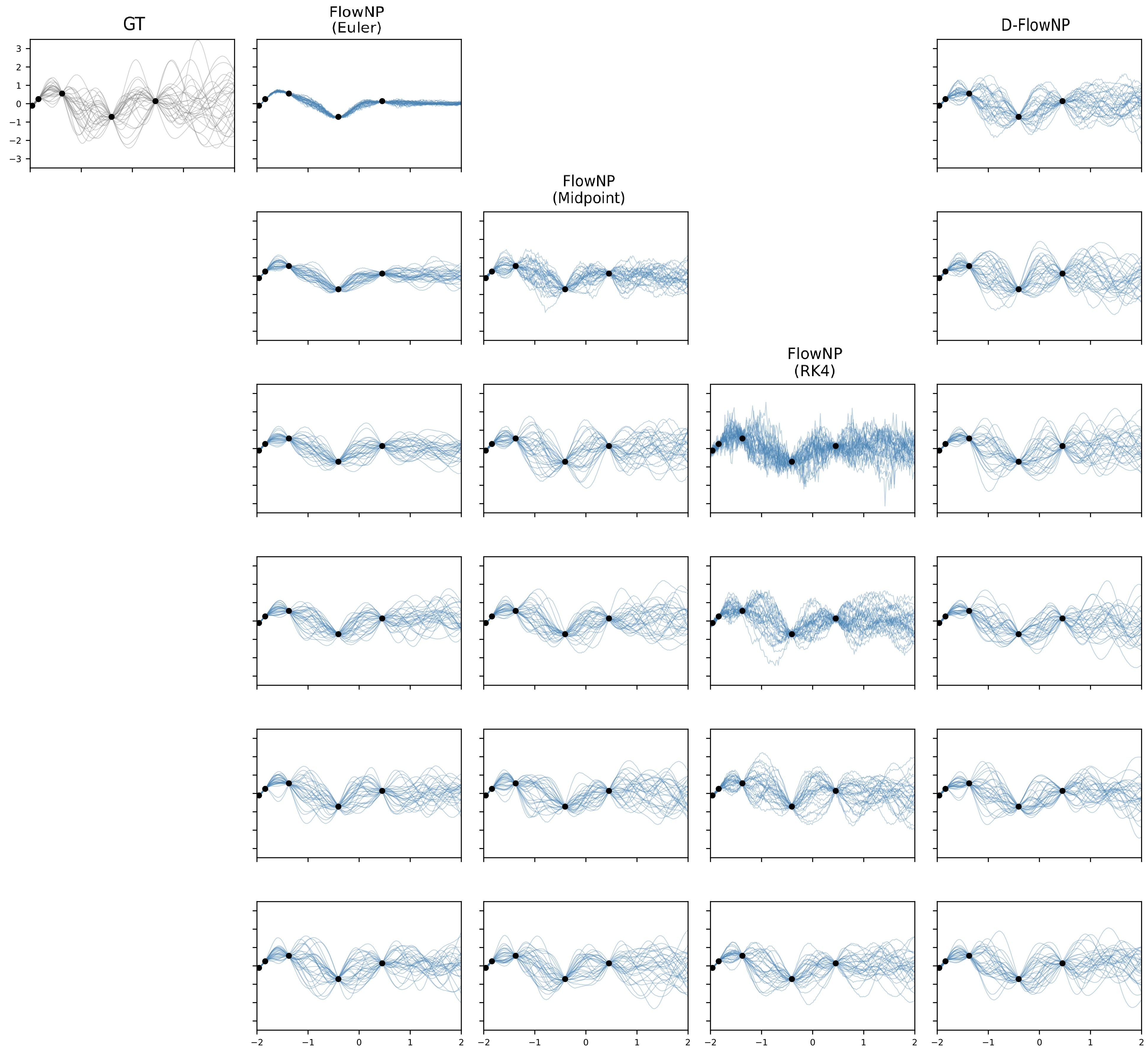}};
          \begin{scope}[x={(img.south east)}, y={(img.north west)}]
            \def\xlab{0.995}
            \def\ytop{0.90}
            \def\ystep{0.165}

            \node[anchor=west,font=\scriptsize] at (\xlab, \ytop-0*\ystep) {$\mathrm{NFE}=1$};
            \node[anchor=west,font=\scriptsize] at (\xlab, \ytop-1*\ystep) {$\mathrm{NFE}=2$};
            \node[anchor=west,font=\scriptsize] at (\xlab, \ytop-2*\ystep) {$\mathrm{NFE}=4$};
            \node[anchor=west,font=\scriptsize] at (\xlab, \ytop-3*\ystep) {$\mathrm{NFE}=8$};
            \node[anchor=west,font=\scriptsize] at (\xlab, \ytop-4*\ystep) {$\mathrm{NFE}=16$};
            \node[anchor=west,font=\scriptsize] at (\xlab, \ytop-5*\ystep) {$\mathrm{NFE}=32$};

            \def\lmar{0.06}
            \def\rmar{0.02}
            \def\yhdr{1.01}

            \pgfmathsetmacro{\xcolA}{\lmar + 0.3*(1-\lmar-\rmar)}
            \pgfmathsetmacro{\xcolB}{\lmar + 0.75*(1-\lmar-\rmar)}

          \end{scope}
        \end{tikzpicture}
    \caption{Comparison of solvers across NFE (Task A). Standard solvers (Euler, Midpoint, RK4) fail to capture the GP smoothness and diversity at low NFE, while D-FlowNP remains robust.}
    \label{fig:app_samples_0}
\end{figure}

\begin{figure}[H]
    \centering
    \begin{tikzpicture}
          \node[anchor=south west, inner sep=0] (img) at (0,0)
            {\includegraphics[width=0.9\linewidth]{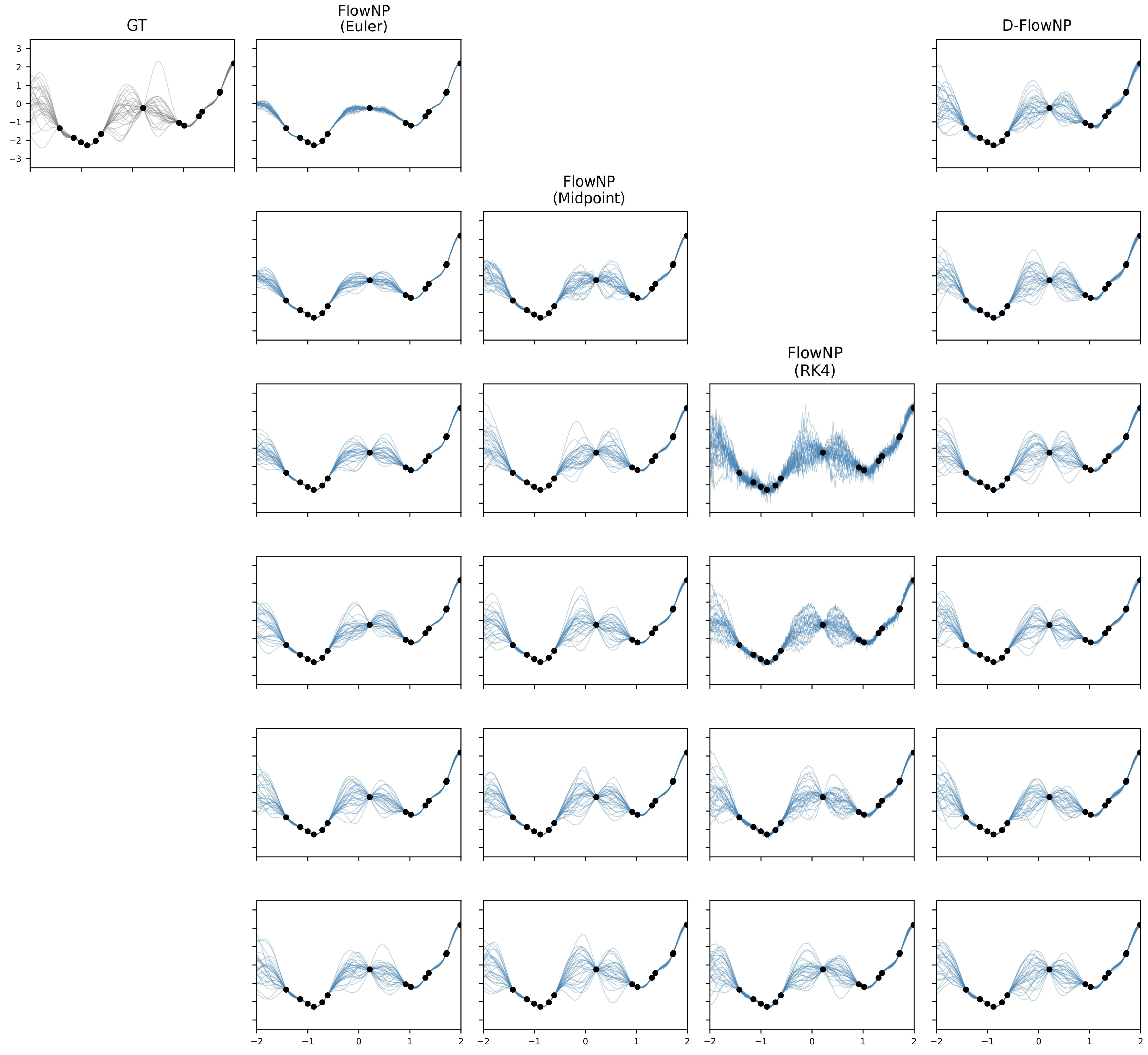}};
          \begin{scope}[x={(img.south east)}, y={(img.north west)}]
            \def\xlab{0.995}
            \def\ytop{0.90}
            \def\ystep{0.165}

            \node[anchor=west,font=\scriptsize] at (\xlab, \ytop-0*\ystep) {$\mathrm{NFE}=1$};
            \node[anchor=west,font=\scriptsize] at (\xlab, \ytop-1*\ystep) {$\mathrm{NFE}=2$};
            \node[anchor=west,font=\scriptsize] at (\xlab, \ytop-2*\ystep) {$\mathrm{NFE}=4$};
            \node[anchor=west,font=\scriptsize] at (\xlab, \ytop-3*\ystep) {$\mathrm{NFE}=8$};
            \node[anchor=west,font=\scriptsize] at (\xlab, \ytop-4*\ystep) {$\mathrm{NFE}=16$};
            \node[anchor=west,font=\scriptsize] at (\xlab, \ytop-5*\ystep) {$\mathrm{NFE}=32$};

            \def\lmar{0.06}
            \def\rmar{0.02}
            \def\yhdr{1.01}

            \pgfmathsetmacro{\xcolA}{\lmar + 0.3*(1-\lmar-\rmar)}
            \pgfmathsetmacro{\xcolB}{\lmar + 0.75*(1-\lmar-\rmar)}

          \end{scope}
        \end{tikzpicture}
    \caption{Comparison of solvers across NFE (Task B). Even higher-order methods like RK4 require multiple steps to match the sample quality D-FlowNP achieves in a single step.}
    \label{fig:app_samples_1}
\end{figure}

As illustrated in Figures~\ref{fig:app_samples_0} and~\ref{fig:app_samples_1}, sample quality improves as the evaluation budget increases, but higher-order solvers can still produce poor samples at their lowest available budgets. One Midpoint step requires two function evaluations, and one RK4 step requires four, whereas D-FlowNP produces coherent and diverse samples with a single evaluation.

\newpage
\section{Evaluation Metrics}
\label{app:metrics}

We provide a detailed description of all evaluation metrics used in our experiments. We distinguish between settings where ground-truth posterior samples are available (Gaussian Process experiments) and settings with only a single ground-truth observation (scientific datasets).

\subsection{Metrics with Ground-Truth Posterior Samples (GP)}

\paragraph{MMD$^2$ (Maximum Mean Discrepancy) \cite{gretton2012kernel}.}
Lower is better.
We measure the distance between the distribution of model samples $\{x_i\}_{i=1}^S$ and ground-truth posterior samples using the squared Maximum Mean Discrepancy (MMD) with an RBF kernel. The kernel bandwidth is selected via the median heuristic. MMD captures discrepancies in both mean and higher-order statistics, reflecting both sample accuracy and diversity.

\paragraph{Precision \cite{kynkaanniemi2019improved} (k-NN, $k=5$).}
Higher is better.
Precision measures the fraction of model samples that lie within the support of the ground-truth distribution, estimated using a $k$-nearest neighbor (k-NN) manifold. High precision indicates that generated samples are realistic and lie on the true data manifold.
\paragraph{Recall \cite{kynkaanniemi2019improved} (k-NN, $k=5$). }
Higher is better.
Recall measures the fraction of ground-truth samples that are covered by the model distribution. High recall indicates good posterior coverage, while low recall signals mode collapse.

\subsection{Metrics with a Single Ground-Truth Observation (Scientific Datasets)}

\paragraph{Calibration Error \cite{gneiting2007probabilistic}.}
Lower is better.
We evaluate uncertainty calibration by comparing empirical coverage to nominal coverage levels. For each target point, we compute the empirical rank of the ground-truth value among $S$ model samples and estimate the coverage of central prediction intervals. The calibration error is defined as the average absolute deviation:
\[
\frac{1}{|\mathcal{A}|} \sum_{\alpha \in \mathcal{A}} \left| \hat{c}(\alpha) - \alpha \right|,
\]
where $\mathcal{A} = \{0.05, 0.10, \dots, 0.95\}$ and $\hat{c}(\alpha)$ denotes empirical coverage. This metric penalizes both under-dispersion (mode collapse) and over-dispersion.

\paragraph{Coverage--Diversity Score (CDS).}
Lower is better.
We define:
\[
\text{CDS} = \min_i \|x_i - y\| - \frac{1}{2S^2} \sum_{i,j} \|x_i - x_j\|,
\]
where $y$ is the ground-truth target. The first term measures \textit{coverage} (distance of the closest sample to the ground truth), while the second term measures \textit{diversity} (average pairwise sample distance). This metric encourages models to produce at least one accurate sample while maintaining sufficient diversity. CDS is a heuristic metric designed to jointly capture accuracy and diversity in the absence of full posterior samples.

\paragraph{Coverage (min RMSE).}
Lower is better.
We compute the root mean squared error (RMSE) of the best sample among $S$ draws:
\[
\min_i \text{RMSE}(x_i, y).
\]
This metric reflects the best achievable prediction under the model posterior.

\paragraph{Diversity (Sample Standard Deviation).}
Descriptive.
We measure the average per-target standard deviation across $S$ samples, aggregated over all spatial locations. This metric quantifies the overall spread of the predicted posterior and is used to detect mode collapse.

\paragraph{Summary.}
Together, these metrics disentangle distribution matching (MMD, Precision/Recall), uncertainty calibration (Calibration Error, Diversity), and best-case accuracy (Coverage), providing a comprehensive evaluation of posterior quality.


\newpage
\section{Wall-Clock Inference Analysis}
\label{app:wallclock}

\begin{figure}[H]
    \centering
    \begin{subfigure}[b]{0.8\textwidth}
        \centering
        \includegraphics[width=\textwidth]{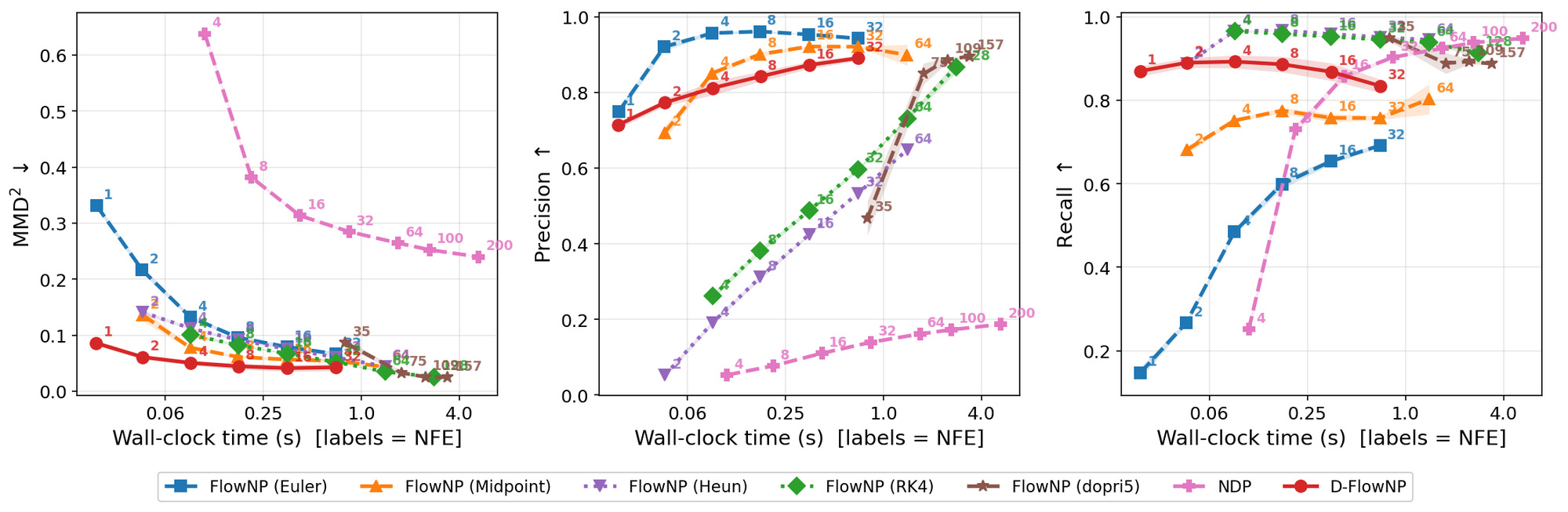}
        \caption{1D GP metrics versus wall-clock inference time.}
        \label{fig:pareto_wallclock}
    \end{subfigure}

    \medskip

    \begin{subfigure}[b]{0.8\textwidth}
        \centering
        \includegraphics[width=\textwidth]{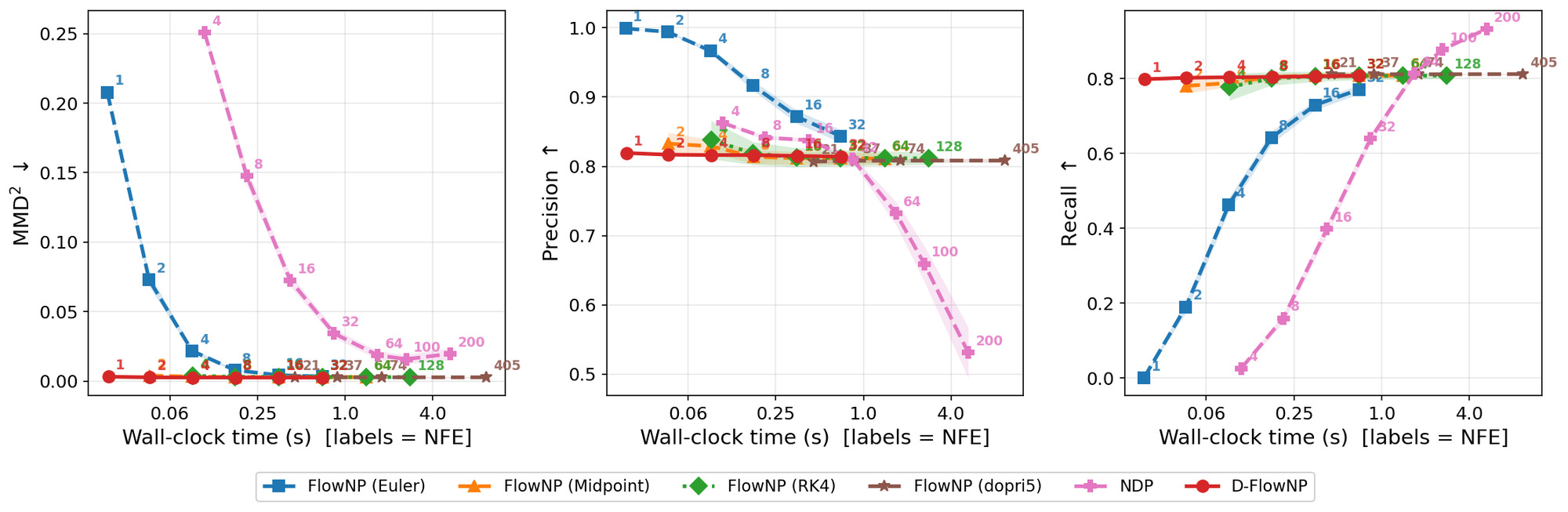}
        \caption{2D GP metrics versus wall-clock inference time.}
        \label{fig:pareto_2d_wallclock}
    \end{subfigure}

    \caption{Wall-clock efficiency--quality tradeoffs on the 1D and 2D GP tasks. D-FlowNP reaches low MMD while maintaining stable Precision and Recall at substantially lower inference times than standard FlowNP solvers, demonstrating that its advantage in function evaluations translates into a practical latency improvement. Curves show the mean over four independent training runs and shaded bands $\pm 1$ standard deviation, as in Figures~\ref{fig:pareto_main} and~\ref{fig:cross_domain_pareto}; many bands are narrower than the markers.}
    \label{fig:wallclock_analysis}
\end{figure}

In addition to the number of function evaluations, we evaluate the
efficiency--quality tradeoff with respect to actual wall-clock inference
time. Figure~\ref{fig:wallclock_analysis} reports MMD, Precision, and
Recall as functions of sampling time for the 1D and 2D GP tasks.
Times are for drawing 50 posterior samples for each of 16 tasks on one
NVIDIA RTX 4090 GPU, with all methods measured in the same session; the
quality metrics are the means over four training runs as in
Figures~\ref{fig:pareto_main} and~\ref{fig:cross_domain_pareto}.

Because FlowNP and D-FlowNP use identical backbone architectures, their
cost per function evaluation is approximately equal. The advantage of
D-FlowNP therefore arises from its ability to obtain high-quality samples
using substantially fewer evaluations. In both settings, D-FlowNP reaches
low MMD at considerably lower inference times than standard numerical
solvers, confirming that its low-NFE advantage translates into a practical
latency improvement. On the 1D task, D-FlowNP reaches an MMD below $0.05$ in
176\,ms, whereas the best FlowNP solver needs 1.40\,s; on the 2D task,
one D-FlowNP step (24\,ms) is already as accurate as the adaptive dopri5
solver.

\newpage
\section{Bayesian Optimization}
\label{app:bo}


\subsection{Hidden Valley Task}
\label{app:hidden_valley}

To showcase the necessity of non-Gaussian posteriors, we introduce the "Hidden Valley" dataset. This 1D function is explicitly designed to confound Gaussian predictors. It consists of uniform noise $U[-\sqrt{3},\sqrt{3}]$ across the domain, except for five specific locations. One of these is randomly chosen as the true valley with values in $[-2.1, -1.9]$, while the other four have higher values of $[0.4, 0.6]$. Until the valley is observed, the statistics consist of a mean of 0 and standard deviation of 1 everywhere.
Consequently, TNP fails completely on this task, performing no better than random search (or even worse when using EI). 
In contrast, D-FlowNP successfully models the complex, multimodal posterior required to identify the valley, significantly outperforming the baselines including FlowNP with $T=1$.

\begin{figure}[H]
    \centering
    \includegraphics[width=1.0\linewidth]{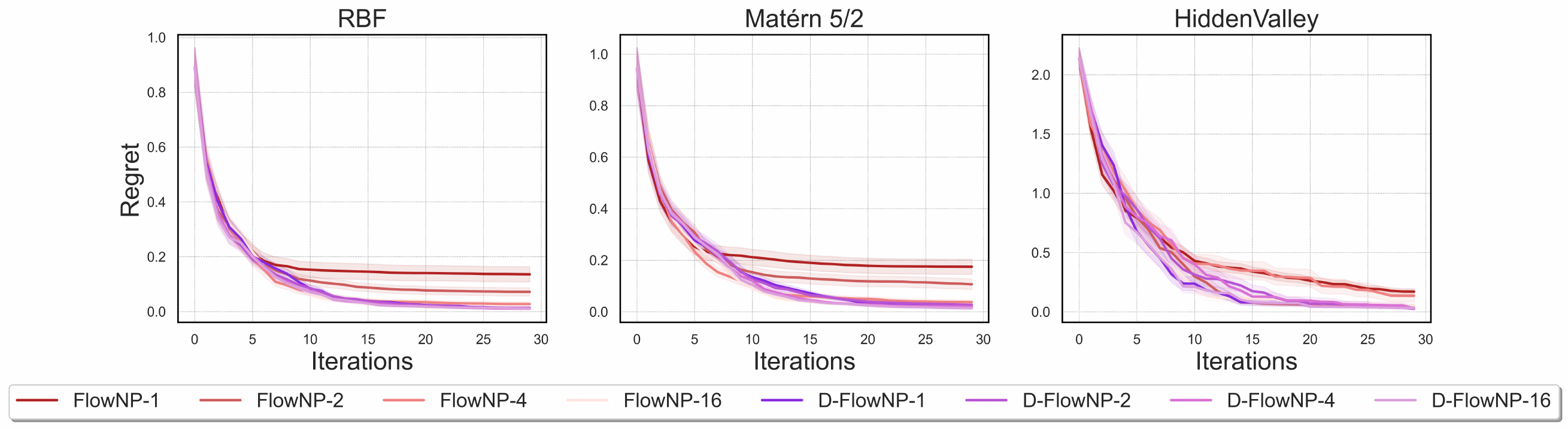}
    \caption{On standard 1D GP regression tasks with RBF and Mat\'ern-$5/2$ kernels and on the HiddenValley function, D-FlowNP generally outperforms FlowNP at low step counts. While FlowNP with 4 steps achieves competitive results, reducing the number of steps to 2 or 1 yields significantly higher regret.}
    \label{fig:GP_BO2}
\end{figure}

\begin{figure}[H]
    \centering
    \includegraphics[width=0.4\linewidth]{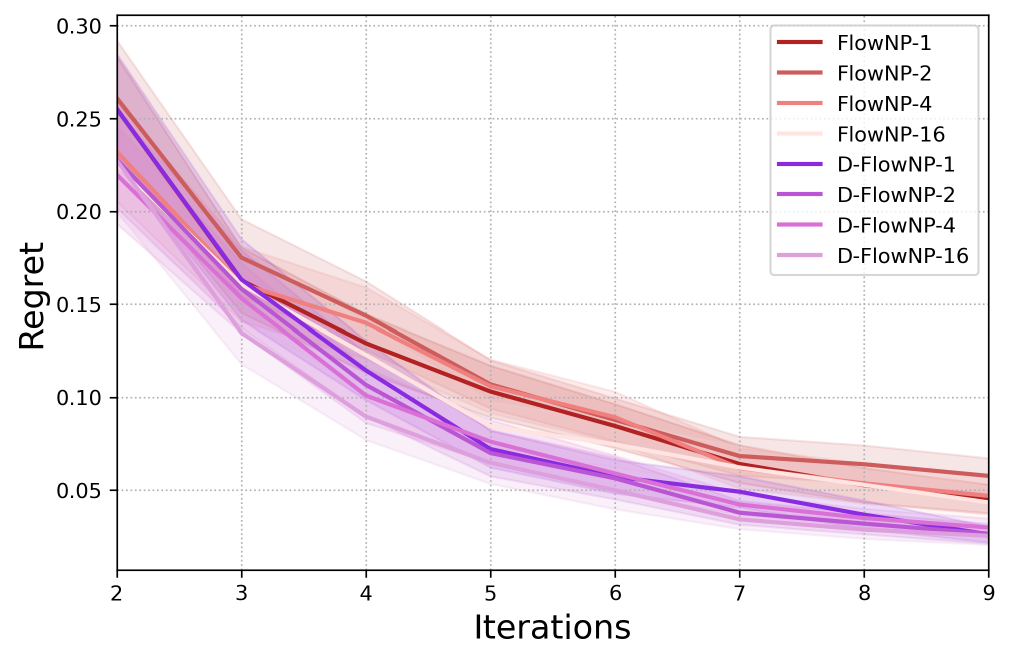}
    \caption{Regret on the Navier Stokes task comparing FlowNP and D-FlowNP across varying computational budgets ($T \in \{1, 2, 4, 16\}$). The plots generally show that D-FlowNP maintains lower regret at lower step counts compared to the baseline FlowNP, validating that step amortization allows for efficient and effective sequential decision-making.}
    \label{fig:NS_BO2}
\end{figure}

\newpage
\section{Single-Pass Baselines}
\label{app:single_pass}

TNP-D and TNP-ND~\citep{nguyen2022transformer} use the same Transformer backbone as the GP models of Section~\ref{sec:dflownp_exp} ($d_\mathrm{model}=128$, 8 layers, 8 heads, feed-forward size 256; 1.14\,M and 1.58\,M parameters, compared with 1.71\,M for FlowNP and D-FlowNP) and the same training data and budget as FlowNP (400{,}000 steps with batch size 64 on the GP tasks, 200 epochs on Navier-Stokes and black-hole imaging); on Navier-Stokes and black-hole imaging they use the backbone of FlowNP on these tasks ($d_\mathrm{model}=64$, 6 layers, 4 heads, feed-forward size 128). One forward pass per task gives a Gaussian predictive distribution over the targets, diagonal for TNP-D and with a full covariance for TNP-ND, from which all posterior samples are drawn, so both have NFE$=1$. On the near-noiseless GP data, training with the reference settings collapsed to the prior, so we add a 2{,}000-step linear learning-rate warmup and gradient-norm clipping at 1.0. All baselines are evaluated on the same test tasks, context sets, number of samples and metrics as FlowNP and D-FlowNP.

\begin{figure}[H]
    \centering
    \includegraphics[width=\textwidth]{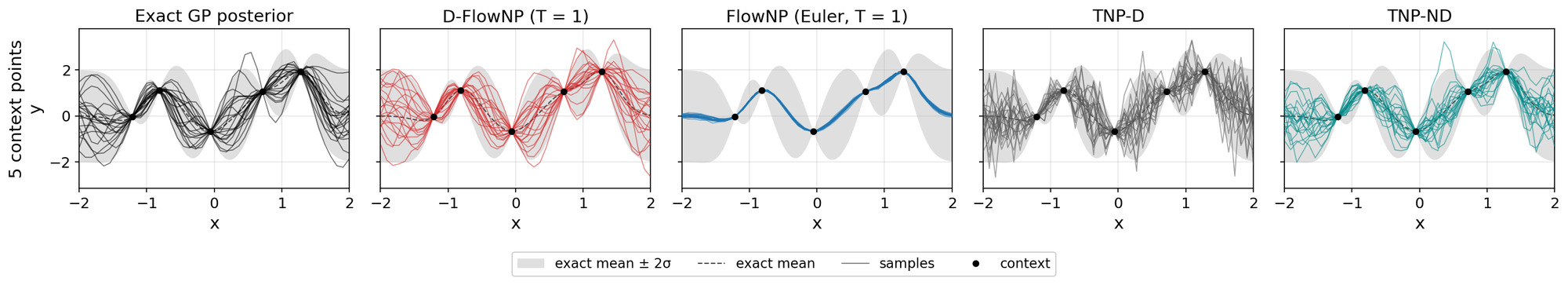}
    \caption{Posterior samples on a 1D GP test task with five context points (black dots): the exact GP posterior, D-FlowNP ($T=1$), FlowNP (Euler, $T=1$), TNP-D and TNP-ND. The grey band is the exact posterior mean $\pm 2$ standard deviations. D-FlowNP samples are smooth and cover the posterior; one Euler step collapses onto the mean, TNP-D samples are not coherent functions, and TNP-ND samples are too narrow.}
    \label{fig:gp1d_samples_tnp}
\end{figure}

On the 2D GP task, TNP-ND still collapsed with warmup and clipping, so its predicted standard deviation is bounded below by the observation noise ($2\times10^{-3}$). Even with these settings, some training runs diverged or collapsed to the prior: TNP-D in 1 of 5 runs on the 1D GP and 4 of 7 runs on the 2D GP, and TNP-ND in 1 of 5 runs on the 2D GP. We report the successful runs, four for every baseline except TNP-D on the 2D GP (three). Figure~\ref{fig:gp1d_samples_tnp} shows posterior samples of the single-pass baselines for a 1D GP task with five context points.

\end{document}